\documentclass[twoside]{article}

\usepackage{PRIMEarxiv}
\usepackage[utf8]{inputenc}
\usepackage[T1]{fontenc}
\usepackage[colorlinks=true, urlcolor=blue, citecolor=black]{hyperref}
\usepackage{todonotes}
\usepackage{graphicx}
\usepackage{caption}
\usepackage{subcaption}
\usepackage{float}
\usepackage{listings}
\usepackage{multirow}
\usepackage{amssymb}
\usepackage{mathtools}
\usepackage{amsmath}
\usepackage{comment}
\usepackage{algorithm}
\usepackage{algpseudocode}
\usepackage{siunitx}
\usepackage{dsfont}
\usepackage{xcolor, colortbl}
\usepackage{tikz}
\usetikzlibrary{positioning}
\usetikzlibrary{shapes.geometric}
\usepackage{rotating}
\usepackage{cite}
\usepackage{enumitem}
\usepackage{booktabs}
\usepackage{orcidlink}
\usepackage{makecell}
\makeatletter
\def\hlineb#1{%
	\noalign{\ifnum0=`}\fi\hrule \@height #1 %
	\futurelet\reserved@a\@xhline}
\makeatother

\title{Counterfactual explanations for kernel k-means clustering}

\author{
      Konstantinos Vardakas \\ %\orcidlink{0009-0009-8668-4477}
      Department of Computer Science \&  Engineering \\
      University of Ioannina \\
      GR 45110, Ioannina, Greece \\
      \texttt{kvardakas@cse.uoi.gr}
      \And
      Georgios Vardakas \\ %\orcidlink{0000-0003-1352-2062}
      Department of Physics\\ 
      Aristotle University of Thessaloniki\\
      GR 54124, Thessaloniki, Greece \\
      \texttt{gvardakas@auth.gr}
      \And
      Aristidis Likas \\ %\orcidlink{0000-0003-3170-5428}
      Department of Computer Science \& Engineering \\
      University of Ioannina \\
      GR 45110, Ioannina, Greece \\
      \texttt{arly@cs.uoi.gr}
}

\newcommand{\digits}{\textsc{digits}}

\newcommand{\usps}{\textsc{usps}}
\newcommand{\iris}{\textsc{iris}}
\newcommand{\olivetti}{\textsc{olivetti faces}}
\newcommand{\glass}{\textsc{glass}}
\newcommand{\wine}{\textsc{wine}}
\newcommand{\breast}{\textsc{breast cancer}}
\newcommand{\fmnist}{\textsc{fashion-mnist}}
\newcommand{\isolet}{\textsc{isolet}}

\begin{document}
\maketitle              % typeset the header of the contribution

\begin{abstract}
Counterfactual explanations (CFEs) provide actionable insights by identifying minimal changes to an instance that would alter its assigned outcome. While CFEs have been extensively studied in supervised learning, their development for unsupervised models, particularly clustering algorithms, remains limited. Existing approaches focus primarily on Euclidean $k$-means and Gaussian mixture models, where cluster structure is explicit and convex. However, many real-world datasets exhibit nonlinear structures that are captured by kernel-based clustering methods. In this work, we formulate and solve the CFE problem for the kernel $k$-means algorithm. Kernel $k$-means operates in the feature space, where computations do not require its explicit representation. Under this setting, we propose a general constrained optimization framework for generating CFEs within this implicit space using only kernel evaluations and also incorporate actionability and plausibility constraints into the proposed formulation. Additionally, we derive kernel-specific formulations for five widely used kernels: linear, polynomial, cosine, Radial Basis Function (RBF), and Laplacian. Furthermore, we address vanishing-gradient issues arising in exponential kernels by introducing a numerically stable log-domain reformulation. Experimental results on synthetic and real-world datasets demonstrate that the proposed method generates valid CFEs and consistently outperforms compared methods in terms of feature space distance. To our knowledge, this is the first work to provide a principled formulation and solution for counterfactual explanations in kernel-based clustering.

\end{abstract}

%% main text
%%
\section{Introduction}
\label{sec:introduction}
% Intro in clustering
Cluster analysis is a fundamental problem in unsupervised learning that aims to partition a dataset into homogeneous groups based on intrinsic characteristics in order to uncover hidden patterns within the data~\cite{saxena2017review}. Formally, given a dataset $X = \{x_1, \ldots, x_N\}$, where $x_i \in \mathbb{R}^d$, the output of a clustering algorithm is a partition of the dataset into $k$ disjoint clusters $\mathcal{C} = \{C_1, \ldots, C_k\}$. Ideally, data points within each cluster should share common characteristics while remaining sufficiently distinct from data points belonging to other clusters. The importance of cluster analysis has increased significantly with the rise of large-scale data collection and the substantial cost associated with acquiring labeled datasets~\cite{singh2024comprehensive}. 

% Intro in XAI
At the same time, explainability in machine learning has become a critical requirement, as these methods are increasingly integrated into a growing number of critical decision-making systems in domains such as healthcare, justice, manufacturing, defense, and finance~\cite{mersha2024explainable,xing2025k}. Therefore, the demand for transparency and interpretability has become crucial. Consequently, machine learning models should not only achieve good performance, but also provide interpretable explanations of their decision-making processes~\cite{schwalbe2024comprehensive}. To address this challenge, the field of Explainable AI (XAI) has  emerged~\cite{ullah2024explainable}. Initially, research on interpretability focused on supervised learning, particularly classification and regression~\cite{ribeiro2016should,lundberg2017unified}. Recently, there has been a rapid emerging need and  research activity to advance explainability within unsupervised learning, and more specifically in cluster analysis methods~\cite{yang2021survey,hu2024interpretable}.

% Small intro to XAI clustering and limitations
The vast majority of approaches for explaining clustering methods are based on four main paradigms: (i) decision trees, (ii) rule-based models, (iii) prototype-based methods, and (iv) convex polyhedral representations\cite{hu2024interpretable}. Specifically, decision tree–based methods explain clustering results by hierarchically partitioning the feature space through a sequence of splits, and they constitute one of the most widely used explanatory models~\cite{moshkovitz2020explainable,laber2023shallow}. Furthermore, rule-based approaches describe each cluster using a set of logical conditions that characterize membership~\cite{carrizosa2023clustering,ofek2025explaining}. Prototype-based methods assign to each cluster a representative exemplar that serves as an interpretable summary of its structure~\cite{carrizosa2022interpreting}. Finally, convex polyhedral approaches represent clusters as convex regions enclosed by a set of bounding hyperplanes~\cite{chen2023explanation,lawless2023cluster}. Note that in all cases, an explanation is provided in terms of \emph{why} a data point belongs to a specific cluster.

% Motivation
However, in many real-world applications, explainability must go beyond descriptive insights and provide \emph{actionable guidance}. In such settings, users are not only interested in understanding why a data point belongs to a given category, but also in determining \emph{how} it could be reassigned to a different one. This form of \emph{what-if} reasoning is naturally captured by counterfactual explanations (CFEs)~\cite{guidotti2024counterfactual,verma2024counterfactual}. More specifically, rather than simply identifying influential features, CFEs are capable of providing a well-established \emph{local explanation} method by seeking minimal changes to a datapoint, called factual, that would alter its outcome, resulting to the discovery of its counterfactual~\cite{wachter2017counterfactual}. In the context of clustering, this translates to the following question: \emph{given a factual assigned to a source cluster, what is the smallest modification to its features that would result in membership to a target cluster~\cite{vardakas2025counterfactual}?} Such reasoning is particularly valuable in scientific domains. For example, in genomic research, one may wish to identify the minimal molecular perturbations required for the gene expression profile of a cancer cell to shift to a cluster representing healthy cellular states~\cite{Gavriilidis2024minireview}.

% Recent advancements in CFEs for clustering and limitations
Although CFEs constitute a central approach to explainability, relatively limited attention has been devoted to their development in the context of cluster analysis. Nevertheless, recent efforts have been initiated to address this gap. Specifically, CFEs have been explicitly formulated for $k$-means and Gaussian Mixture Models (GMMs) as constrained optimization problems~\cite{vardakas2025counterfactual}. In the case of $k$-means, the computation of CFEs admits closed-form analytical solutions, whereas for GMMs it requires solving a nonlinear equation. Despite their effectiveness, these approaches rely on explicit distance in the input space. Specifically, $k$-means induces linear Voronoi boundaries through Euclidean distances, whereas GMMs use Mahalanobis distances defined by covariance matrices, leading to quadratic decision boundaries. However, in many real-world scenarios, clusters exhibit more complex structures that cannot be adequately captured by such models. In these cases, more flexible clustering techniques, such as kernel-based methods, are required to uncover nonlinear decision boundaries~\cite{dhillon2004kernel,filippone2008survey}. Among the methods capable of modeling such nonlinear structures, kernel-based clustering algorithms constitute a widely adopted class of techniques.

One prominent approach to discovering complex cluster structures is the kernel $k$-means algorithm~\cite{scholkopf1998nonlinear,tzortzis2009global,vardakas2025efficient}. By employing kernel functions, this method enables clustering to be performed in an implicit feature space where nonlinear relationships among data points can be captured. As a result, kernel $k$-means is capable of unveiling complex cluster structures that cannot be represented by model-based clustering methods that operate in the input space. However, the implicit nature of this representation also introduces additional challenges when attempting to analyze or explain the resulting clustering assignments. Therefore, extending counterfactual reasoning to such settings remains an open and important research challenge.

In this work, we bridge this gap by proposing a methodology for computing CFEs for the kernel $k$-means algorithm. In contrast to $k$-means and GMMs, kernel $k$-means operates in the feature space, where the cluster centers and distances are not explicitly represented. Consequently, previously proposed formulations for computing CFEs cannot be applied. In this setting, the decision boundary between clusters is defined implicitly through kernel evaluations, and the optimization objective must therefore be expressed entirely in terms of pairwise similarities. To the best of our knowledge, this is the first work to formulate and solve the CFE problem for clustering models operating in feature space. The source code is publicly available on \href{https://github.com/KonstantinosVard/kernel-kmeans-counterfactual-explanations}{GitHub}.

% Furthermore, we derive the corresponding counterfactual optimization objectives for five widely used kernel functions, summarized in Table~\ref{tab:KernelFunctions}. 

% Contributions
This paper seeks to bridge the aforementioned research gap through the following contributions: 
\begin{itemize}
    \item Kernel-space formulation: we formulate the counterfactual explanation problem for kernel $k$-means as a constrained optimization problem in feature space.
    \item Plausibility and actionability: we incorporate constraints on counterfactual plausibility and feature actionability into the optimization formulation.    
    \item Kernel-specific optimization objectives: we derive counterfactual optimization formulations for five widely used kernels, revealing distinct properties and enabling both closed-form and iterative solutions depending on the kernel type.
    \item Numerically stable optimization: we identify  vanishing-gradient issues arising in exponential kernels and introduce reformulations that stabilize the optimization process.
\end{itemize}

% Paper summary

The remainder of the paper is organized as follows. Section~\ref{sec:related} reviews related work. Section~\ref{sec:preliminaries} introduces kernel $k$-means and a methodology for generating CFEs for $k$-means in the Euclidean setting. Section~\ref{sec:method} presents the proposed formulation for generating CFEs in the kernel $k$-means algorithm. Section~\ref{subsec:kernel_optimizations} presents kernel-specific formulations of the optimization objective. Section~\ref{sec:algorithm} proposes an algorithm for the multiple-cluster setting. Section~\ref{sec:experiments} evaluates the method on synthetic and real-world datasets, and Section~\ref{sec:conclusion} provides conclusions and future work directions.

\section{Related Work}
\label{sec:related}

\subsection{Counterfactual explanations for classification}
CFEs have emerged as a prominent approach for explaining machine learning models by identifying minimal changes in an input instance that would alter the prediction of the model~\cite{keane2020good,guidotti2024counterfactual,verma2024counterfactual}. They are typically categorized as post hoc and local explanation techniques and have been widely adopted in supervised learning context~\cite{wachter2017counterfactual}. Given a trained model $f_{\theta^\star}(x) = y$, where $\theta^\star$ denotes the learned parameters, $x$ is the input instance, and $y$ the corresponding model output, a CFE seeks to identify a modified instance $x'$ that is minimally different from the original input $x$, but results in a desired alternative outcome $y'$.
In many real-world applications, CFEs must satisfy additional requirements beyond changing the model outcome, such as \emph{immutability} and \emph{plausibility}. Specifically, immutability specifies features that cannot be modified, i.e. date of birth, and therefore must remain unchanged in the generated CFE. Plausibility, on the other hand, requires the CFE to lie sufficiently within the target class region rather than merely crossing the decision boundary, ensuring a more representative instance of the target class. To satisfy such requirements, a variety of methods for generating CFEs have been proposed in the literature. These approaches can be broadly divided into \emph{model-agnostic} and \emph{model-specific} methods~\cite{guidotti2024counterfactual}. % Existing approaches for CFE generation can be broadly divided into \emph{model-agnostic} and \emph{model-specific} methods~\cite{guidotti2024counterfactual}.

Several \emph{model-agnostic} methods generate CFEs without relying on the internal structure of the predictive model. The Growing Spheres method~\cite{laugel2018comparison} searches for CFEs by iteratively expanding a hypersphere around the input instance until points with a different prediction are identified. Feasible and Actionable Counterfactuals Explanations (FACE)~\cite{poyiadzi2020face} models the data as a density-weighted graph and computes feasible counterfactuals by finding shortest paths within the data manifold. Additionally, Nearest Instance Counterfactual Explanations (NICE)~\cite{brughmans2023nice} generates explanations by identifying the nearest instance with a different prediction and progressively modifying the features of the original instance toward this counterfactual. In general, model-agnostic methods treat the predictive model as a black box and generate CFEs through search or optimization procedures that rely primarily on model queries. Although this makes them widely applicable, they often depend on heuristic search strategies and may produce suboptimal explanations.

In contrast, \emph{model-specific} methods exploit the internal structure of a predictive model to generate counterfactual explanations that are more closely aligned with its decision mechanism. These approaches leverage information such as gradients, decision boundaries, or parametric model formulations to efficiently compute counterfactual instances~\cite{carlevaro2023multi}.

Several approaches focus on \emph{gradient-based} methods for differentiable models. Contrastive Explanation Method (CEM)~\cite{dhurandhar2018explanations} generates explanations by identifying minimal perturbations that change the model prediction while distinguishing features whose presence (pertinent positives) or absence (pertinent negatives) is critical for the current classification. Similarly, GeneRAting Constrastive samplEs (GRACE)~\cite{le2020grace} and GRAdual CONstruction (GRACON)~\cite{jung2022counterfactual} use gradient information to identify influential features and iteratively modify them until the prediction changes. Additionally, Wachter et al.~\cite{wachter2017counterfactual} proposed a widely used optimization-based formulation that balances prediction change with proximity to the original instance. Building on this idea, Mothilal et al.~\cite{mothilal2020explaining} introduced a framework for generating diverse sets of actionable counterfactuals by incorporating diversity constraints into the optimization objective. 

Model-specific approaches have also been developed for \emph{particular model families}. For example, Artelt and Hammer~\cite{artelt2022efficient} proposed an efficient method for prototype-based classifiers such as Learning Vector Quantization by exploiting their geometric structure. Carlevaro et al.~\cite{carlevaro2023multi} introduced MUltiCounterfactual via Halton sampling (MUCH), which generates multiple CFEs for multi-class settings using Support Vector Data Description and Halton sampling. Additionally, Bergamin and Aiolli~\cite{bergamin2025investigation} proposed an approach for generating CFEs for non-linear SVMs.

Overall, model-specific methods often produce more faithful explanations than model-agnostic approaches, since they directly exploit the internal properties of the predictive model rather than relying on external search or approximation strategies.

\subsection{Counterfactual explanations for clustering}
Although CFEs constitute a central paradigm in explainable AI and have been extensively studied in supervised learning, particularly for classification tasks, they remain relatively underexplored in unsupervised learning settings. Only recently there have been efforts to extend the notion of CFEs to clustering algorithms. Existing approaches include model-agnostic methods based on optimization procedures or surrogate models~\cite{spagnol2024counterfactual,karra2025generating}, as well as model-specific formulations tailored to particular clustering algorithms~\cite{vardakas2025counterfactual}.

Among model-agnostic approaches, Spagnol et al.~\cite{spagnol2024counterfactual} proposed a model-agnostic method for generating CFEs for clustering models using a soft-scoring mechanism that captures the spatial structure of the clusters. Their approach extends the Bayesian counterfactual generator (BayCon)~\cite{romashov2022baycon}, originally developed for supervised learning, to the clustering setting. Similarly, Karra et al.~\cite{karra2025generating} reformulated the clustering task as a classification problem and applied existing classification-based counterfactual generation techniques to produce cluster-level explanations.

The most closely related work is presented in Ref.~\cite{vardakas2025counterfactual}, which introduced the first explicit formulation of CFEs for clustering algorithms. In that work, counterfactual generation is formulated as an optimization problem that seeks minimal perturbations to a factual instance while ensuring reassignment to a different target cluster. Based on this formulation, analytical solutions were derived for the $k$-means algorithm, while the corresponding problem for GMMs was shown to be reduced to a low-dimensional quadratic optimization task. Furthermore, the notion of CFEs in the clustering setting was formalized through the introduction of a preference density that favors candidate instances close to the factual point while satisfying the cluster reassignment constraint. Recently, Fawley and de Amorim~\cite{fawley2026counterfactuals} extended the geometric formulation introduced in Ref.~\cite{vardakas2025counterfactual} to feature-weighted $k$-means by formulating counterfactual generation as a projection onto the target Voronoi cell and incorporating feature weights directly into the optimization framework.

However, these formulations are proposed for model-based clustering algorithms that utilize distances in the input space~\cite{vardakas2025counterfactual}. Consequently, they cannot be directly extended to kernel-based clustering methods, where cluster boundaries are implicitly defined in the feature space. This limitation motivates the development of CFE methods for kernel clustering models.

\section{Preliminaries}
\label{sec:preliminaries}

\subsection{The kernel $k$-means algorithm}
The kernel $k$-means algorithm~\cite{scholkopf1998nonlinear,tzortzis2009global,vardakas2025efficient} extends the classical $k$-means by implicitly mapping the input data into a higher-dimensional feature space $\mathcal{H}$ through a nonlinear transformation $\phi: \mathcal{X} \rightarrow \mathcal{H}$. In the feature space $\mathcal{H}$, the squared Euclidean distance between two points, $\phi(x_i)$, $\phi(x_j)$ is defined as $\|\phi(x_i) - \phi(x_j)\|_{\mathcal{H}}^2$. Clustering is then performed by minimizing the within-cluster dispersion in the feature space:
\begin{align}
\label{eq:KernelClusteringError}
E(\mathcal{C}) = \sum_{k=1}^{K} \sum_{x_i \in C_k} \|\phi(x_i) - m_k\|_{\mathcal{H}}^2, \\
\label{eq:KernelCenter}
\text{where } 
m_k = \frac{1}{|C_k|} \sum_{x_i \in C_k} \phi(x_i).
\end{align}

Instead of explicitly computing the mapping $\phi(\cdot)$, kernel methods rely on a kernel function $k(x_i,x_j)$ that evaluates inner products in the feature space. Let $\mathbf{K} \in \mathbb{R}^{N \times N}$ denote the kernel matrix with entries $
K_{ij}=k(x_i,x_j)=\phi(x_i)^T\phi(x_j)$. It should be noted that for the kernel representation to be valid and to guarantee the monotonic convergence of the kernel $k$-means algorithm to a local minimum of the clustering objective (eq.~\eqref{eq:KernelClusteringError}), the kernel matrix must be positive semidefinite~\cite{filippone2008survey,muller2018introduction}.

Using the kernel trick~\cite{scholkopf1998nonlinear,muller2018introduction}, the distance between a data point $x_i$ and a cluster center $m_k$ can be expressed entirely in terms of kernel evaluations:
\begin{equation}
\label{eq:kernel_distance_general}
\|\phi(x_i) - m_k\|_{\mathcal{H}}^2
= k(x_i, x_i)
- \frac{2}{|C_k|}\sum_{x_j \in C_k} k(x_i, x_j)
+ \frac{1}{|C_k|^2}\sum_{x_j \in C_k}\sum_{x_l \in C_k} k(x_j, x_l).
\end{equation}

Because the transformation $\phi(\cdot)$ is never computed explicitly, the cluster centers in the feature space are not directly available. Nevertheless, the kernel matrix provides all the information required to evaluate distances between data points and cluster centers. As a result, kernel $k$-means can capture nonlinear cluster structures and identify clusters that are not linearly separable in the original input space. Similarly, the squared distance between two cluster centers $m_s$ and $m_t$ in the feature space can also be written using only kernel evaluations:

\begin{equation}
\label{eq:center_distance}
\begin{aligned}
\|m_s - m_t\|_{\mathcal{H}}^2
&= \frac{1}{|C_s|^2}\sum_{j,\ell \in C_s} k(x_j, x_\ell)
+ \frac{1}{|C_t|^2}\sum_{j,\ell \in C_t} k(x_j, x_\ell) \\
&\quad - \frac{2}{|C_s| |C_t|}\sum_{j \in C_s}\sum_{\ell \in C_t} k(x_j, x_\ell).
\end{aligned}
\end{equation}

\subsection{Counterfactual explanations for $k$-means}
\label{subsec:cfe-k-means}
\begin{figure}[ht]
    \centering
    \includegraphics[width=0.65\linewidth]{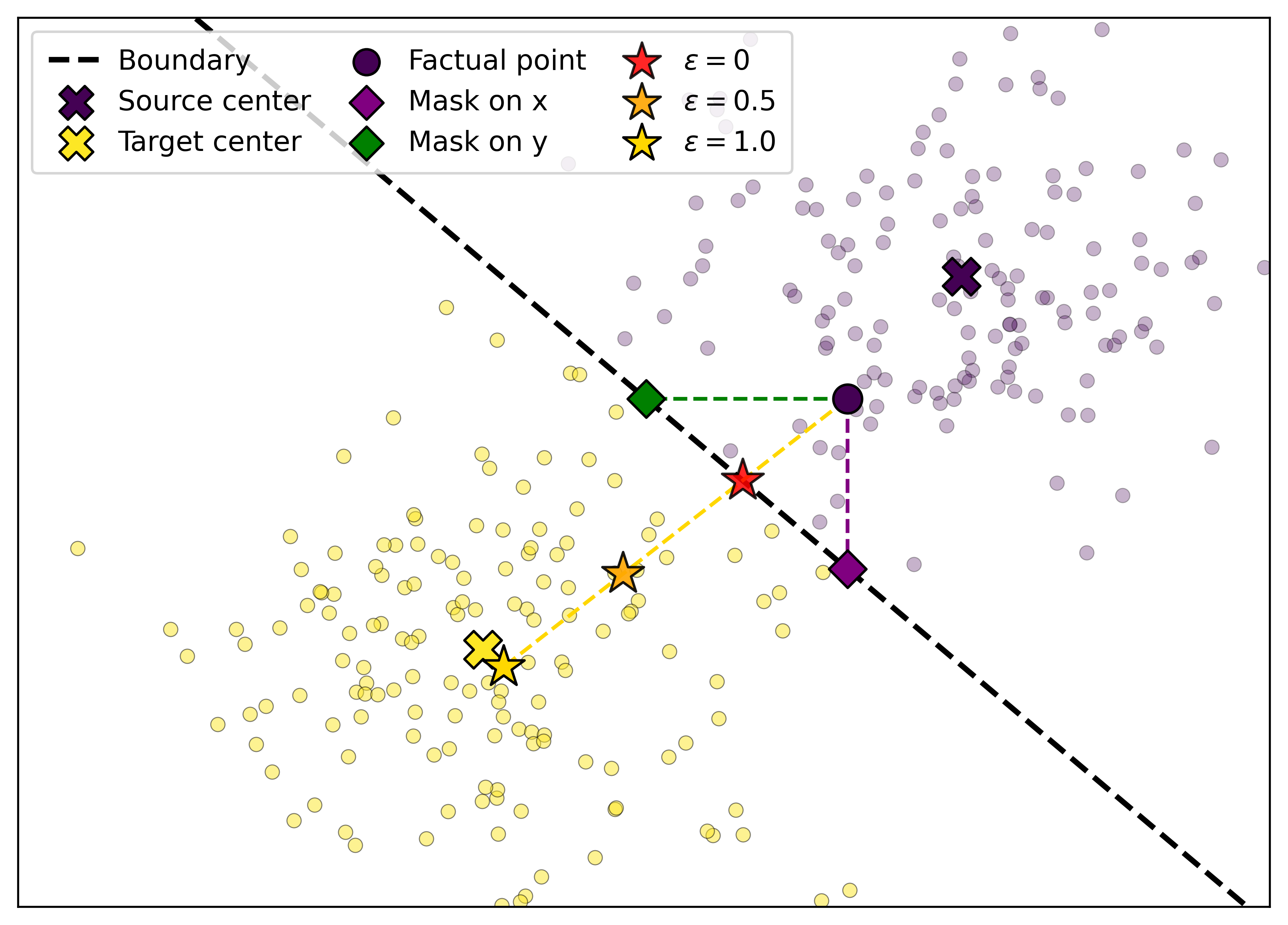}
    \caption{Illustration of counterfactual explanations for a 2D synthetic dataset partitioned into two clusters by the $k$-means algorithm. The source and target cluster centers, $\mu_s$ and $\mu_t$ are indicated by purple and yellow crosses, respectively, and the factual instance $y$ is shown as a purple circle. The dashed line represents the decision boundary between the two clusters. The red star denotes the unconstrained counterfactual lying on this boundary, whereas the green and purple diamonds represent counterfactuals obtained under different feature actionability masks. The orange and yellow stars illustrate increasingly plausible counterfactuals generated by increasing the plausibility parameter $\epsilon$, which forces the counterfactual progressively deeper into the target cluster.}
    \label{fig:cfe-k-means}
\end{figure}

A direct formulation for generating CFEs in the standard $k$-means setting was introduced in Ref.~\cite{vardakas2025counterfactual}. The approach operates on pairs of clusters: a source cluster $C_s$ to which the factual $y$ belongs, and a target cluster $C_t$ to which the counterfactual $z$ should be assigned. Figure~\ref{fig:cfe-k-means} illustrates the counterfactual generation process for a two cluster setting for the $k$-means algorithm.

Denoting by $\mu_s$ and $\mu_t$ the centers of the source and target clusters, the $k$-means assignment rule assigns a point $z$ to the target cluster whenever $\|z-\mu_t\|^2<\|z-\mu_s\|^2$. The decision boundary between the two clusters is therefore the set of points satisfying $\|z-\mu_s\|^2=\|z-\mu_t\|^2$, shown as the dashed line in Fig.~\ref{fig:cfe-k-means}. To incorporate plausibility, the plausibility factor $\epsilon$ is introduced and the constraint set $CS_\epsilon$ is defined, which shifts the feasible region away from the boundary and towards the target cluster:
\begin{equation}
\label{eq:CSe-kmeans}
CS_\epsilon = \{z:  \|z-\mu_s\|^2 = \|z-\mu_t\|^2  + \epsilon \|\mu_t-\mu_s\|^2 \}, \quad \epsilon \geq 0
\end{equation}
As illustrated in Fig.~\ref{fig:cfe-k-means}, increasing values of the plausibility factor $\epsilon$ moves the CFE progressively deeper into the target cluster, producing more plausible solutions at the expense of proximity to the factual instance. For $\epsilon=0$, $CS_0$ corresponds to the $k$-means boundary between the two clusters. It should be noted that the method offers the advantage of not requiring explicit knowledge of the underlying data distribution. Consequently, the parameter $\epsilon$ controls the degree of penetration into the target cluster, without necessarily ensuring that the generated counterfactual lies in a high-density region.

To handle feature actionability, a binary mask $M$ is provided, where $M_i = 1$ indicates that the $i$-th component of $z$ is free to change and $M_i = 0$ indicates that it must remain fixed at the factual value. As illustrated in Fig.~\ref{fig:cfe-k-means}, different actionability masks produce different CFEs (green and purple diamonds), reflecting the effect of restricting changes to different features. The vector $z$ is accordingly decomposed into its free and fixed parts: $z_f$ collects the actionable components while $z_{fixed} = y_{fixed}$ holds the immutable features. The objective is to find the point $z \in CS_\epsilon$ that minimizes the squared Euclidean distance $\|z - y\|^2$ subject to these constraints.

Introducing the shorthand $d_\epsilon = \epsilon \|\mu_t - \mu_s\|^2$, the constraint defining $CS_\epsilon$ can be reformulated as
\begin{equation}
     z^\top (\mu_s - \mu_t) = \frac{\|\mu_s\|^2 - \|\mu_t\|^2 - d_\epsilon}{2}.
\end{equation}
By setting $v = \mu_s - \mu_t$ and $c = \frac{\|\mu_s\|^2 - \|\mu_t\|^2 - d_\epsilon}{2}$, this reduces to the linear relation $z^\top v = c$. Partitioning $v$ into its free and fixed subvectors $v_f$ and $v_{fixed}$, and substituting the fixed components, the constraint becomes:
\begin{equation}
     z_f^\top v_f + y_{fixed}^\top v_{fixed} = c
\end{equation}
which imposes a linear restriction on the free variables $z_f$. The resulting optimization problem is:

\begin{equation}
\begin{aligned}
\min_{{z}_f} \quad & \|{z}_f - {y}_f\|^2 \\
\text{s.t.}
\quad & {z}_f^\top v_f
= c_\epsilon - {y}_{\text{fixed}}^\top v_{\text{fixed}}.
\end{aligned}
\end{equation}

This amounts to minimizing a quadratic objective under a single linear equality constraint. The solution is obtained by orthogonally projecting $y_f$ onto the constraint hyperplane, yielding:
\begin{equation}
\label{eq:kmeans-action}
     z_f^{\star} = y_f - \frac{(y_f^\top v_f - (c - y_{fixed}^\top v_{fixed}))}{\|v_f\|^2} v_f.
\end{equation}
The immutable components remain unchanged, i.e.\ $z^{\star}_{fixed}=y_{fixed}$. It is important to note that \emph{the solution is valid only when} $v_f \neq 0$ or $y^\top_{fixed} v_{fixed} \neq c$. If neither condition holds, no feasible counterfactual exists under the given mask.

\section{Methodology}
\label{sec:method}

In this Section, we generalize the CFE framework from $k$-means to the kernel $k$-means setting. In particular, we introduce a general formulation of CFE generation in the feature space defined as a constrained optimization problem. Furthermore, we provide solutions for five specific kernels: cosine, Laplacian, linear, polynomial, and RBF, among which the linear and cosine kernels admit closed-form expressions. Specifically, given a factual instance $y$ such that $\phi(y)$ is assigned to the source cluster $C_s$, the goal is to identify a CFE $z$ for which $\phi(z)$ belongs to a given target cluster $C_t$. Since the clustering model operates in feature space, our objective is to minimize the squared Euclidean distance between $\phi(y)$ and $\phi(z)$ while ensuring the desired change in cluster assignment. This objective forms the basis of the formulation developed in the remainder of this section.

\begin{figure}[t]
\centering

\begin{subfigure}{0.38\textwidth}
    \centering
    \raisebox{0.3cm}{
        \includegraphics[width=\linewidth]{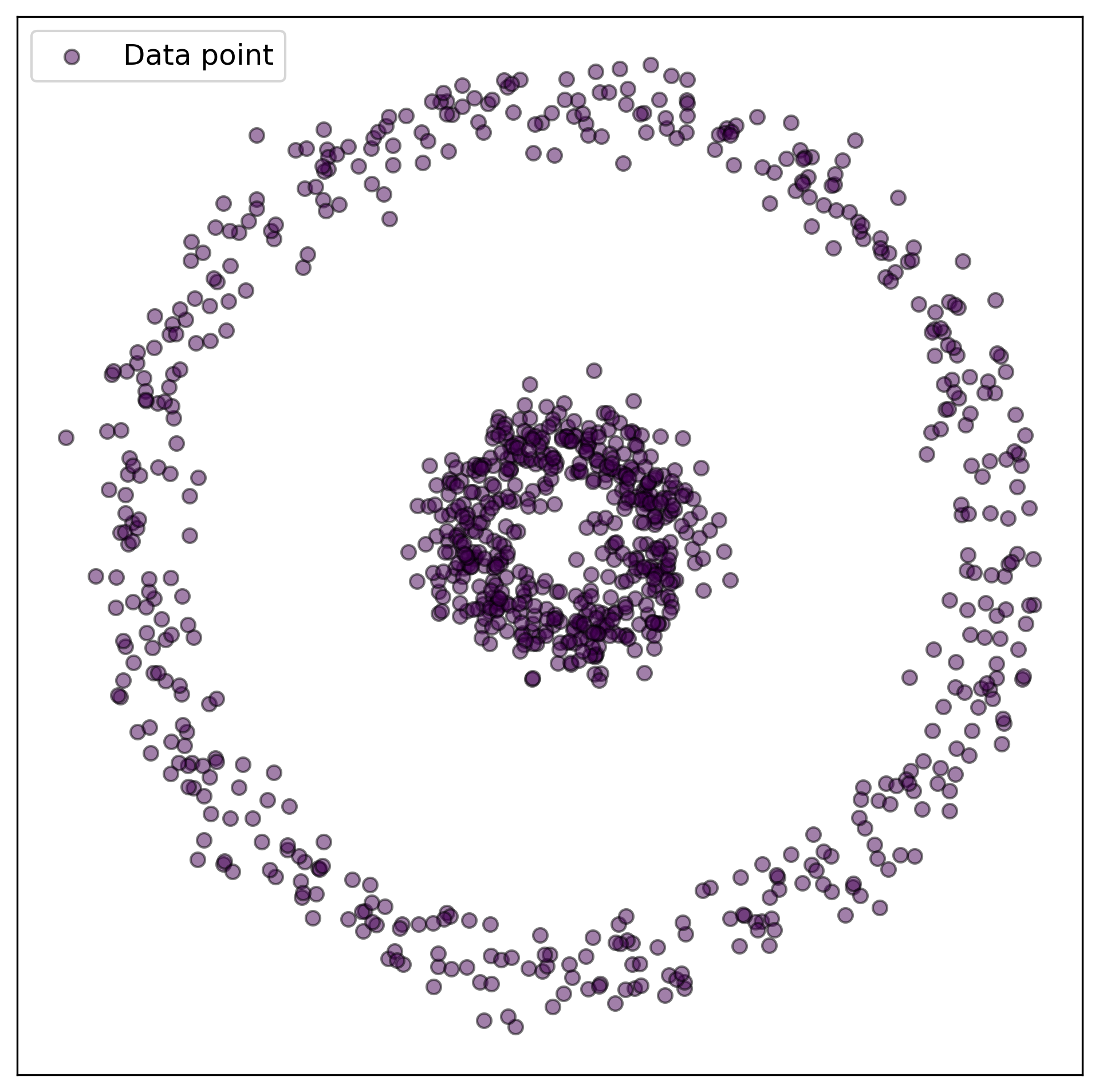}
    }
    \caption{Concentric ring dataset in the original input space.}
    \label{fig:init_data}
\end{subfigure}
\hfill
\begin{subfigure}{0.60\textwidth}
    \centering
    \includegraphics[width=\linewidth]{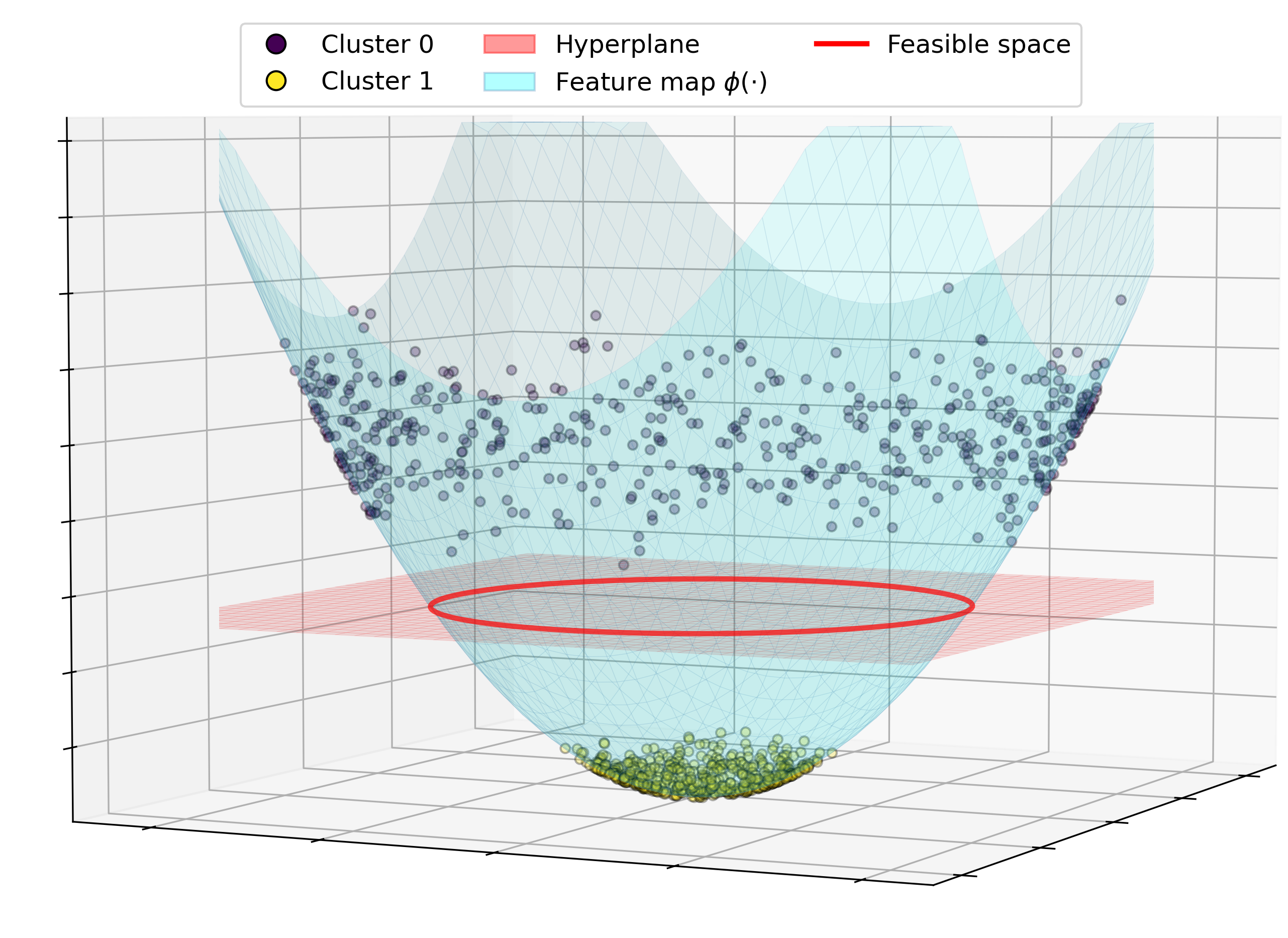}
    % \caption{Feature space transformation, in which the two ring shaped clusters become linearly separable in this higher dimensional feature space.}
    \caption{Concentric ring dataset transformed into the higher-dimensional feature space.}
    \label{fig:kernel_space}
\end{subfigure}
% \caption{Illustration of the clustering induced by kernel $k$-means on a 2D concentric ring dataset. (a) The original input space, where the two ring-shaped clusters are not linearly separable. (b) The corresponding feature space representation obtained through the feature map $\phi(x_1, x_2)$, where the clusters become linearly separable on the feature manifold (cyan paraboloid). The red hyperplane represents the decision boundary in the feature space, while the red circle denotes the feasible set obtained by intersecting this hyperplane with the feature manifold.}
\caption{Illustration of the clustering induced by kernel $k$-means on a 2D concentric ring dataset. (a) The original input space and (b) the corresponding feature space representation obtained through the feature map $\phi(x_1, x_2)$. The red hyperplane represents the decision boundary in the feature space, while the red circle denotes the feasible set obtained by intersecting this hyperplane with the feature manifold (cyan paraboloid).}

\label{fig:method_demo_1}
\end{figure}

To demonstrate the proposed methodology, we consider a 2D dataset consisting of two concentric rings that are not linearly separable in the input space  shown  in Fig.~\ref{fig:init_data}. By applying an explicit feature transformation, such as $\phi(x_1, x_2) = [x_1, x_2, x_1^2 + x_2^2]^\top$, the 2D data are mapped to $\mathbb{R}^3$ where the clusters are linearly separable, as illustrated in Fig.~\ref{fig:kernel_space}. In this space, the \emph{feature manifold} that represents all feasible feature vectors $\phi(x_1, x_2)$ forms a convex paraboloid, as shown in Fig.~\ref{fig:kernel_space} with cyan color. The red hyperplane corresponds to the kernel $k$-means decision boundary separating the two clusters, while its intersection with the feature manifold defines the \emph{feasible set} (red circle) of candidate CFEs.

\begin{figure}[ht]
\centering

\begin{subfigure}{0.60\textwidth}
    \centering
    \includegraphics[width=\linewidth]{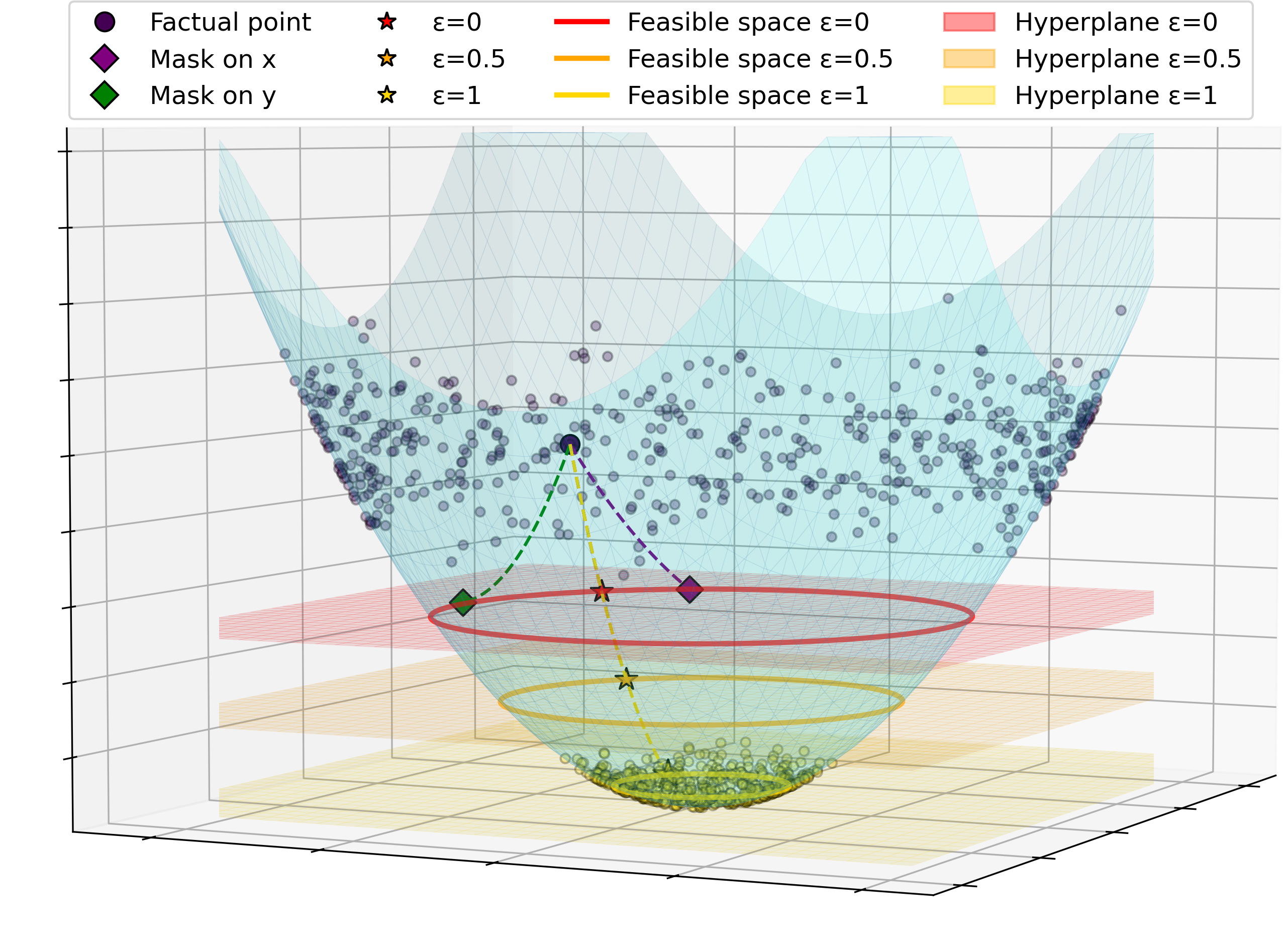}
    \caption{Feature space representations generated CFEs under different settings.}
    \label{fig:kernel_cf}
\end{subfigure}
\hfill
\begin{subfigure}{0.38\textwidth}
    \centering
    \raisebox{0.2cm}{
    \includegraphics[width=\linewidth]{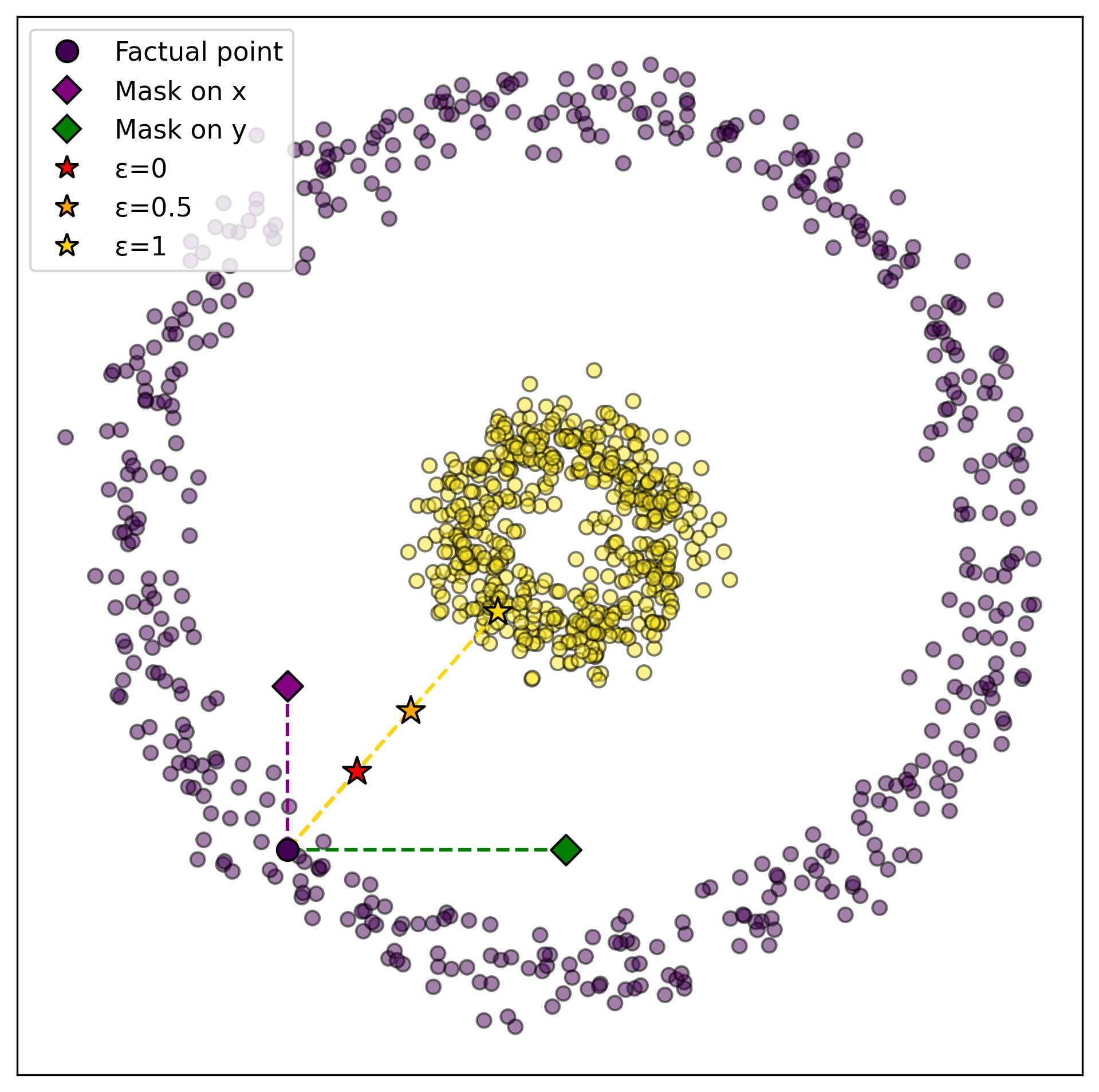}
    }
    \caption{Corresponding counterfactual solutions in the original input space}
    \label{fig:input_cf}
\end{subfigure}
% \caption{Illustration of the proposed CFE method for the kernel $k$-means clustering solution presented in Fig.~\ref{fig:method_demo_1}. (a) Feature space representation of the factual instance (purple point) and the generated CFEs on the attainable feature manifold (cyan paraboloid). The red, orange, and yellow hyperplanes correspond to increasing plausibility levels $\epsilon=0, 0.5,$ and $1$, while their intersections with the feature manifold define the corresponding feasible sets. The red, orange, and yellow stars denote the resulting CFEs for increasing plausibility levels, whereas the purple and green diamonds represent counterfactuals obtained under different feature actionability masks. (b) Corresponding CFE solutions in the original input space.}
\caption{Illustration of the proposed CFE method for the kernel $k$-means solution in Fig.~\ref{fig:method_demo_1}. (a) Feature space representation of the factual instance (purple point) and the generated CFEs. The red, orange, and yellow hyperplanes correspond to plausibility levels $\epsilon=0, 0.5,$ and $1$, respectively, with the corresponding stars denoting the resulting CFEs. The purple and green diamonds indicate CFEs under different feature actionability masks. (b) Corresponding CFEs in the original input space.}
\label{fig:method_demo_2}
\end{figure}

The proposed method for generating CFEs for kernel $k$-means is visually illustrated in Fig.~\ref{fig:method_demo_2}. Specifically, Fig.~\ref{fig:kernel_cf} depicts the feature space, where
the goal is to compute proximal CFEs for the given factual instance shown as the highlighted purple point in Fig.~\ref{fig:kernel_cf}. As in the Euclidean case (Section~\ref{subsec:cfe-k-means}), increasing the plausibility parameter $\epsilon$ shifts the decision hyperplane toward the target cluster $C_t$, producing the red, orange, and yellow CFEs with increasing plausibility levels. Furthermore, different feature actionability constraints guide the search to different subsets of mutable features, resulting in the green and purple diamond shaped CFEs, as shown in Fig.~\ref{fig:kernel_cf}. Finally, Fig.~\ref{fig:input_cf} shows the corresponding CFEs after mapping them back to the original input space, demonstrating the effect of plausibility and feature actionability on the final counterfactual explanations.

\subsection{General formulation}
\label{subsec:general}
The formulation follows the same pairwise cluster structure as the Euclidean case (Section~\ref{subsec:cfe-k-means}), operating in the feature space. Let $m_s$ and $m_t$ denote the feature space centers of the source and target clusters, respectively. Under the kernel $k$-means assignment rule, a point $z$ belongs to the target cluster whenever $\|\phi(z) - m_t\|^2_{\mathcal{H}} < \|\phi(z) - m_s\|^2_{\mathcal{H}}$, so the decision boundary is defined by the set of points satisfying $\|\phi(z) - m_t\|^2_{\mathcal{H}} = \|\phi(z) - m_s\|^2_{\mathcal{H}}$. To incorporate plausibility, we generalize the constraint set to the feature space:

\begin{equation}
\label{eq:kernel_cfe_constraint}
    CS_{\epsilon}^{\mathcal{H}}
    =
    \left\{
    z:
    \|\phi(z)-m_s\|_{\mathcal{H}}^2
    =
    \|\phi(z)-m_t\|_{\mathcal{H}}^2
    +
    \epsilon \|m_s-m_t\|_{\mathcal{H}}^2
    \right\},
    \quad \epsilon \in [0,1].
\end{equation}

The constraint set $CS_{\epsilon}^{\mathcal{H}}$ consists of all feasible CFE solutions for a given plausibility factor $\epsilon$. More precisely, for every $z \in CS_{\epsilon}^{\mathcal{H}}$, its feature representation $\phi(z)$ lies in the feasible set, denoted as a red circle in Fig.~\ref{fig:kernel_cf}. If $\epsilon=0$ then the feasible set lies in the red hyperplane, which coincides with the actual decision boundary between the source $C_s$ and target clusters $C_t$ of the kernel $k$-means algorithm. This choice produces CFEs with the maximum proximity to the factual $y$ with the cost of minimum acceptable plausibility. Increasing $\epsilon$ to higher values ($ 0 < \epsilon < 1$) shifts the hyperplane toward the target cluster, resulting in a trade off between proximity and plausibility. For example, $\epsilon=0.5$ corresponds to the intermediate orange hyperplane shown in Fig.~\ref{fig:kernel_cf}. Finally, setting $\epsilon=1$ produces the most plausible CFEs solutions, at the cost of minimal proximity to the factual instance, which corresponds to the yellow hyperplane in Fig.~\ref{fig:kernel_cf}.

Unlike standard $k$-means, where counterfactuals can be obtained through orthogonal projection in the input space, the decision boundary in kernel $k$-means lies in the implicit feature space. Direct projection in this space is therefore not generally feasible, and even if computed, the resulting point would not necessarily correspond to a valid point in the original input space $\mathcal{X}$. Consequently, we formulate the optimization directly over candidates $z \in \mathcal{X}$, while requiring their feature representations to satisfy the target-cluster constraint. However, since the feature mapping $\phi(x)$ is generally not explicitly available, we substitute the kernel expansions from Eqs.~\eqref{eq:kernel_distance_general} and~\eqref{eq:center_distance} into Eq.~\eqref{eq:kernel_cfe_constraint}, obtaining the following expression:
% Substituting the kernel expansions from Eq.~\eqref{eq:kernel_distance_general} and Eq.~\eqref{eq:center_distance} into the constraint of Eq.~\eqref{eq:kernel_cfe_constraint}, we obtain an expression that depends only on kernel evaluations between $z$ and the training data:
\begin{equation}
    \label{eq:final_kernel_cfe_constraint}
    CS_{\epsilon}^{\mathcal{H}}
    =
    \left\{
    z: \bar{k}_t(z) - \bar{k}_s(z) + c_\epsilon = 0 
    \right\}.
\end{equation}
The $\bar{k}_s(z)$ and $\bar{k}_t(z)$ terms denote the average kernel similarity between the candidate $z$ and the data instances of each cluster:
\begin{equation}
\label{eq:kbar}
\bar{k}_s(z) = \frac{1}{|C_s|}\sum_{j \in C_s} k(z,x_j), \qquad \bar{k}_t(z) = \frac{1}{|C_t|}\sum_{j \in C_t} k(z,x_j).
\end{equation}
Additionally, the constant $c_\epsilon$ collects the within-cluster similarities and the margin term $d_\epsilon = \epsilon \|m_s-m_t\|_{\mathcal{H}}^2,$ (where $\|m_s-m_t\|_{\mathcal{H}}^2$ is computed as in Eq.~\eqref{eq:center_distance}), is defined as follows:

\begin{equation}
    c_\epsilon = \frac{1}{2} \left( \frac{1}{|C_s|^2} \sum_{j,\ell \in C_s} k(x_j,x_\ell) - \frac{1}{|C_t|^2} \sum_{j,\ell \in C_t} k(x_j,x_\ell) - d_\epsilon \right).
\end{equation}
It should be noted that $c_\epsilon$ is independent of $z$, therefore it can be precomputed before optimization.

With the decision boundary constraint of Eq.~\eqref{eq:final_kernel_cfe_constraint} established, the CFE for a given factual $y$ is obtained as the solution to the following constrained optimization problem in feature space:
\begin{equation}
\label{eq:rkhs_cfe_problem}
\min_{z} \|\phi(y)-\phi(z)\|_{\mathcal{H}}^2 
\quad \text{ subject to} \quad
z \in CS_{\epsilon}^{\mathcal{H}}.
\end{equation}
By expanding the squared distance, the objective in Eq.~\eqref{eq:rkhs_cfe_problem} can be expressed as $
\|\phi(y)-\phi(z)\|_{\mathcal{H}}^2 = k(y,y)-2k(y,z)+k(z,z),$
where the term $k(y,y)$ is constant with respect to $z$ and can therefore be omitted. The optimization objective can then be reduced to the following function:
\begin{equation}
\label{eq:kernel_objective}
\min_z J(z) = k(z,z) - 2k(y,z) \quad \text{subject to} \quad z \in CS_{\epsilon}^{\mathcal{H}}.
\end{equation}

When the kernel choice allows no simplifications, such as closed-formed solution, we solve the constrained problem in Eq.~\eqref{eq:kernel_objective} numerically. Because both the objective function and the equality constraint are generally nonlinear with respect to $z$, we use the method of Lagrange multipliers to solve the problem. Specifically, the associated Lagrangian function is defined as:
\begin{equation}
\mathcal{L}(z,\lambda) = J(z) + \lambda \, g(z),
\end{equation}
where $\lambda$ is the Lagrange multiplier and
\begin{equation}
g(z) = \bar{k}_t(z) - \bar{k}_s(z) + c_\epsilon
\end{equation}
is the constraint function whose zero level set defines $CS_{\epsilon}^{\mathcal{H}}$ in Eq.~\eqref{eq:final_kernel_cfe_constraint}. The gradients of the objective and the constraint are
\begin{equation}
\nabla_{z} J(z) = \nabla_{z} k(z,z) - 2 \nabla_{z} k(y,z)
\end{equation}

\begin{equation}
\label{eq:constraint_derivative}
\nabla_{z} g(z) =
\frac{1}{|C_t|}\sum_{j\in C_t} \nabla_{z} k(z,x_j)
-
\frac{1}{|C_s|}\sum_{j\in C_s} \nabla_{z} k(z,x_j).
\end{equation}

Because both the objective and constraint functions depend on the kernel of choice, the general formulation cannot be simplified further without specifying the functional form of the kernel. In the general case, we can solve the constrained optimization problem with Sequential Least Squares Programming (SLSQP)~\cite{nocedal2006numerical}.

\subsection{Feature immutability}
Although the formulation presented in Section~\ref{subsec:general} provides a general methodology for generating CFEs for the kernel $k$-means algorithm, practical applications often require additional constraints such as immutability. As discussed in Section 2, it is common that certain input features should remain immutable. Therefore, the counterfactual search should be restricted to the subset of mutable (actionable) features. To accommodate such scenarios, we introduce a feature actionability mechanism that restricts the optimization only to the dimensions that are allowed to change.

Specifically, a binary mask $M \in \{0,1\}^d$ is introduced, where $M_i=1$ marks actionable features and $M_i=0$ immutable ones. The counterfactual is constructed component-wise as:
\begin{equation}
z_i =
\begin{cases}
z_{f, i}, & M_i = 1,\\
y_{fixed, i}, & M_i = 0,
\end{cases}
\end{equation}
so that $z_{\text{fixed}} = y_{\text{fixed}}$ and optimization is performed exclusively over the actionable subvector $z_f \in \mathbb{R}^{d_{\text{f}}}$, where $d_{\text{f}} = \sum\limits_{i=1}^{d} M_i$. The final optimization objective is defined as:
\begin{equation}
\label{eq:final_kernel_cfe_problem}
\min_{z_f} \; J(z)
\quad \text{subject to} \quad
z \in CS_{\epsilon}^{\mathcal{H}},
\end{equation}
with $z$ consisting of $z_f$ and the fixed components of $y$. This optimization problem is solved in the same way with the general formulation previously described. 

Intuitively, when all input features are mutable, the optimization seeks the point $z$ on the constrain set $CS_{\epsilon}^{\mathcal{H}}$ whose feature representation $\phi(z)$ is closest to the factual image $\phi(y)$, illustrated as a red star in Fig.~\ref{fig:kernel_cf}. When feature immutability constraints are introduced utilizing the binary mask, the resulting solutions preserve the fixed features of the factual instance, as illustrated by the purple and green diamonds in Fig.~\ref{fig:kernel_cf}. Finally, Fig.~\ref{fig:input_cf} presents the corresponding CFEs in the original input space, demonstrating that the immutable features remain unchanged while the actionable features are minimally modified to satisfy the desired cluster reassignment.

\section{Kernel-specific formulations}
\label{subsec:kernel_optimizations}

As established in Section~\ref{subsec:general}, computing CFEs for kernel $k$-means requires solving the constrained optimization problem in Eq.~\eqref{eq:final_kernel_cfe_problem}. Although this general formulation can be applied to any kernel, the specific functional form of $k(\cdot,\cdot)$ can allow different degrees of computational simplification. A useful simplification for the cosine, RBF, and Laplacian kernels arises from their normalized self-similarity. These kernels map the data onto a manifold where $k(z,z)=1$ for all $z\in\mathcal{X}$. Consequently, the feature space distance minimization reduces to a similarity maximization problem:
\begin{equation}
\label{eq:normalized_simplification}
\min_{z_f} J(z)
=
\min_{z_f}\left(1-2k(y,z)\right)
\Longleftrightarrow
\max_{z_f} k(y,z).
\end{equation}

For the cosine kernel, this simplification, together with the unit-hypersphere representation, leads to a closed-form solution. For the RBF and Laplacian kernels, it reduces the objective to a standard input-space distance. In contrast, the linear and polynomial kernels have input-dependent self-similarity terms. Among them, the linear kernel still admits a closed-form solution due to its simple linear structure, whereas the polynomial kernel retains both terms of the general objective in Eq.~\eqref{eq:final_kernel_cfe_problem}.

\subsection{Closed-form cases}

For the linear and cosine kernels, the kernel-specific structure allows the CFE problem to be solved analytically, without requiring iterative optimization.

\noindent\textbf{Linear Kernel.} For the linear kernel $k(y,z) = y^\top z$, the feature map reduces to the identity function, $\phi(x) = x$, and the feature space coincides with the input space. Consequently, the objective becomes standard squared Euclidean distance minimization, recovering the classical $k$-means counterfactual formulation (see Section~\ref{sec:preliminaries}).

The decision boundary simplifies to a linear constraint $z^\top v = c_\epsilon$. Under feature actionability constraints, this reduces to
\begin{equation}
z_f^\top v_f = c_\epsilon - y_{\text{fixed}}^\top v_{\text{fixed}}.
\end{equation}
As shown in Section~\ref{sec:preliminaries}, the optimal actionable counterfactual is given by the orthogonal projection
\begin{equation}
z_f^\star = y_f - \frac{y_f^\top v_f - (c_\epsilon - y_{\text{fixed}}^\top v_{\text{fixed}})}{\|v_f\|^2} \, v_f.
\end{equation}
Thus, the linear kernel admits an exact closed-form solution without requiring iterative optimization.

\begin{figure}[t]
    \centering
    \begin{subfigure}[t]{0.48\textwidth}
        \centering
        \includegraphics[width=\textwidth]{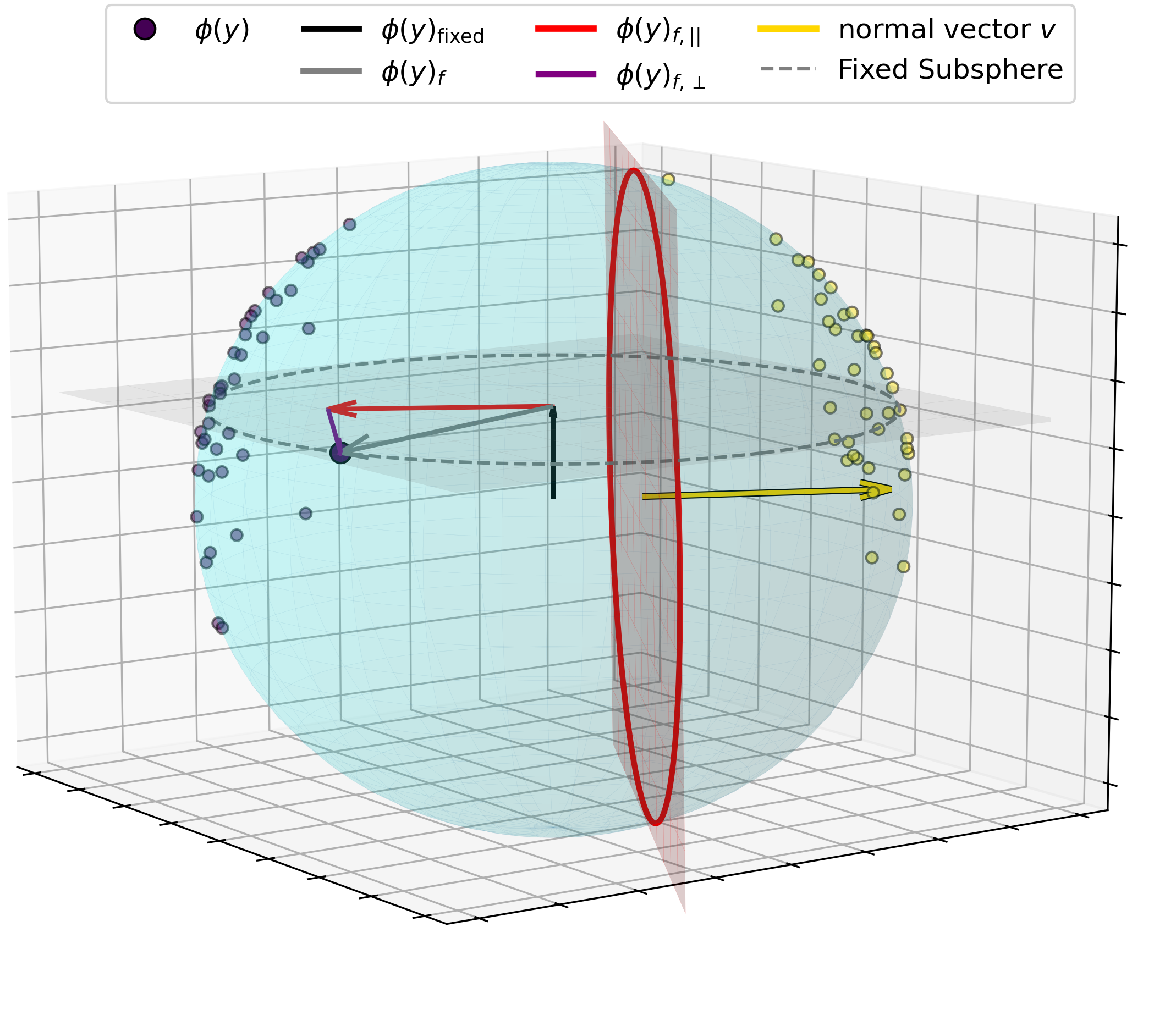}
        \caption{Decomposition of the factual instance $\phi(y)=\tilde{y}$ into its fixed $\phi(y)_{fixed}$, parallel $\phi(y)_{\parallel}$, and orthogonal $\phi(y)_{\perp}$ components.}
        \label{fig:factual}
    \end{subfigure}
    \hfill
    \begin{subfigure}[t]{0.48\textwidth}
        \centering
        \includegraphics[width=\textwidth]{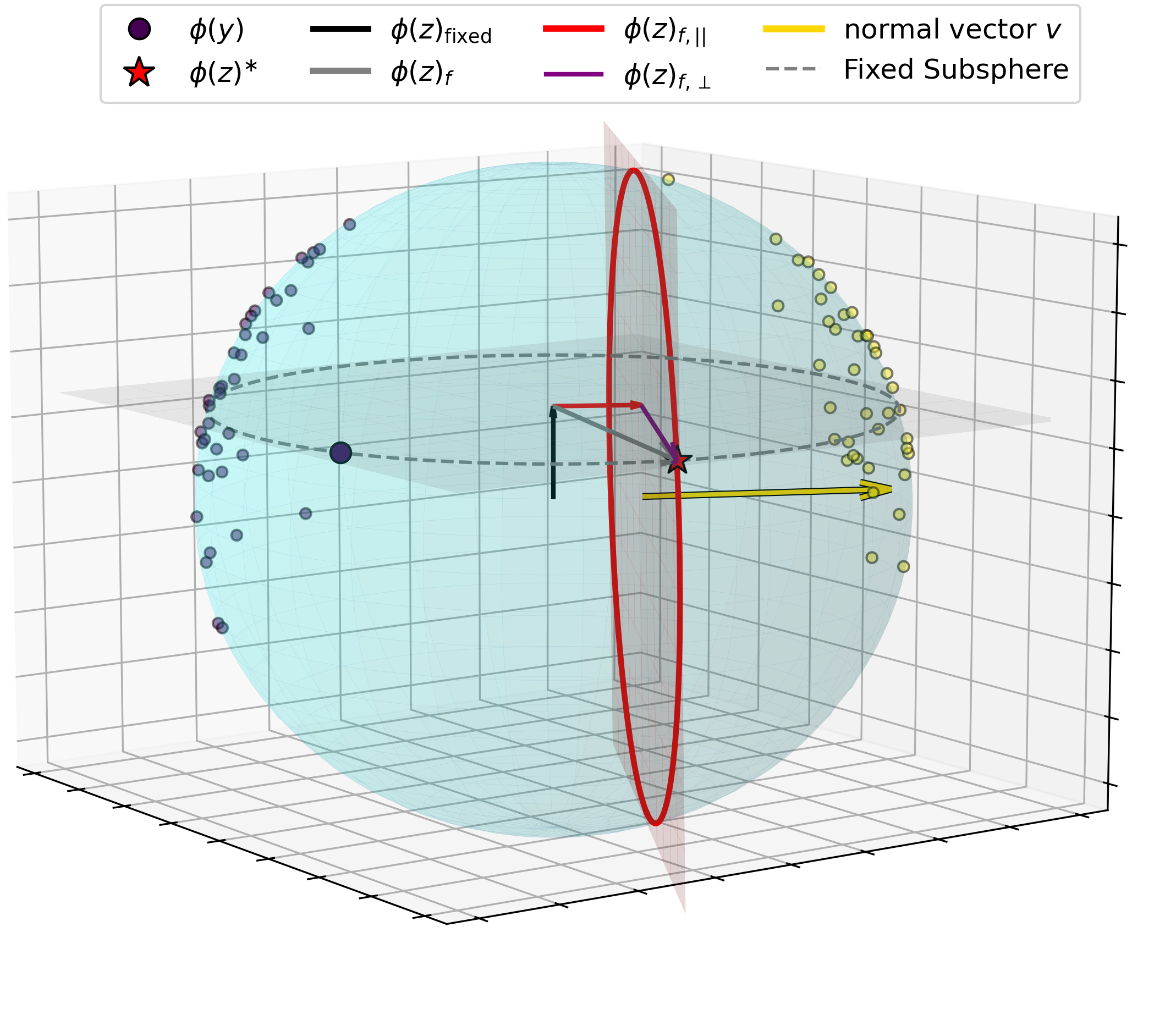}
        \caption{Construction of the optimal actionable counterfactual $\phi(z)^{\star}=\tilde{z}^{\star}$ by combining its fixed $\phi(z)_{fixed}$, parallel $\phi(z)_{\parallel}$, and orthogonal $\phi(z)_{\perp}$ components.}
        \label{fig:cf}
    \end{subfigure}
    \caption{Visualization of the closed-form CFE construction for the cosine kernel. The red hyperplane represents the decision boundary, the yellow vector its normal $v$, and the gray dashed circle the lower-dimensional subsphere induced by the fixed features.}
    \label{fig:sphere}
\end{figure}

\noindent\textbf{Cosine Kernel.} The cosine kernel, defined as $k(y,z) = \frac{y^\top z}{\|y\| \|z\|}$, maps every input onto the unit hypersphere. Let $\tilde{y} = \frac{y}{\|y\|}$ and $\tilde{z} = \frac{z}{\|z\|}$ denote the normalized factual and counterfactual instances, illustrated as the purple point in Fig.~\ref{fig:factual} and the red star in Fig.~\ref{fig:cf}. Under the cosine kernel, each pairwise similarity is defined as $k(z, x_j) = \tilde{z}^\top \tilde{x}_j$, so the average kernel similarities defined in Eq.~\eqref{eq:kbar} become
\begin{equation}
\begin{aligned}
& \bar{k}_s(z)
= \frac{1}{|C_s|}\sum_{j \in C_s} \tilde{z}^\top \tilde{x}_j
= m_s^\top \tilde{z}, \\
& \bar{k}_t(z)
= \frac{1}{|C_t|}\sum_{j \in C_t} \tilde{z}^\top \tilde{x}_j
= m_t^\top \tilde{z},
\end{aligned}
\end{equation}
and substituting into Eq.~\eqref{eq:final_kernel_cfe_constraint}, the constraint set $CS_{\epsilon}^{\mathcal{H}}$ becomes the hyperplane
\begin{equation}
CS_{\epsilon}^{\mathcal{H}}
=
\left\{
z : \tilde{z}^\top v = c_\epsilon
\right\},
\end{equation}
where $v = m_s - m_t$ is the orthogonal vector to the hyperplane, depicted in yellow in both figures. The feasible set is depicted as the red circle formed by the intersection of the red hyperplane $CS_{\epsilon}^{\mathcal{H}}$ with the blue unit sphere defined by the transformation $\phi(\cdot)$.

To restrict this feasible set to actionable changes, the normalized factual instance and the hyperplane vector are partitioned into actionable and immutable components, $\tilde{y}=(\tilde{y}_f,\tilde{y}_{\text{fixed}})$ and $v=(v_f,v_{\text{fixed}})$, where $v_f$ denotes the projection of $v$ onto the actionable subspace. The immutable features satisfy the constraint $\tilde{z}_{\text{fixed}}=\tilde{y}_{\text{fixed}}$, represented by the black arrow in Fig.~\ref{fig:sphere}. Using this actionable-immutable decomposition, the boundary constraint can be rewritten on the actionable subspace as
\begin{equation}
\tilde{z}_f^{\top} v_f = c_\epsilon - \tilde{y}_{\text{fixed}}^\top v_{\text{fixed}}.
\end{equation}

For visual clarity, Fig.~\ref{fig:sphere} illustrates the special case $v_{\text{fixed}}=0$, in which the hyperplane vector $v$ lies entirely within the actionable subspace and therefore coincides with $v_f$. Within this reduced actionable subspace, the optimal feasible point is obtained by constructing $\tilde{z}_f$ (gray arrow in Fig.~\ref{fig:cf}) from $\tilde{y}_f$ (gray arrow in Fig.~\ref{fig:factual}) and $v_f$. Its component parallel to $\hat{v}_f=\frac{v_f}{\|v_f\|}$, denoted by $\tilde{z}_{f,\parallel}$ (red arrow in Fig.~\ref{fig:cf}), is chosen to satisfy the boundary constraint, while its orthogonal component, $\tilde{z}_{f,\perp}$ (purple arrow in Fig.~\ref{fig:cf}), is chosen to remain as close as possible to the factual instance. The parallel component is given by
\begin{equation}
\tilde{z}_{f,\parallel}
=
\frac{c_\epsilon - \tilde{y}_{\text{fixed}}^\top v_{\text{fixed}}}{\|v_f\|}
\,\hat{v}_f,
\label{eq:parallel}
\end{equation}
where $v_f$ is not the zero vector, otherwise the constraint is infeasible. Once the parallel component is determined, the orthogonal component is obtained by scaling the direction of $\tilde{y}_{f,\perp}$ to have the remaining norm required by the radius constraint:

\begin{equation}
\tilde{z}_{f,\perp}
=
\sqrt{\max\left(0, R^2-\|\tilde{z}_{f,\parallel}\|^2\right)}
\frac{\tilde{y}_{f,\perp}}{\|\tilde{y}_{f,\perp}\|}.
\label{eq:perpendicular}
\end{equation}
Here, $\tilde{y}_{f,\perp}=\tilde{y}_f-\langle \tilde{y}_f,\hat{v}_f\rangle \hat{v}_f$
is the component of the factual instance orthogonal to the actionable boundary normal, and $R=\sqrt{1-\|\tilde{y}_{\text{fixed}}\|^2}$ is the radius of the lower-dimensional subsphere induced by the fixed coordinates. For a feasible solution, $R^2-\|\tilde{z}_{f,\parallel}\|^2$ must be nonnegative. If it equals zero, the computation of Eq.~\ref{eq:perpendicular} is avoided, since the parallel component already satisfies the radius constraint. If $\tilde{y}_{f,\perp}$ is the zero vector, its direction is undefined (purple vector in Fig.~\ref{fig:factual}). In this case, all feasible solutions are equally distant from the factual instance, so any available perpendicular unit vector can replace the direction term $\frac{\tilde{y}_{f,\perp}}{\|\tilde{y}_{f,\perp}\|}$ in Eq.~\ref{eq:perpendicular}. The optimal counterfactual on the unit sphere is then obtained by reassembling all components:
\begin{equation}
\tilde{z}^\star
=
\tilde{y}_{\text{fixed}}
+
\tilde{z}_{f,\parallel}
+
\tilde{z}_{f,\perp}.
\end{equation}

Since the cosine kernel determines the direction of the solution but is invariant to its magnitude, we recover a representative CFE in the original input space by restoring the magnitude of the factual instance:

\begin{equation}
z^\star
=
\|y\| \tilde{z}^\star.
\end{equation}

\subsection{Distance-based cases}

For the RBF and Laplacian kernels, the similarity-maximization problem in Eq.~\eqref{eq:normalized_simplification} can be further reduced to the minimization of a corresponding distance in the input space, as shown below. However, their exponential form remains present in the decision-boundary constraint, motivating a common numerically stable reformulation.

\noindent\textbf{RBF Kernel.} The RBF kernel is defined as $k(y, z) = \exp(-\gamma \|y - z\|^2)$, where $\gamma > 0$ controls the width of the Gaussian. Substituting this kernel into Eq.~\eqref{eq:normalized_simplification} yields the corresponding cross-similarity objective $k(y, z)$. Since the exponential function is strictly monotonic, maximizing this objective is equivalent to minimizing the squared Euclidean distance between $y$ and $z$:

\begin{equation}
\max_{z_f} \exp(-\gamma \|y - z\|^2) \quad \Longleftrightarrow \quad \min_{z_f} \|y - z\|^2.
\end{equation}
Thus, the counterfactual search reduces to squared Euclidean distance minimization in the input space, subject to the non-linear constraint induced by the decision boundary.

\noindent\textbf{Laplacian Kernel.} The Laplacian kernel, defined as $k(y, z) = \exp(-\gamma \|y - z\|_1)$, behaves similarly to the RBF kernel. Substituting the Laplacian kernel into Eq.~\eqref{eq:normalized_simplification} leads to a cross-similarity term  $k(y, z)$ that decreases monotonically with the $L_1$ distance. Hence, maximizing cross-similarity is equivalent to minimizing $\|y-z\|_1$ in the input space:
\begin{equation}
\max_{z_f} \exp(-\gamma \|y - z\|_1) \quad \Longleftrightarrow \quad \min_{z_f} \|y - z\|_1.
\end{equation}
However, directly minimizing the $L_1$ norm presents a well-known numerical challenge since the absolute value function is non-differentiable at the origin. To address this issue, we replace the $L_1$ distance with the continuously differentiable LogCosh surrogate~\cite{murphy2012machine}. For coordinate-wise differences $y_i-z_i$, the resulting LogCosh dissimilarity is defined as:

\begin{equation}
D_{\mathrm{LogCosh}}(y,z)
=
\sum_{i \in d_f}
\log\!\left(
\cosh\!\left(y_i-z_i\right)
\right),
\end{equation}
where $\cosh(x)=\frac{e^x+e^{-x}}{2}$. In practice, the $L_1$ distance can be replaced by several commonly used smooth approximations to the absolute value, such as the Huber, Smooth $L_1$, Pseudo-Huber, Charbonnier, and LogCosh penalties. In this work, we adopt the LogCosh penalty since it is a parameter-free surrogate~\cite{terven2025comprehensive}. Therefore, we minimize the following objective: 
\begin{equation}
\min_{z_f} D_{\mathrm{LogCosh}}(y,z).
\end{equation}
It should be noted that replacing the exact $L_1$ objective with LogCosh, or with any other smooth surrogate of $L_1$, constitutes an approximation of the original objective. Consequently, it may produce CFE solutions that differ slightly from those obtained by solving the original, more challenging optimization problem~\cite{log-cosh}. 

\medskip
\noindent\textbf{Log-domain constraint formulation.}
Although the preceding reductions simplify the objective functions, computing the CFE still requires differentiating the decision-boundary constraint. As shown in Eq.~\eqref{eq:constraint_derivative}, this gradient depends on the derivative of the kernel function. For exponential kernels of the form $k(z, x) = \exp({E(z,x)})$, where $E(z,x)$ is the exponent function of the two points, the gradient is scaled by the kernel value itself. Such cases are the RBF and Laplacian kernels with $E(z,x)=- \gamma \|z - x\|^2$ and $E(z,x)=- \gamma \|z - x\|_1$ respectively. Specifically, the gradient of the kernel similarity in Eq.~\eqref{eq:constraint_derivative} between the candidate solution $z$ and a point $x_j$ belonging to either the source or the target cluster is:
\begin{equation}
    \label{eq:exponential_derivative}
    \nabla_{z} \exp\left(E(z,x_j)\right)
    =
    \exp\left(E(z,x_j)\right)\nabla_{z}E(z,x_j).
\end{equation}
Consequently, the exponential decay of the kernel with distance can lead to numerical underflow and vanishing gradients.

To resolve this numerical stability issue, we derive equivalent reformulations that operate in the logarithmic domain, applying the log-sum-exp trick~\cite{murphy2012machine}. 
Specifically, the log-average similarity for a cluster $C$ is computed by factoring out the largest exponent $E_{\max}(z) = \max\limits_{j \in C} E(z, x_j)$ from the sum of kernel evaluations and then applying the logarithm yielding

\begin{equation}
    \log \bar{k}_C(z) = E_{\max}(z) + \log \sum_{j \in C} \exp\big(E(z, x_j) - E_{\max}(z)\big) - \log |C|.
\end{equation}
Crucially, this formulation simplifies the gradient to a sum weighted by the softmax function:
\begin{equation}
\label{eq:softmax}
    \nabla_z \log \bar{k}_C(z) = \sum_{j \in C} \underbrace{\frac{\exp(E(z,x_j))}{\sum_{l \in C} \exp(E(z, x_l))}}_{w_j} \nabla_z E(z,x_j).
\end{equation}
Finally, after rearranging the boundary constraint so that both sides contain only positive terms, its log-domain formulation is expressed as

\begin{equation}
CS_{\epsilon,\log}^{\mathcal{H}} = 
\left\{z\in\mathcal{X}:
    \begin{cases}
    \log \bar{k}_s(z) - \log\!\bigl(\bar{k}_t(z)+c_\epsilon\bigr) =0, & c_\epsilon\geq 0,\\[2mm]
    \log \bar{k}_t(z) - \log\!\bigl(\bar{k}_s(z)-c_\epsilon\bigr) =0, & c_\epsilon<0. 
    \end{cases}
\right\}.
\end{equation}
Therefore, $CS_{\epsilon,\log}^{\mathcal{H}} = CS_{\epsilon}^{\mathcal{H}}$, while the log-domain formulation avoids numerical stability problems (i.e. vanishing gradients) during gradient-based optimization.

\subsection{Polynomial kernel}

\begin{table}[t]
\centering
\caption{Kernel functions and corresponding counterfactual solutions.}
\label{tab:KernelFunctions}

\begin{tabular}{l@{\quad}l@{\quad}l@{\quad}}
\toprule
Kernel Type & Kernel Function & Counterfactual Solution \\
\midrule

Cosine & 
$k(x_i, x_j) = \frac{x_i ^\top x_j}{\|x_i\| \|x_j\|}$ &
$z^\star = \|y\| \left(\tilde{y}_{fixed} + \tilde{z}_{f,\parallel} + \tilde{z}_{f,\perp} \right)$ \\ 
\addlinespace[5pt]
Laplacian & 
$k(x_i, x_j) = \exp\big(- \gamma \|x_i - x_j\|_1 \big)$ &
$\begin{aligned}
z_f^\star = &\arg\min\limits_{z_f} D_{\mathrm{LogCosh}}(y,z) \\
&\text{ s.t. } z \in CS_{\epsilon, \log}^{\mathcal{H}}
\end{aligned}$ \\
\addlinespace[5pt]
Linear & $k(x_i, x_j) = x_i ^\top x_j$ &
$z_f^\star = y_f - \frac{y_f^\top v_f - (c_\epsilon - y_{\mathrm{fixed}}^\top v_{\mathrm{fixed}})}{\|v_f\|^2} \, v_f$ \\
\addlinespace[5pt]
Polynomial & 
$k(x_i, x_j) = \big(\gamma (x_i^\top x_j) + c_0 \big)^{deg}$ &
$\begin{aligned}
z_f^\star = &\arg\min\limits_{z_f}
(\gamma \|z\|^2 + c_0)^{deg} \\
& - 2(\gamma y^\top z + c_0)^{deg} \\
&\text{ s.t. } z \in CS_{\epsilon}^{\mathcal{H}}
\end{aligned}$ \\
\addlinespace[5pt]
RBF &
$k(x_i, x_j) = \exp\big(-\gamma \|x_i - x_j\|^2\big)$ &
$\begin{aligned}
z_f^\star = &\arg\min\limits_{z_f} \|y-z\|^2 \\
&\text{ s.t. } z \in CS_{\epsilon,\log}^{\mathcal{H}}
\end{aligned}$ \\
\bottomrule
\end{tabular}

\end{table}

For general cases where kernels may not admit further structural simplifications, the counterfactual problem must be solved using the original formulation in Eq.~\eqref{eq:final_kernel_cfe_problem}. Such a case is observed in the polynomial kernel, for which both terms of the objective remain input-dependent and nonlinear.

The polynomial kernel, defined as $k(y, z) =
\left(\gamma y^{\top}z+c_0\right)^{deg}$, implicitly maps the input vectors into a nonlinear feature space. Substituting this kernel in Eq.~\eqref{eq:kernel_objective}, the objective can be written as
\begin{equation}
\label{eq:polynomial_objective}
J(z)
=
\left(\gamma \| z\|^2+c_0\right)^{deg}
-
2\left(\gamma y^{\top}z+c_0\right)^{deg},
\end{equation}
where $\gamma$ is a scaling parameter, $\deg$ denotes the degree of the polynomial kernel, and $c_0$ is an additive constant that controls the relative influence of lower-order terms. The polynomial objective function in Eq.~\ref{eq:polynomial_objective} consists of a positive self-similarity term $\left(\gamma \| z\|^2+c_0\right)^{deg}$ and a negative cross-similarity term $2\left(\gamma y^{\top}z+c_0\right)^{deg}$. Since the positive term grows with the order of $\|z\|^{2deg}$, whereas the negative term grows with the order of $\|z\|^{deg}$, it can be proved that the objective is bounded from below and has a global minimum~\cite{bajbar2015coercive}.

Overall, the linear and cosine kernels permit analytical solutions, the RBF and Laplacian kernels reduce the objective to input-space distance minimization under log-domain boundary constraints, and the polynomial kernel retains the complete kernel-space objective and requires constrained numerical optimization. Table~\ref{tab:KernelFunctions} provides a consolidated overview of these formulations.

\begin{figure}[h]
\centering

\begin{subfigure}{0.59\textwidth}
    \centering
    \includegraphics[width=\linewidth]{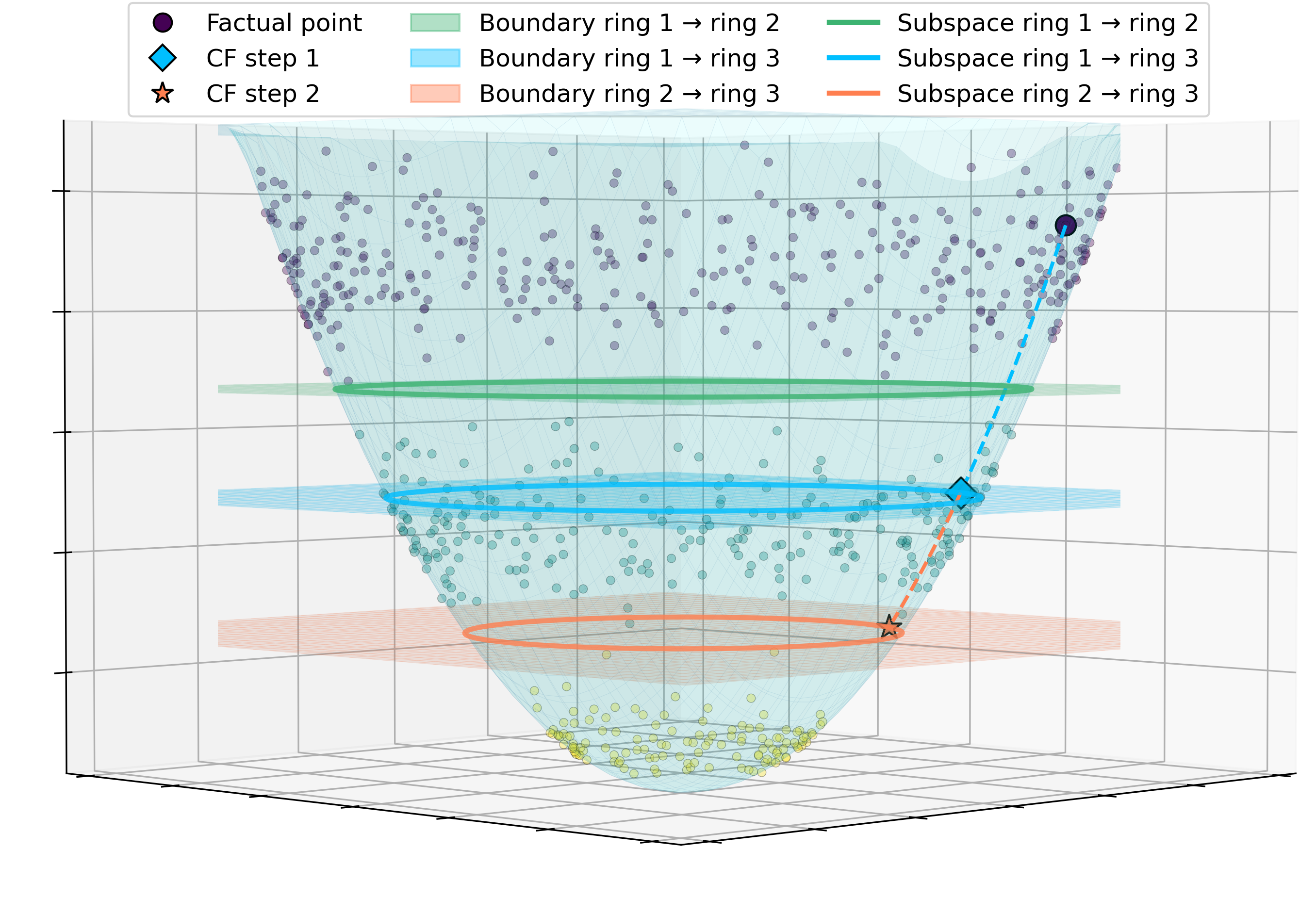}
    \caption{Iterative CFE trajectory in the kernel-induced feature space.}
    \label{fig:three_rings_3d}
\end{subfigure}
\hfill
\begin{subfigure}{0.38\textwidth}
    \centering
    \raisebox{0.2cm}{\includegraphics[width=\linewidth]{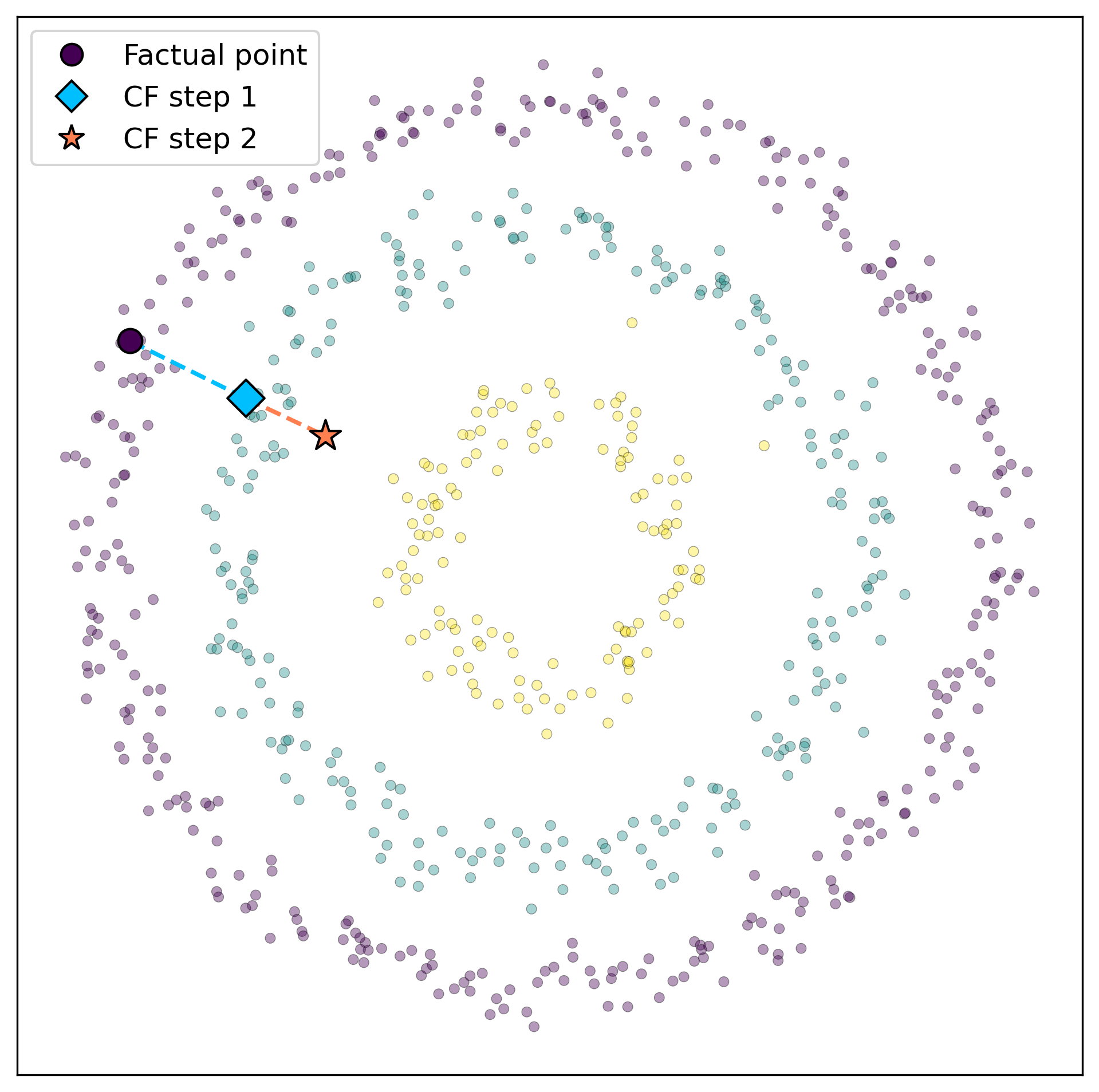}
    }
    \caption{Corresponding CFE trajectory in the input space.}
    \label{fig:three_rings_2d}
\end{subfigure}

\caption{Illustration of the iterative CFE generation procedure on the three-ring dataset (purple, blue, and yellow clusters), shown in (a) feature space and (b) input space. The factual instance is depicted as a purple point, the first candidate CFE as a blue diamond, and the final CFE as an orange star.}

\label{fig:three_rings}
\end{figure}

\section{Multiple clusters case}
\label{sec:algorithm}

An interesting issue arising in the two-cluster scenario considered so far is how to handle the presence of an intermediate cluster between the source and target clusters. In particular, Fig.~\ref{fig:three_rings_3d} illustrates the process of computing a CFE for a data instance in the outer ring (purple cluster) with the goal of obtaining a CFE in the inner ring (yellow cluster), rather than in the intermediate cluster (blue points). Since the proposed formulation considers clusters in pairs, the resulting CFE could potentially lie in the inbetween region (Fig.~\ref{fig:three_rings_3d} blue points cluster). Therefore, an additional mechanism is required to guide the search beyond intermediate clusters so that CFE $z$ is correctly assigned to the desired target cluster.

As already mentioned, the multi-cluster setting is challenging to address. Therefore, we propose a heuristic approach to handle this setting, as described in Alg.~\ref{alg:method}. The proposed method initially solves Eq. \eqref{eq:final_kernel_cfe_problem} with the objective of reassigning a factual point from a source cluster to a desired target cluster. Once a candidate CFE is obtained, its actual assignment is evaluated to determine whether it belongs to the target cluster. To prevent the search from revisiting previously explored clusters and potentially cycling between them, we maintain a visited set. At each iteration, candidate CFEs are only allowed to transition to clusters that have not yet been visited, thereby enforcing forward progress toward the target cluster. If the candidate CFE is assigned to an intermediate cluster instead of the desired target, the procedure is repeated. Specifically, the point $z$ becomes the new starting point and is assigned to the intermediate cluster, which now serves as the source. The optimization is then performed between the current source and target and the iterative procedure ends when a CFE is assigned to the desired target cluster.

\begin{algorithm}[t]
\small
\begin{algorithmic}[1]

\Require $y$ (factual instance)
\Require $k(\cdot,\cdot)$ (kernel function)
\Require $C_s$ (source cluster)
\Require $C_t$ (target cluster)
\Require $\mathcal{C}=\{C_1,\ldots,C_k\}$ (set of clusters)

\vspace{0.2em}
\hrule
\vspace{0.2em}

\State $z \gets y$ \Comment{Initialize CFE candidate}
\State $C_{\text{curr}} \gets C_s$ \Comment{Initialize current cluster}
%\State $\mathcal{V} \gets \{C_s\}$ \Comment{Visited cluster set}
\State $\mathcal{V} \gets \emptyset$ \Comment{Initialization of visited cluster set}
\While{$C_{\text{curr}} \neq C_t$} 
    \State $\mathcal{V} \gets \mathcal{V} \cup \{C_{\text{curr}}\}$ \Comment{Mark cluster as visited}
    
    \State $z_{\text{next}} \gets $ compute CFE between $C_{\text{curr}}$ and $C_t$ \Comment{Solve Eq.~\eqref{eq:final_kernel_cfe_problem}}
    
    % \State $C_{\text{next}} \gets \text{assigned cluster of } z_{\text{next}}$ \Comment{Nearest unvisited cluster in feature space}

    \State
    $C_{\mathrm{next}} \gets 
    \arg\min\limits_{C \in \mathcal{C}\setminus\mathcal{V}}
    \|\phi(z_{\mathrm{next}})-m_C\|_{\mathcal{H}}^2$
    \Comment{Nearest unvisited cluster}
    
    \State $z \gets z_{\text{next}}$ \Comment{Update current solution}
    \State $C_{\text{curr}} \gets C_{\text{next}}$ \Comment{Move to next cluster}
    
    %\State $\mathcal{V} \gets \mathcal{V} \cup \{C_{\text{curr}}\}$ \Comment{Mark cluster as visited}
\EndWhile
\State \Return $z$ 

\end{algorithmic}
\caption{Iterative Counterfactual Generation for Kernel $k$-Means}
\label{alg:method}
\end{algorithm}

This iterative process is illustrated using the three-ring example in both the kernel space and the original input space in Fig.~\ref{fig:three_rings_3d} and Fig.~\ref{fig:three_rings_2d}, respectively. The factual instance (shown as a purple point) initially belongs to the outer-ring, while the inner ring is specified as the target. In the first iteration, the method produces a candidate CFE (blue diamond) that is assigned to an intermediate ring (blue points) rather than the desired target cluster. Upon detecting this intermediate assignment, the algorithm proceeds iteratively: the intermediate cluster is treated as the new source, and a subsequent optimization step is performed. This process ultimately yields the final CFE (orange star), which is successfully assigned to the target cluster.

It should be noted that the proposed heuristic algorithm always terminates and prevents cycles in which candidate CFE solutions alternate between clusters, through the incorporation of a visited cluster set. However, as a heuristic approach, its main limitation is that the final counterfactual solution is not guaranteed to belong to the desired target cluster. Therefore, in the multi-cluster setting, it is recommended to verify that the final candidate solution is indeed assigned to the specified target cluster.

\section{Experiments}
\label{sec:experiments}

The experimental evaluation of the proposed methodology is performed on both synthetic and real world benchmark datasets.\footnote{Machine speciﬁcations: Ryzen AI Max+ 395 CPU at 5.18GHz and 32GB of RAM.} We first provide visual demonstrations of our approach on 2D synthetic datasets across each kernel. Additionally, we illustrate our method on the 256-dimensional USPS handwritten digits dataset, where we generate counterfactuals that transform digits of one class into another. This demonstration showcases the evolution of the resulting images and their pixel-level differences from the factual, as the plausibility parameter $\epsilon$ increases. Then, a quantitative empirical evaluation is conducted on several real-world datasets, benchmarking the CFE solution produced by the proposed approach against DiCE~\cite{mothilal2020explaining}, clustering Baycon~\cite{spagnol2024counterfactual} and the Nearest Neighbor (NN) baseline in the feature space.

In practice, instead of $\epsilon=0$, we use a very small positive value, i.e., $\epsilon=10^{-6}$, to prevent solutions from lying on the decision boundary where cluster assignment is ambiguous. For simplicity of presentation, we denote this setting as $\epsilon=0$ throughout the experiments. It should be noted that the optimization objective for RBF, Laplacian and polynomial kernels was performed using the \href{https://docs.scipy.org/doc/scipy/reference/generated/scipy.optimize.minimize.html}{\texttt{minimize}} function from the \href{https://docs.scipy.org/doc/scipy/index.html}{SciPy} library~\cite{2020SciPy-NMeth} with the SLSQP method. The maximum number of iterations was set to $1000$, and the solver tolerance was set to $10^{-6}$. Finally, the canditate CFE was initialized at the factual instance $y$ for the optimization procedure.

\subsection{Visual demonstrations}
\label{subsec:synthetic_demonstrations}

We apply our methodology to a series of 2D synthetic datasets. Rather than evaluating all kernels on a single synthetic dataset, we pair each kernel with a dataset specifically designed to highlight its characteristic properties (e.g., Gaussian blobs for linear kernel, angular clusters for cosine kernel, XOR for polynomial kernel, and concentric rings for both RBF and Laplacian kernels). For these demonstrations, we set $\epsilon = 0$ and applied no feature masks to more clearly illustrate the CFE solution identified in each case. 

%Additionally, we applied no feature masks to more clearly illustrate the CFE solution identified in each case.

% For these demonstrations, \kv{we set $\epsilon$ to a small positive value to avoid arbitrary cluster assignments, i.e., $\epsilon = 1e^{-6}$.}  

\begin{figure}[!t]
\centering

% --- Legend (top row) ---
\includegraphics[width=0.26\textwidth]{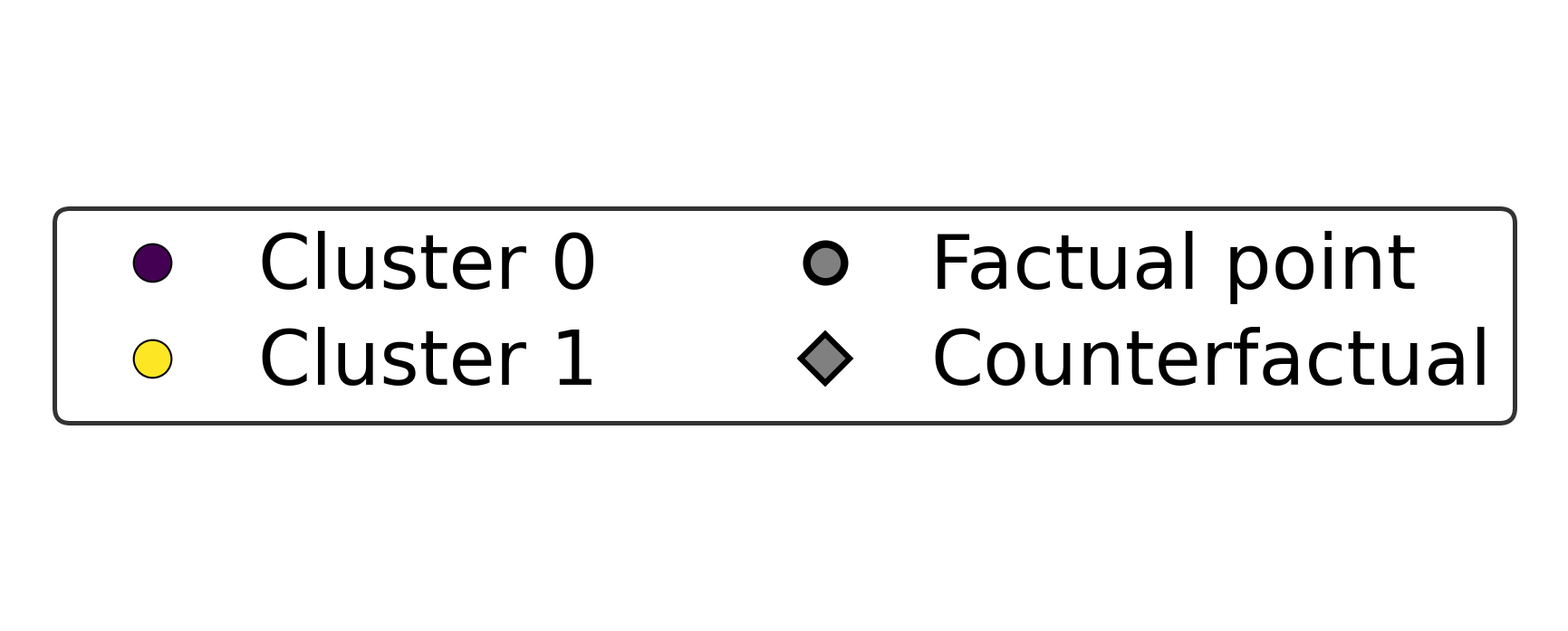}
\vspace{-0.8em}

% --- Row 1: 3 figures ---
\begin{subfigure}[t]{0.32\textwidth}
    \centering
    \includegraphics[width=\linewidth]{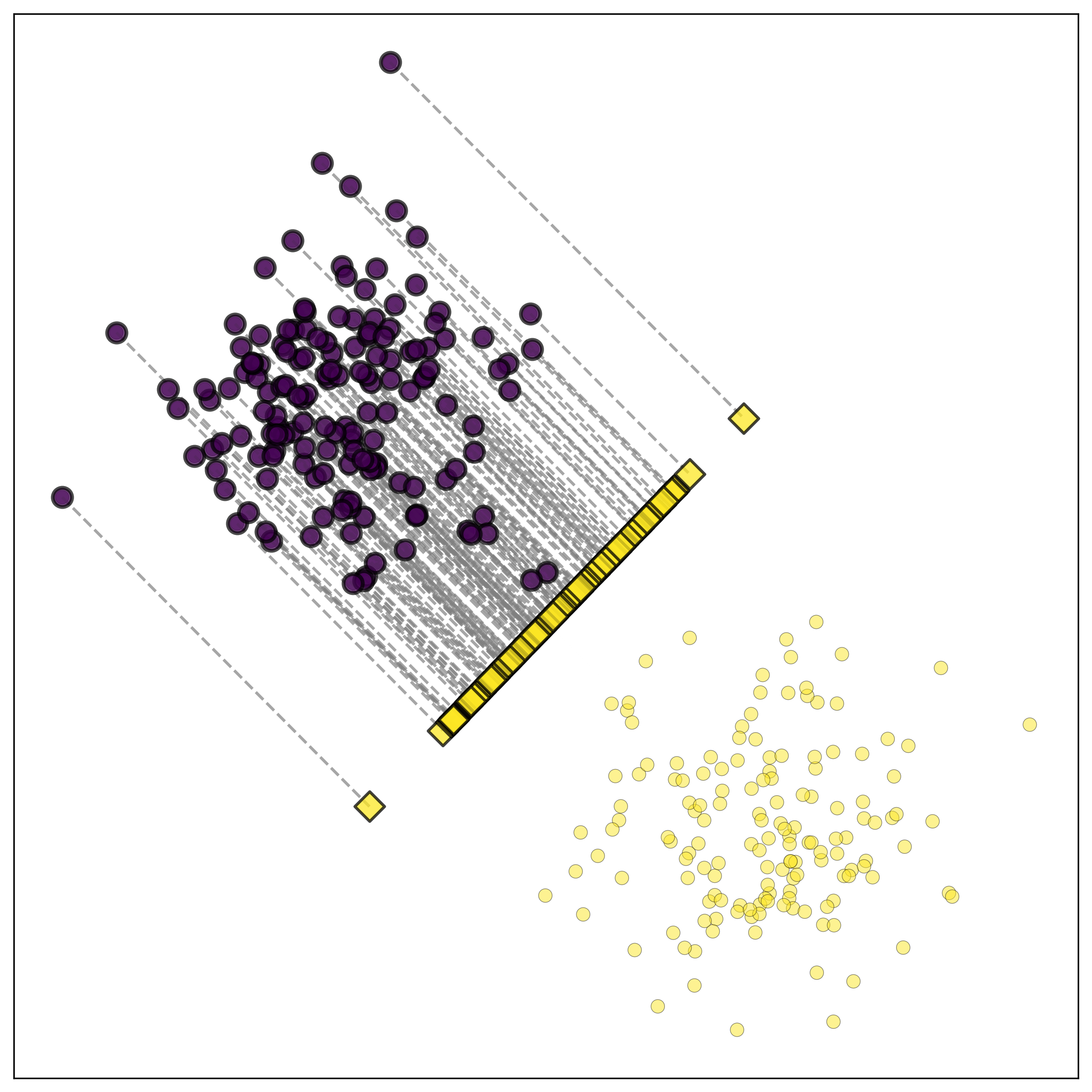}
    \caption{Linear kernel on Gaussian blobs.}
    \label{fig:synthetic_linear}
\end{subfigure}
\hfill
\begin{subfigure}[t]{0.32\textwidth}
    \centering
    \includegraphics[width=\linewidth]{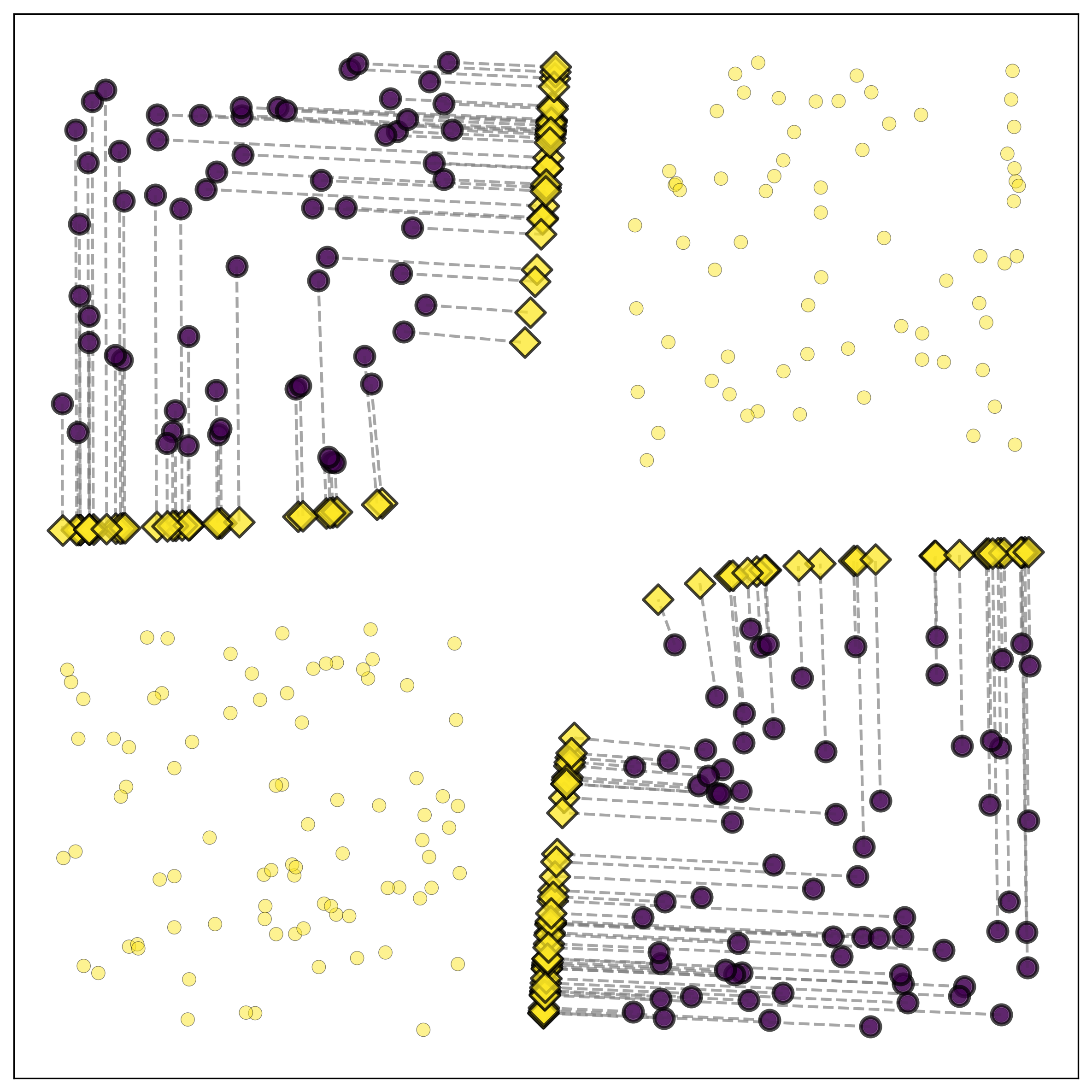}
    \caption{Polynomial kernel on the XOR dataset.}
    \label{fig:synthetic_polynomial}
\end{subfigure}
\hfill
\begin{subfigure}[t]{0.32\textwidth}
    \centering
    \includegraphics[width=\linewidth]{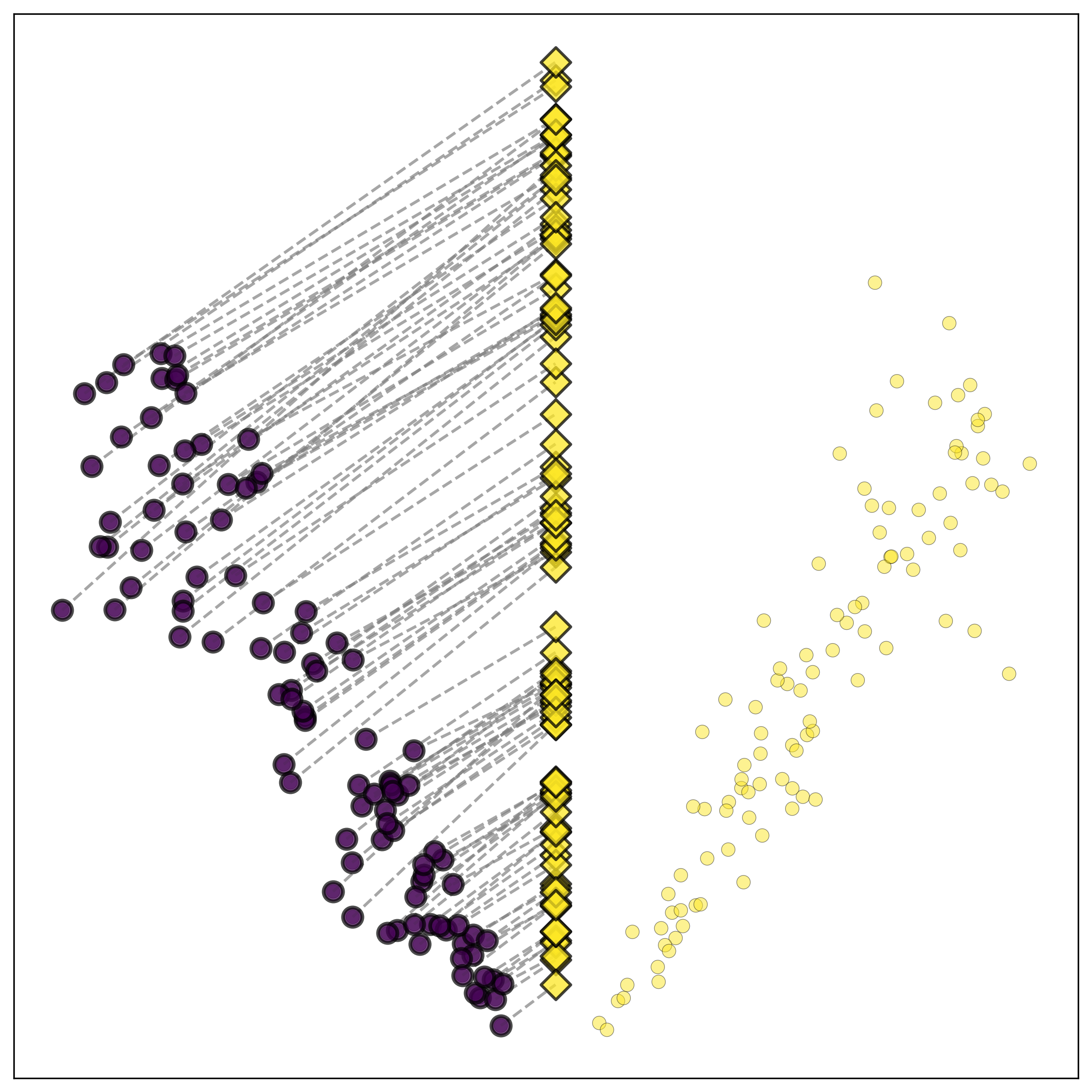}
    \caption{Cosine kernel on angular clusters.}
    \label{fig:synthetic_cosine}
\end{subfigure}

\vspace{0.5em}

% --- Row 2: 2 figures (centered) ---
\begin{subfigure}[t]{0.32\textwidth}
    \centering
    \includegraphics[width=\linewidth]{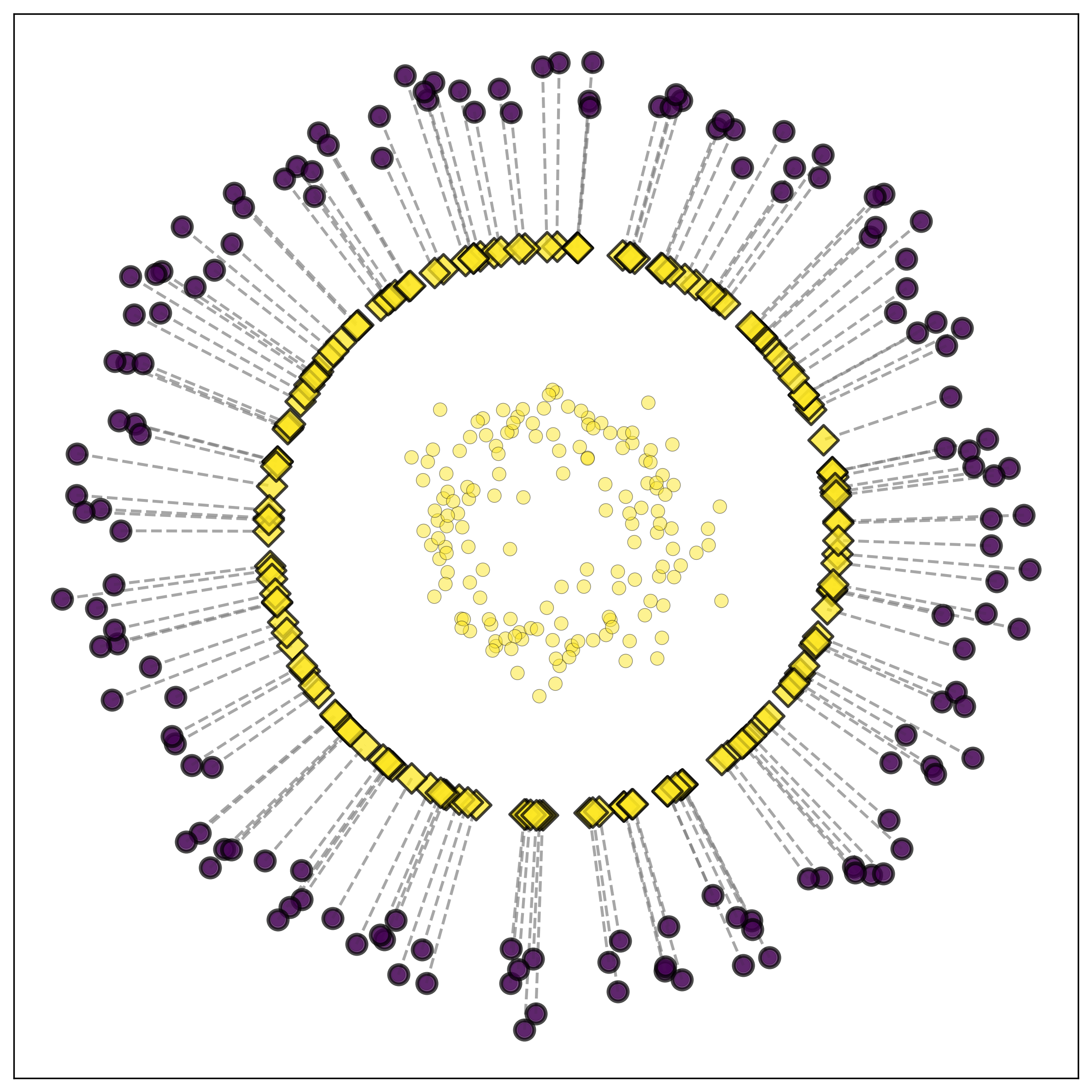}
    \caption{RBF kernel on concentric rings.}
    \label{fig:synthetic_rbf}
\end{subfigure}
\hspace{0.05\textwidth}
\begin{subfigure}[t]{0.32\textwidth}
    \centering
    \includegraphics[width=\linewidth]{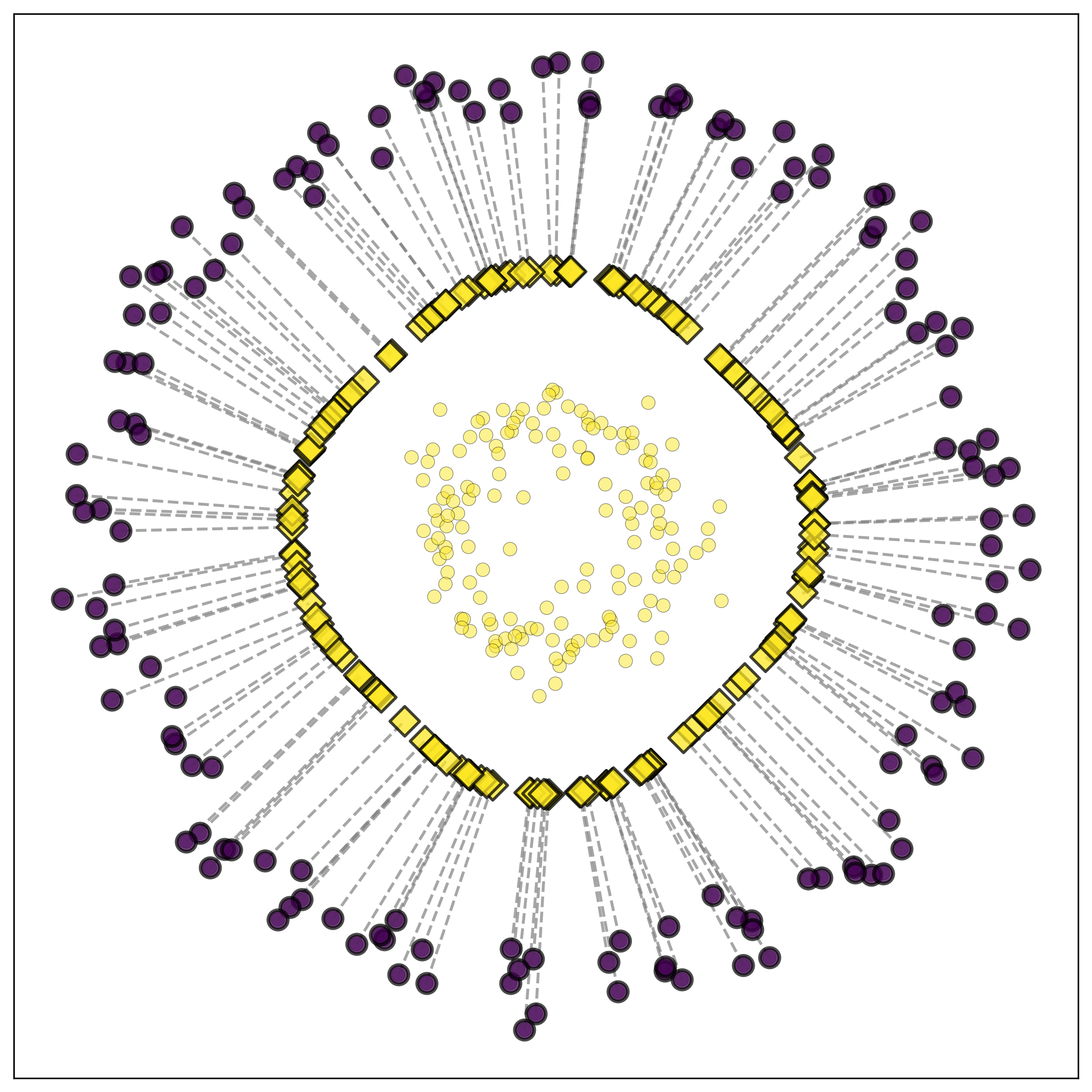}

    \caption{Laplacian kernel on concentric rings.}
    \label{fig:synthetic_laplacian}
\end{subfigure}

\caption{CFE trajectories for different kernels on 2D synthetic datasets: Gaussian blobs (linear), XOR (polynomial), angular clusters (cosine), and concentric rings (RBF and Laplacian). Purple circles denote factual instances, yellow diamonds their corresponding CFEs, and dashed grey lines connect each factual to its CFE.}

\label{fig:all_kernels}
\end{figure}

For the linear kernel, the generated CFEs lie on the separating hyperplane of the two Gaussian clusters. Each CFE is obtained by projecting the factual point onto the boundary, corresponding to the smallest change required to assign the CFE point to the target cluster (Fig.~\ref{fig:synthetic_linear}). Moving to the polynomial kernel of degree 2 on the XOR dataset, the CFEs form a non-linear, hyperbolic boundary that reflects the structure of the two clusters, with each counterfactual located at the closest point to its factual (Fig.~\ref{fig:synthetic_polynomial}). The cosine kernel is evaluated on two clusters placed at different angles from the origin. Since this kernel measures similarity based on the angle between vectors, the resulting counterfactuals lie along an angular boundary defined with respect to the origin, and each counterfactual is obtained by rotating its factual around the origin until it reaches the closest point of the boundary (Fig.~\ref{fig:synthetic_cosine}). For the RBF kernel, a dataset of concentric rings is used, where the corresponding CFEs, lie on an intermediate ring separating the two clusters (Fig.~\ref{fig:synthetic_rbf}). Finally, applying the Laplacian kernel to the same concentric rings dataset produces a diamond shaped boundary, reflecting the Manhattan distance and contrasting with the smoother RBF boundary (Fig.~\ref{fig:synthetic_laplacian}).

\begin{figure}[!t]
\centering

% --- Legend (top row) ---
\includegraphics[width=0.4\textwidth]{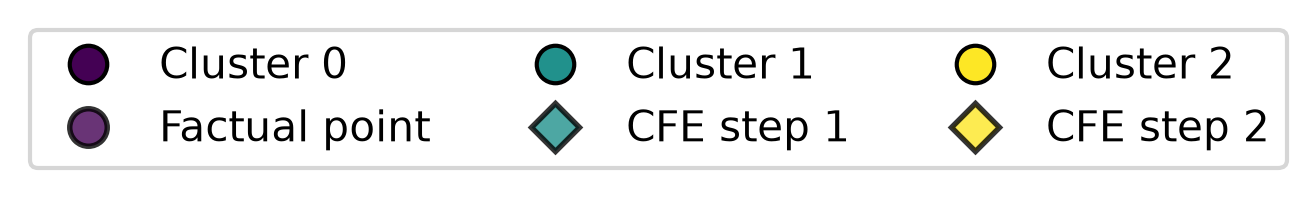}
\vspace{0em}

% --- Row 1: 3 figures ---
\begin{subfigure}[t]{0.32\textwidth}
    \centering
    \includegraphics[width=\linewidth]{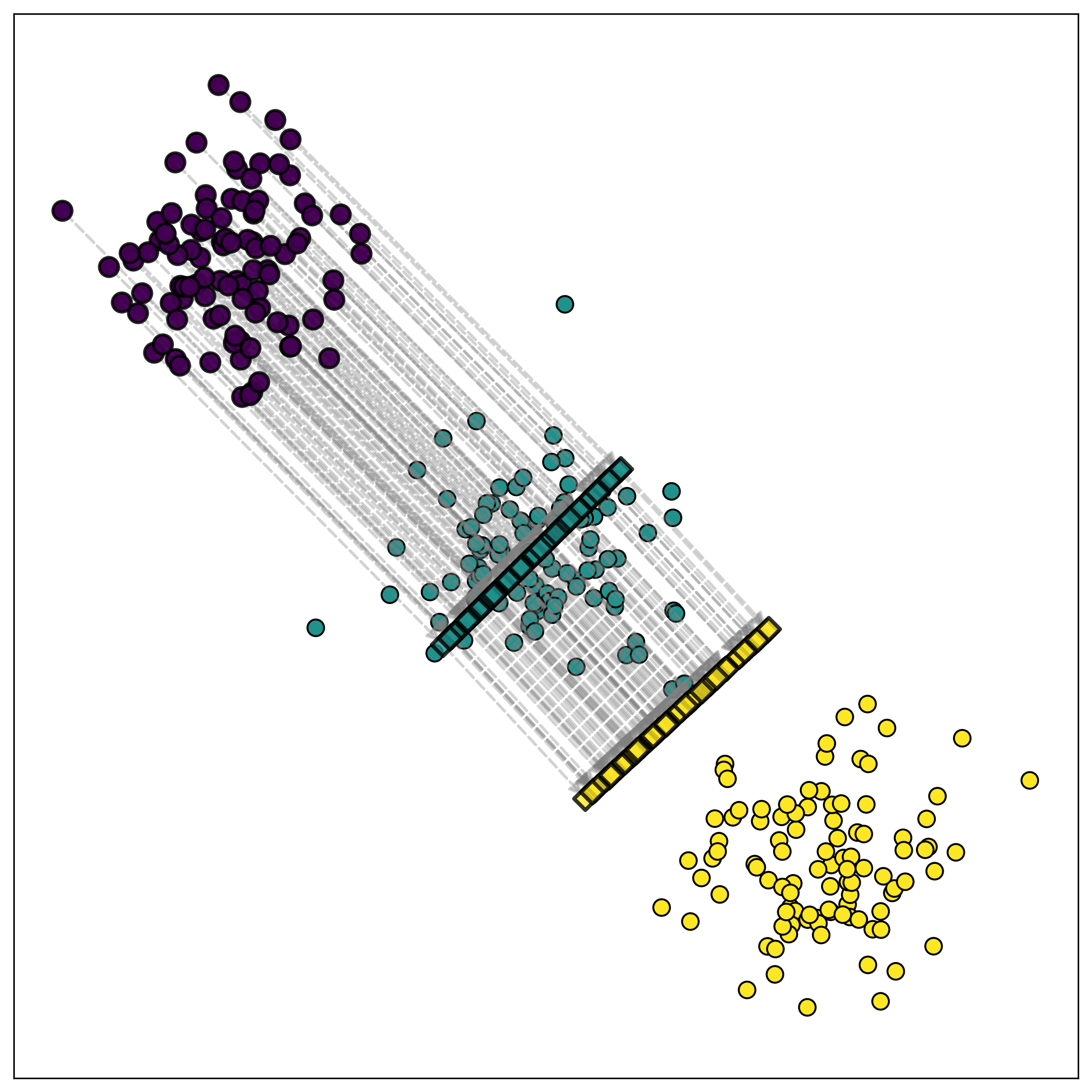}
    \caption{Linear kernel on Gaussian blobs.}
    \label{fig:multi_synthetic_linear}
\end{subfigure}
\hfill
\begin{subfigure}[t]{0.32\textwidth}
    \centering
    \includegraphics[width=\linewidth]{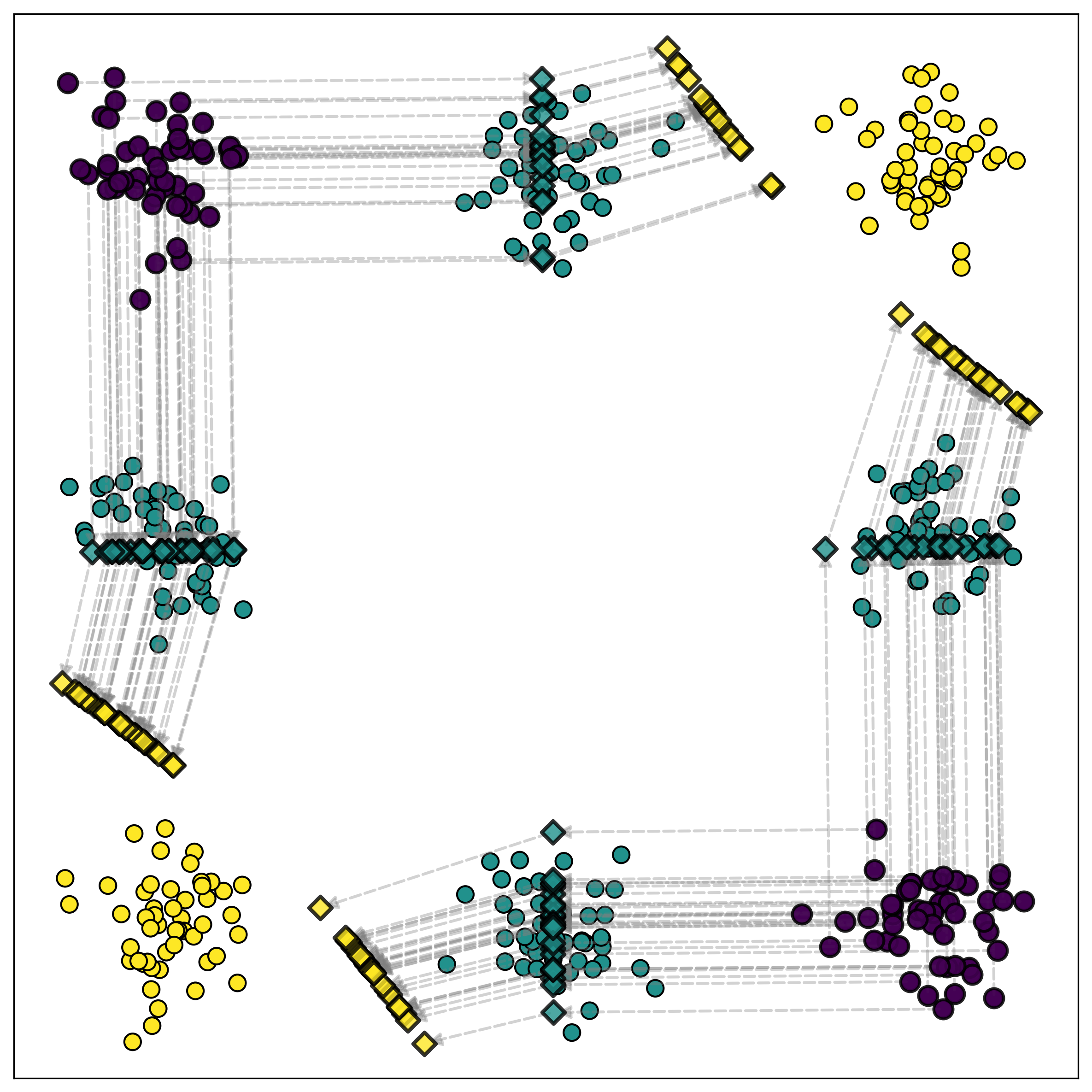}
    \caption{Polynomial kernel on the XOR dataset.}
    \label{fig:multi_synthetic_polynomial}
\end{subfigure}
\hfill
\begin{subfigure}[t]{0.32\textwidth}
    \centering
    \includegraphics[width=\linewidth]{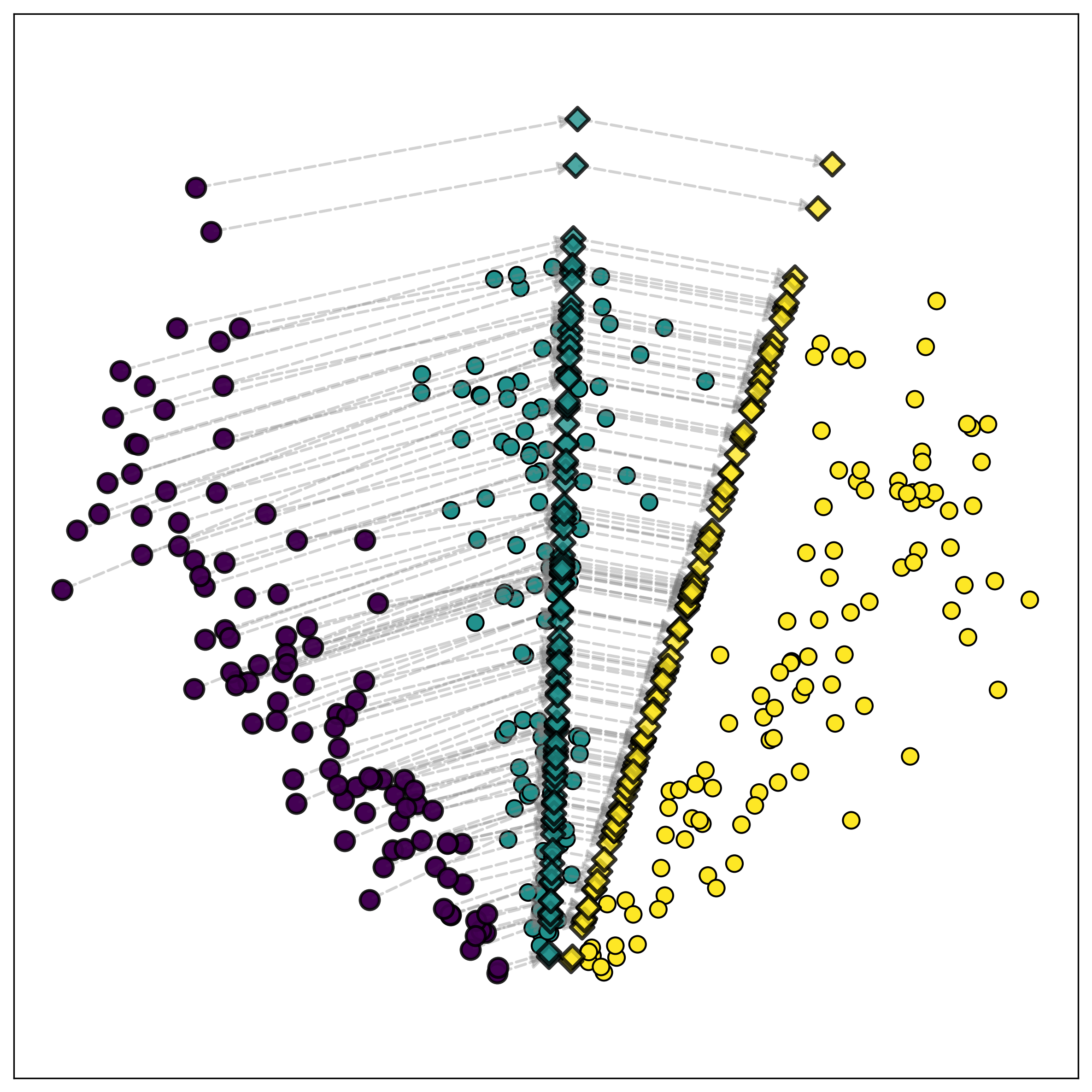}
    \caption{Cosine kernel on angular clusters.}
    \label{fig:multi_synthetic_cosine}
\end{subfigure}

\vspace{0.5em}

% --- Row 2: 2 figures (centered) ---
\begin{subfigure}[t]{0.32\textwidth}
    \centering
    \includegraphics[width=\linewidth]{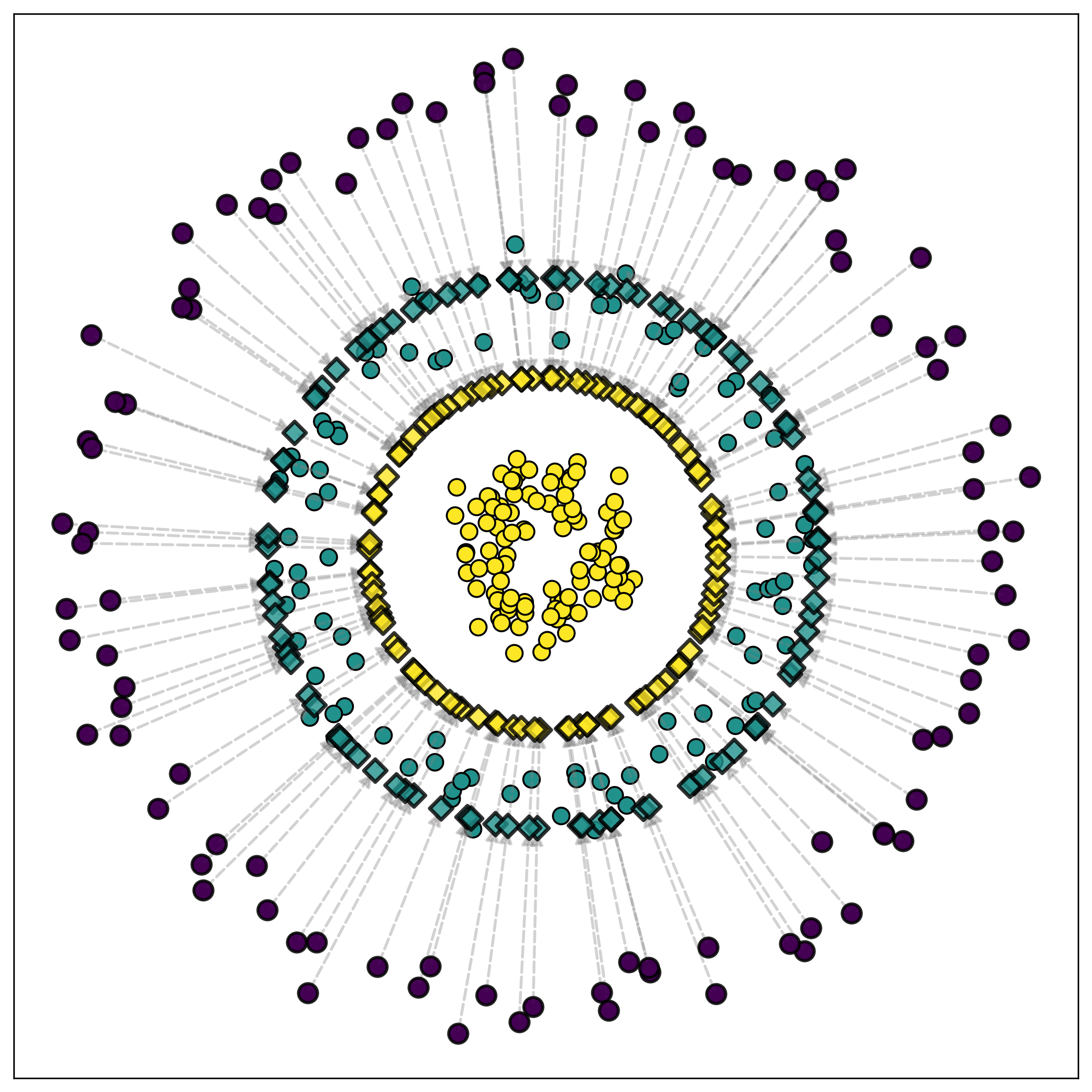}
    \caption{RBF kernel on concentric rings.}
    \label{fig:multi_synthetic_rbf}
\end{subfigure}
\hspace{0.05\textwidth}
\begin{subfigure}[t]{0.32\textwidth}
    \centering
    \includegraphics[width=\linewidth]{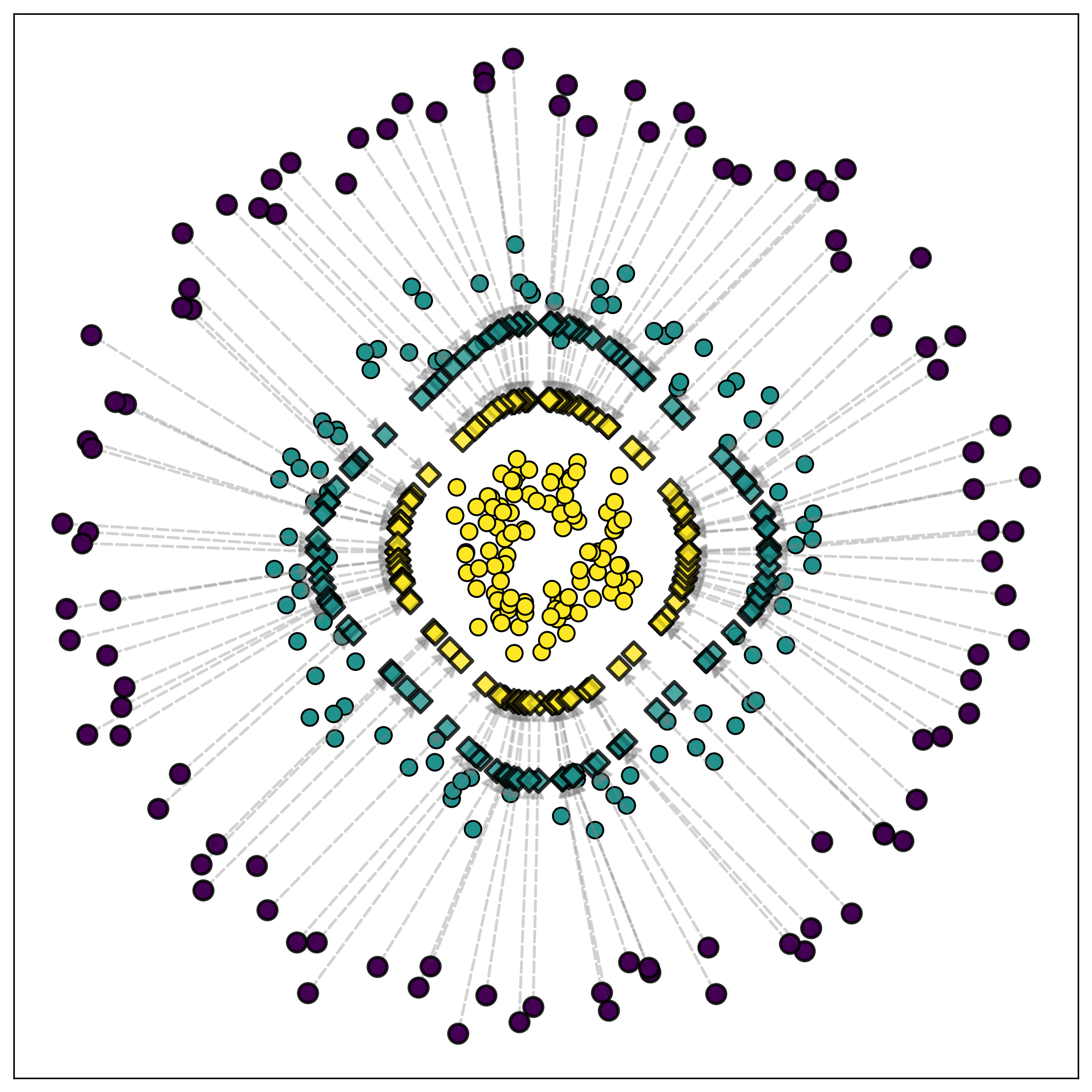}
    \caption{Laplacian kernel on concentric rings.}
    \label{fig:multi_synthetic_laplacian}
\end{subfigure}

\caption{Iterative CFE trajectories for different kernels on three-cluster synthetic datasets. Purple, teal, and yellow circles denote the source, intermediate, and target clusters, respectively. Teal and yellow diamonds represent CFEs obtained in the first and second iterations, while dashed grey lines connect the successive steps.}
\label{fig:all_kernels_multi}
\end{figure}

To illustrate the multi-cluster case, and the effectiveness of the proposed Alg.~\ref{alg:method}, we consider three-cluster versions of the synthetic datasets presented above, introducing an intermediate cluster between the source and target for each kernel. Fig.~\ref{fig:all_kernels_multi} illustrates the corresponding iterative CFE trajectories, using each data point from the source as a factual instance. The source, intermediate, and target clusters are depicted in purple, teal, and yellow, respectively. The teal diamonds represent the candidate CFEs obtained in the first iteration of the algorithm, while the yellow diamonds indicate the final CFEs, with dashed grey lines connecting the successive steps. In all cases, the initial CFEs are assigned to the intermediate cluster, which then becomes the new source for the subsequent optimization step. In all cases, the resulting CFEs successfully reach the desired target.

Furthermore, we utilize the well-known \usps{} dataset, a $10$-class dataset that contains grayscale images of handwritten digits, to demonstrate the CFE discovered by the proposed method. Each digit image is represented by a $256$-dimensional feature vector that contains the intensity values of a $16 \times 16$ grid of pixels. We restrict the experiment to the subset of images depicting the digits $3$ and $5$ and apply kernel $k$-means with the RBF kernel to partition this subset into two clusters. The cluster with the majority of images representing the digit $3$ is defined as the source $C_s$ and the cluster with the majority of images representing the digit $5$ as the target $C_t$.

\begin{figure}[t]
    \centering
    \resizebox{0.65\textwidth}{!}{

    \begin{minipage}{\textwidth}
    \centering

    % --- Row 1 ---
    \begin{subfigure}{0.32\textwidth}
        \includegraphics[width=\linewidth]{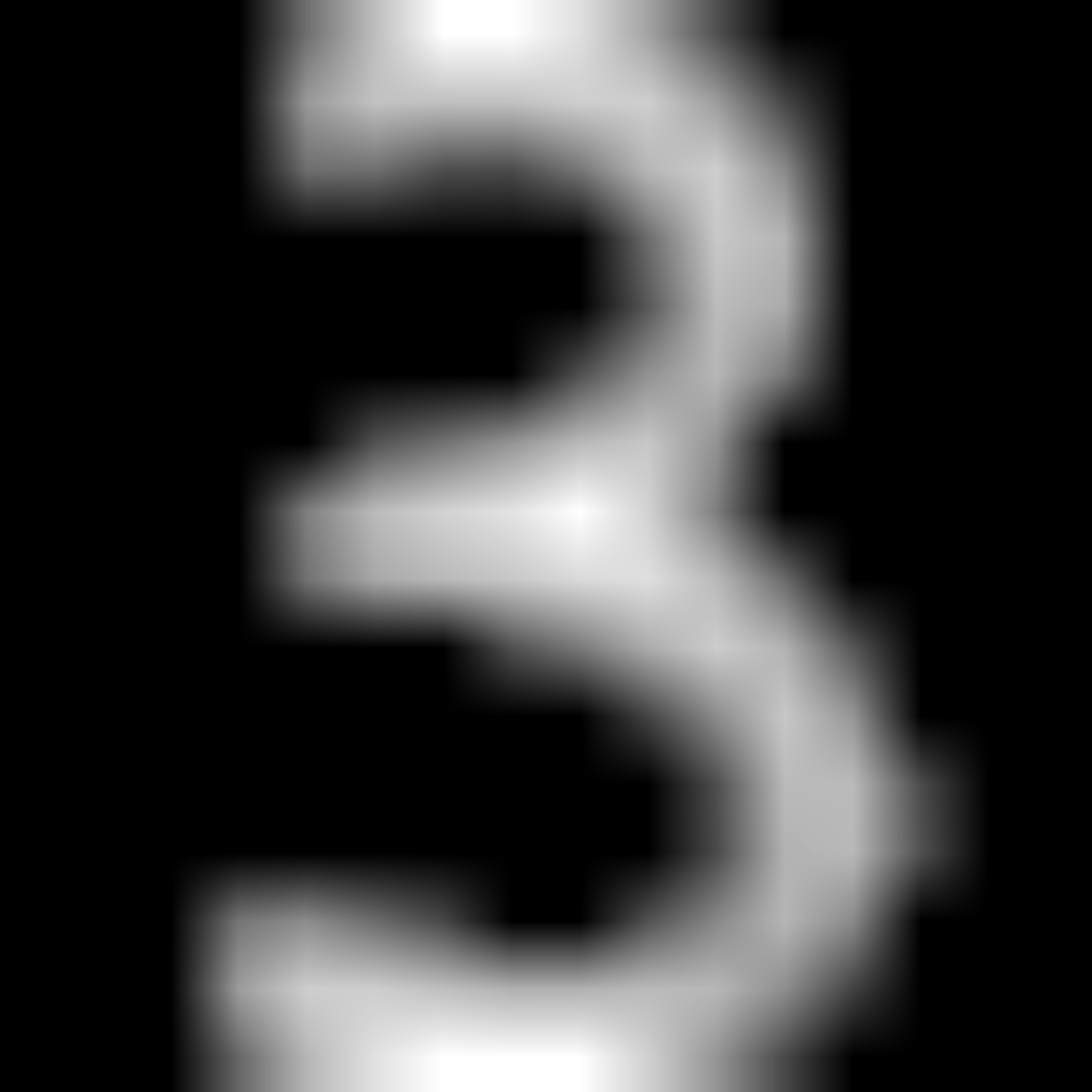}
        \caption{Factual Digit}
    \end{subfigure}\hfill

    \vspace{1em}

    % --- Row 2 ---
    \begin{subfigure}{0.32\textwidth}
        \includegraphics[width=\linewidth]{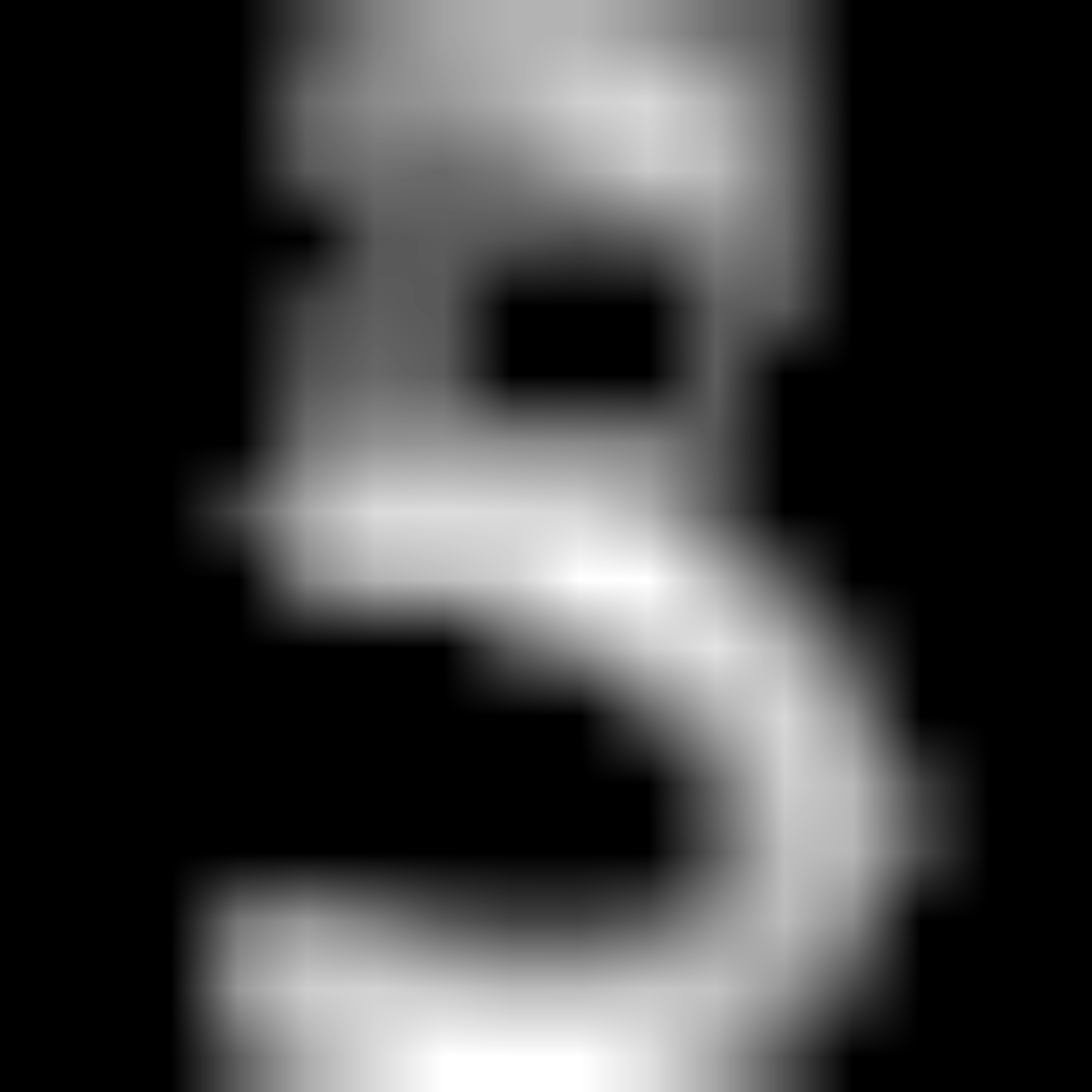}
        \caption{CFE ($\epsilon=0$)}
    \end{subfigure}\hfill
    \begin{subfigure}{0.32\textwidth}
        \includegraphics[width=\linewidth]{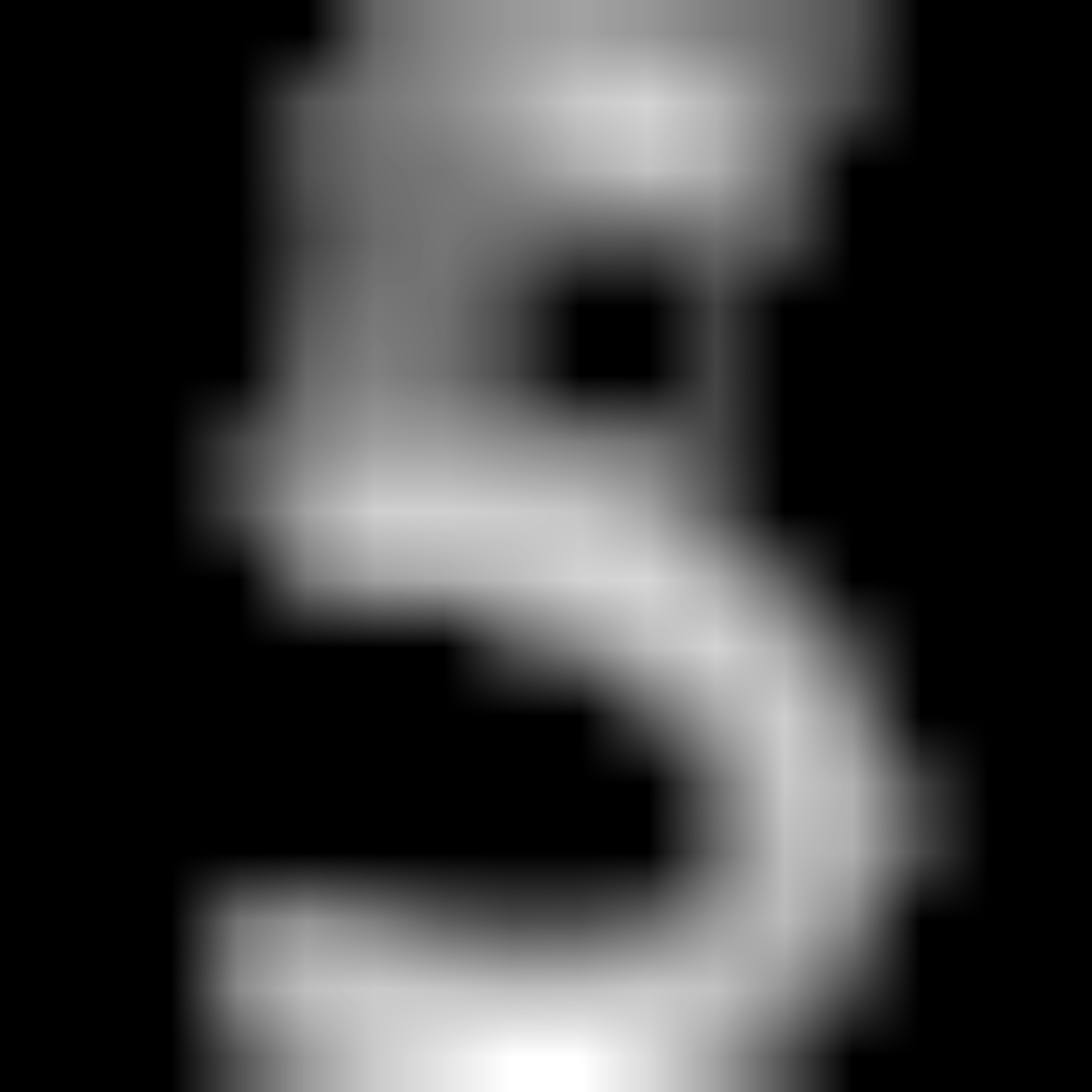}
        \caption{CFE ($\epsilon=0.5$)}
    \end{subfigure}\hfill
    \begin{subfigure}{0.32\textwidth}
        \includegraphics[width=\linewidth]{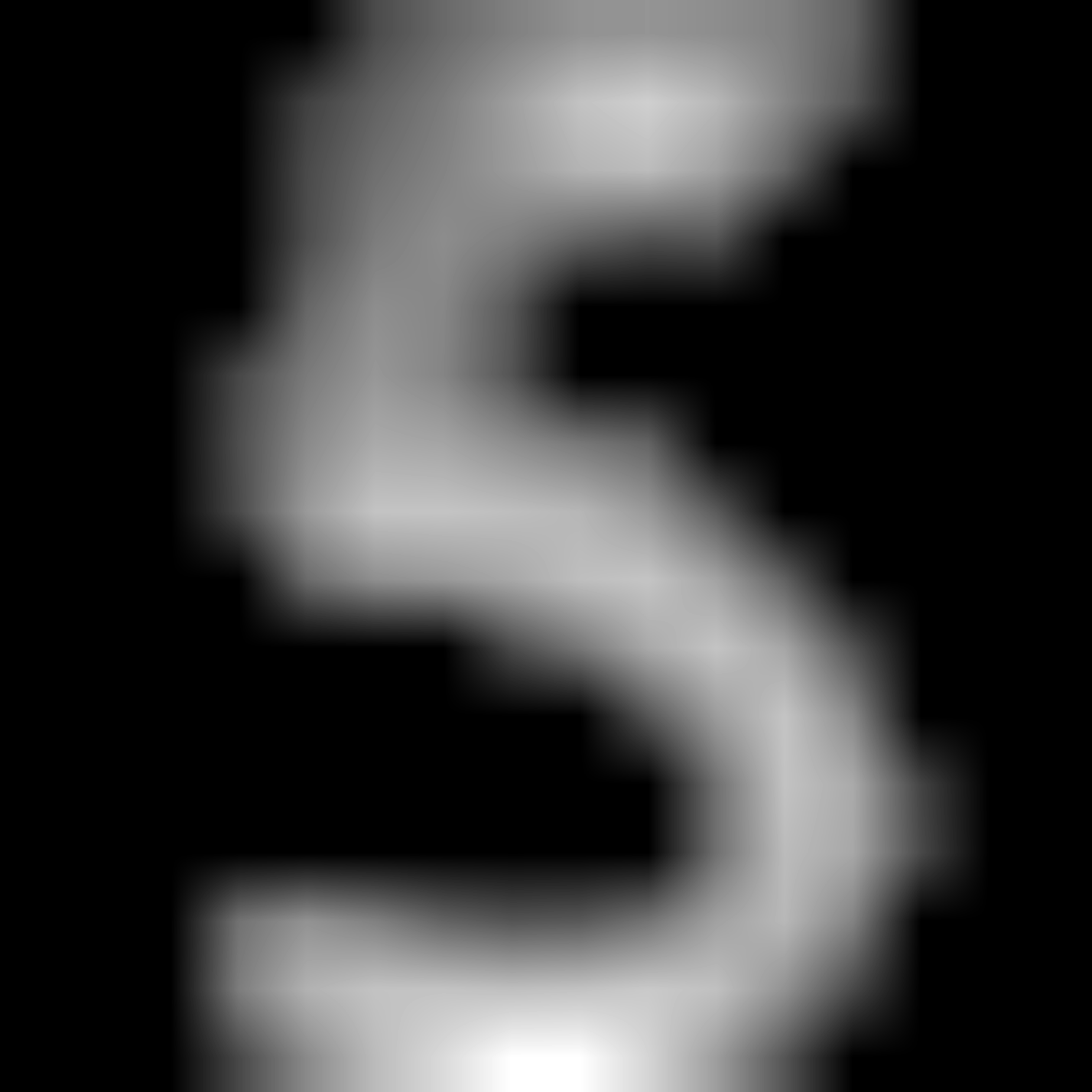}
        \caption{CFE ($\epsilon=1$)}
    \end{subfigure}

    \vspace{1em}

    % --- Row 3 ---
    \begin{subfigure}{0.32\textwidth}
        \includegraphics[width=\linewidth]{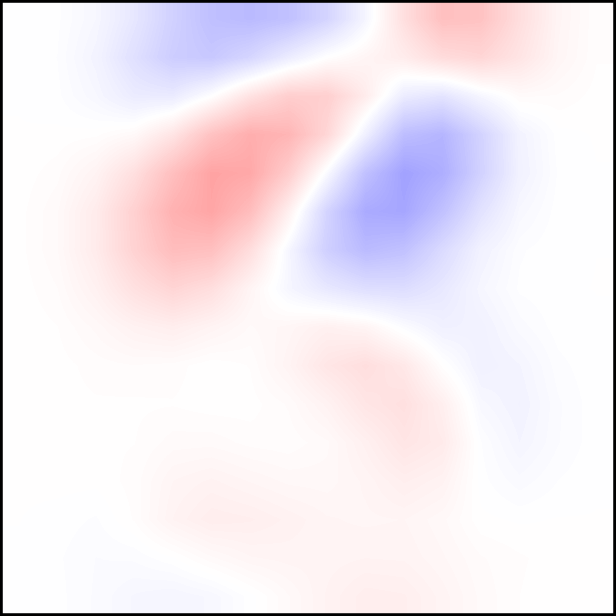}
        \caption{Diff. ($\epsilon=0$)}
    \end{subfigure}\hfill
    \begin{subfigure}{0.32\textwidth}
        \includegraphics[width=\linewidth]{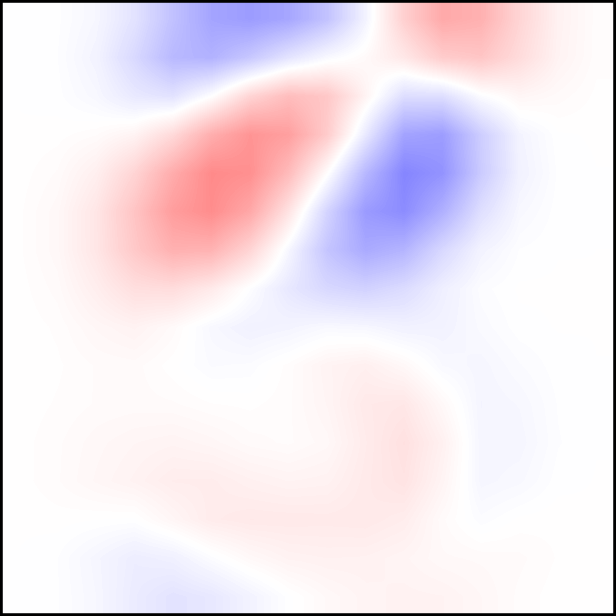}
        \caption{Diff. ($\epsilon=0.5$)}
    \end{subfigure}\hfill
    \begin{subfigure}{0.32\textwidth}
        \includegraphics[width=\linewidth]{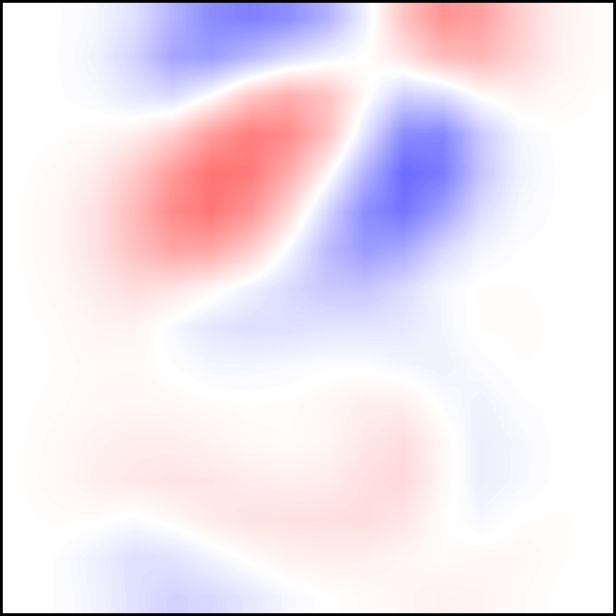}
        \caption{Diff. ($\epsilon=1$)}
    \end{subfigure}

    \end{minipage}

    } % end resizebox

    \caption{Illustrative example with images of the \usps{} dataset. Top row shows the factual image $y$. The middle row shows counterfactual images for values $\epsilon=0$, $\epsilon=0.5$ and $\epsilon=1$ respectively. The bottom row visualizes the difference between the corresponding counterfactual and the factual image (blue: negative, red: positive).}
    
    \label{fig:usps_digit}
\end{figure}

The top row image of Fig.~\ref{fig:usps_digit} presents a factual instance $y$ that belongs to the source cluster. Given $y$, we used Eq.~\eqref{eq:final_kernel_cfe_problem}, assuming no immutable features, to compute counterfactuals for increasing values of the plausibility factor $\epsilon \in \{0, 0.5, 1\}$. The images of the generated counterfactuals are presented in the middle row. It can be observed that when $\epsilon = 0$, the shape of the counterfactual digit is actually a blend of the digits $3$ and $5$, since the CFE lies on the cluster boundary in the feature space. As the value of $\epsilon$ increases, the shape of the counterfactual digit clearly corresponds to the digit $5$. Pixel-wise difference visualizations presented in the bottom row highlight the corresponding minimal changes. Red and blue indicate increases and decreases in intensity, respectively, between the counterfactual and factual images. It should be noted that, the characteristic upper-right curvature of the digit $3$ shape is suppressed, while the left vertical stroke of the digit $5$ shape is progressively pronounced.

\subsection{Empirical evaluation}
\label{subsec:empirical_evaluation}

\subsubsection{Real datasets}
The evaluation has been extended to several publicly available real-world datasets. The selected datasets contain various characteristics, such as the number of samples ($N$), the dimensionality ($d$) and the application domain. An overview of the datasets is provided in Table~\ref{tab:Datasets}.

\begin{table}[t]
    \footnotesize
    \centering
    \caption{Real-world datasets used in the experiments. $N$ represents the number of data instances, $d$ denotes the dimensionality of the features, and $K$ is the number of ground-truth classes}.
    \label{tab:Datasets}
       \begin{tabular}{l@{\quad}l@{\quad}c@{\quad}c@{\quad}c@{\quad}c}
        \toprule
        Dataset & Description & $N$ & $d$ & $K$ & Source\\
        \midrule
        \breast{} & Characteristics of breast cancer tumors & 569 & 30 & 2 & \cite{kelly2024uci} \\
        \digits{} & Handwritten digits & 1797 & 64 & 10 & \cite{kelly2024uci} \\
        \fmnist{} & Fashion product images & 70000 & 784 & 10 & \cite{xiao2017fashion} \\
        \glass{} & Chemical composition of glass samples & 214 & 9 & 7 & \cite{kelly2024uci} \\
        \iris{} & Characteristics of Iris flower species & 150 & 4 & 3 & \cite{kelly2024uci} \\
        \isolet{} & Speech recordings pronouncing letters & 7797 & 617 & 26 & \cite{kelly2024uci} \\
        \olivetti{} & Face images & 400 & 4096 & 40 & \cite{samaria1994parameterisation} \\
        \usps{} & Handwritten digits & 9298 & 256 & 10 & \cite{hull2002database} \\
        \wine{} & Chemical analysis of wines & 178 & 13 & 3 & \cite{kelly2024uci} \\
        \bottomrule
    \end{tabular}
\end{table}

Specifically, the utilized datasets can be grouped into four categories: (i) image datasets, (ii) biomedical and biological datasets, (iii) material and chemical analysis datasets, and (iv) speech datasets. The \emph{image datasets} include \digits{}, \usps{}, \fmnist{}, and \olivetti{}. The \digits{} and \usps{} datasets consist of handwritten digits with $10$ classes corresponding to the characters from $0$ to $9$. In \digits{}, each image has a resolution of $8\times8$, while in \usps{} are represented by $16\times16$ pixels. The \fmnist{} dataset contains $28\times28$ images of clothing products of $10$ categories. Additionally, the \olivetti{} dataset comprises $400$ grayscale face images of $40$ individuals, each image represented by $64\times64$ pixels. \emph{Biomedical and biological datasets} include \breast{} and \iris{}. The \breast{} dataset contains $569$ instances described by $30$ real-valued features computed from digitized images of breast tumor biopsies, corresponding to two diagnostic classes. Furthermore, the \iris{} dataset consists of $150$ samples of Iris flowers, characterized by $4$ morphological measurements of three species. The \emph{material and chemical analysis datasets} include \glass{} and \wine{}. The \glass{} dataset contains $214$ samples described by $9$ chemical attributes used to classify different types of glass. The \wine{} dataset includes $178$ wine samples characterized by $13$ properties and divided into three cultivars. Finally, the speech dataset \isolet{} comprises recordings of spoken letters of the English alphabet. Each instance is represented by a $617$-dimensional feature vector of spectral coefficients extracted from the speech signal, forming a multi-class letter recognition task.

\subsubsection{Experimental setup}
In order to ensure that all features contribute equally to the analysis and to prevent those with larger variances from dominating kernel-based distance computations, we apply min–max scaling to all datasets, rescaling feature values to the $[0,1]$ interval. This transformation also promotes numerical stability during gradient-based optimization~\cite{Milligan1988ASO}. For kernels requiring a scale parameter $\gamma$ (RBF, Laplacian, polynomial), we adopt the following formula:
\begin{equation}
    \gamma = \frac{1}{\sigma^2 d}.
\end{equation}
This formulation incorporates both the variance $\sigma^2$ and the dimensionality $d$ of the data, enabling an adaptive initialization of $\gamma$. It is consistent with the default $\gamma$ initialization strategy used in widely adopted libraries such as scikit-learn~\cite{scikit-learn}. Finally, for the polynomial kernel, we set the degree $deg$ and the coefficient $c_0$ to typical values, such as $deg=2$ and $c_0 =1$.

To obtain the clustering solution in each case, we utilize the recently proposed global kernel $k$-means\texttt{++} algorithm~\cite{vardakas2025efficient}, and the number of clusters $K$ was set equal to the number of ground-truth classes in each dataset, as reported in Table~\ref{tab:Datasets}. For every dataset and kernel, we treated cluster 0 as the source $C_s$ and cluster 1 as the target $C_t$, and counterfactuals were generated for every data point in $C_s$, following the experimental procedure in~\cite{vardakas2025counterfactual}.

To the best of our knowledge, no prior methodology generates CFEs directly within the feature space. Therefore, we compare our method against two model-agnostic approaches, namely DiCE~\cite{mothilal2020explaining} and BayCon adapted to clustering~\cite{spagnol2024counterfactual}. DiCE employs a genetic algorithm to generate CFEs, for which we adopt the assignment rule of the kernel $k$-means algorithm. Clustering BayCon employs Bayesian optimization, and for a fair comparison, we adapt its originally proposed distance-based scoring function to operate in the feature space. Additionally, we compare our optimization-based approach against a NN baseline in the feature space. This baseline identifies the counterfactual $z_{\mathrm{NN}}$ of a factual $y$ by exhaustively searching the instances of the target cluster $C_t$ to determine the one with minimum feature space distance to the factual $y$:
\begin{equation}
    z_{\mathrm{NN}}
    \;=\;
    \operatorname*{arg\,min}_{x \in C_t}
    \|\phi(y) - \phi(x)\|_{\mathcal{H}}^2,
\end{equation}
where 
\begin{equation}
    \|\phi(y) - \phi(x)\|_{\mathcal{H}}^2 =  k(y, y) - 2k(y, x) + k(x, x).
\end{equation}
% The NN method determines the closest instance in the target cluster and therefore provides a baseline reference for our approach. 

As a quantitative metrics, we use the feature space and input space distances between the factual instance and the corresponding counterfactual. The computation time for CFE generation as well as the validity rate for the proposed method is also reported. To enable a unified comparison between datasets and kernels, for every (dataset, kernel, cluster-pair) combination we normalize all distances by the largest value produced by either method, mapping the results to the interval $[0,1]$. Within this scale, values close to $0$ correspond to CFEs that lie very close to the factual instance, whereas values close to $1$ correspond to CFEs at the largest perturbation observed for that combination. More specifically, in the extreme case, a value of 0 indicates that the CFE solution coincides exactly with the factual instance, whereas a value of 1 corresponds to the CFE solution with the maximum distance from the factual instance for the given setting. Consequently, lower values indicate better CFE solutions.

\subsubsection{Results}

\begin{figure}[!t]
    \centering
    \resizebox{1\textwidth}{!}{
    \begin{minipage}{\textwidth}
    
    \makebox[\textwidth][c]{%
        \includegraphics[width=0.6\textwidth]{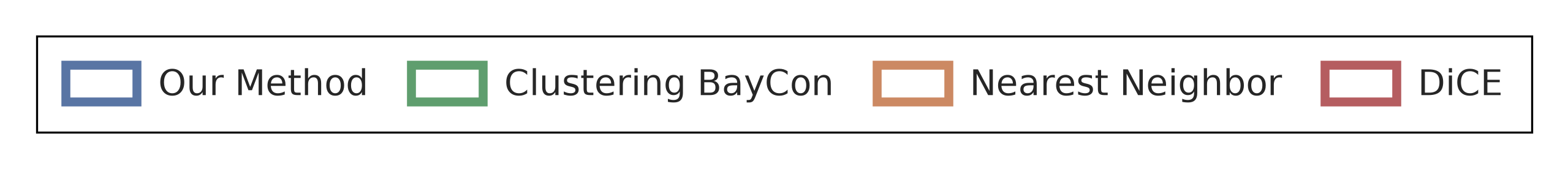}
    }

    \vspace{0em}

    % Row 1
    \begin{subfigure}{0.5\textwidth}
        \centering
        \includegraphics[width=\linewidth]{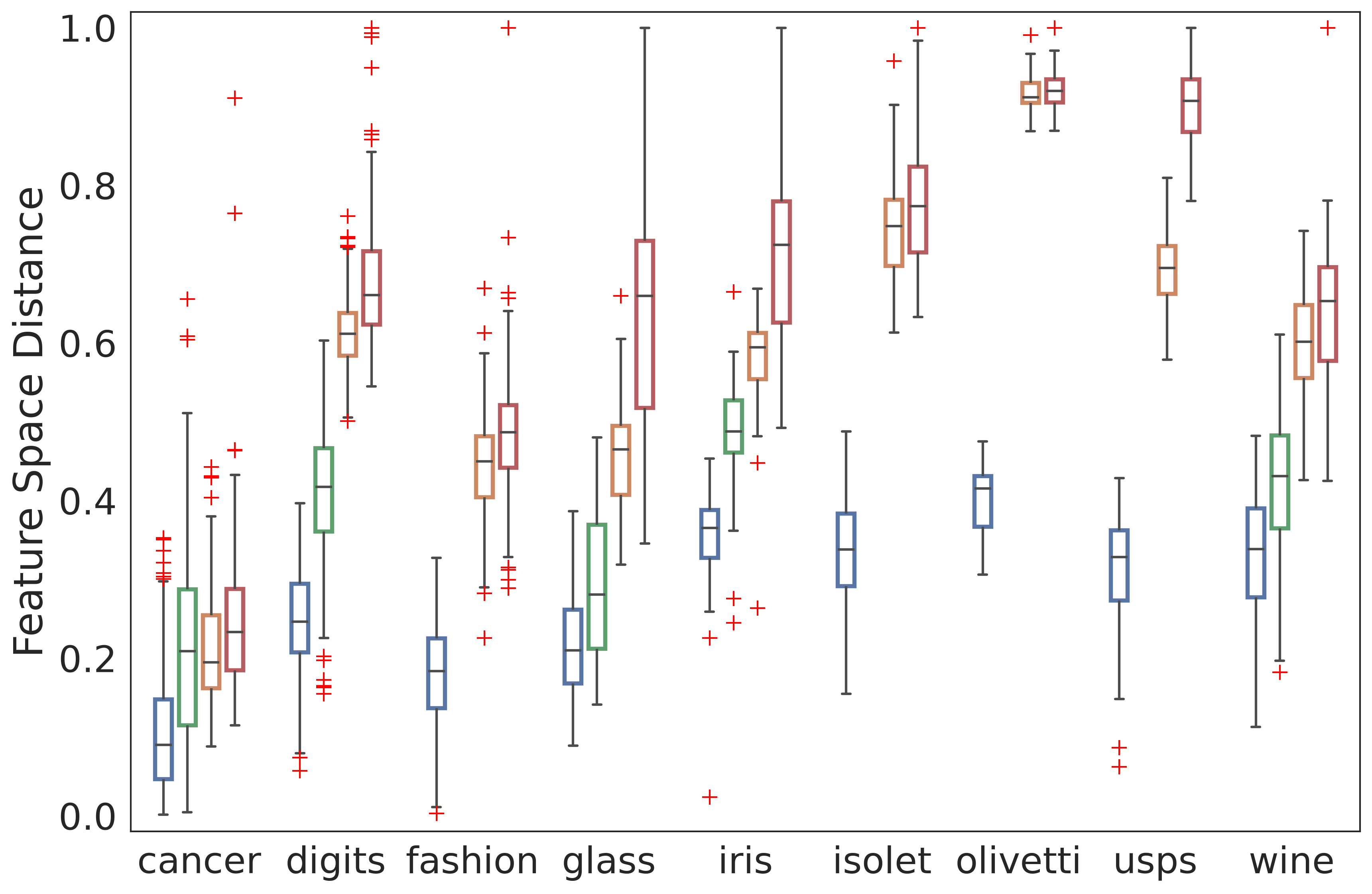}
        \caption{Cosine Kernel}
        \label{fig:cosine_boxplots}
    \end{subfigure}
    \hfill
    \begin{subfigure}{0.5\textwidth}
        \centering
        \includegraphics[width=\linewidth]{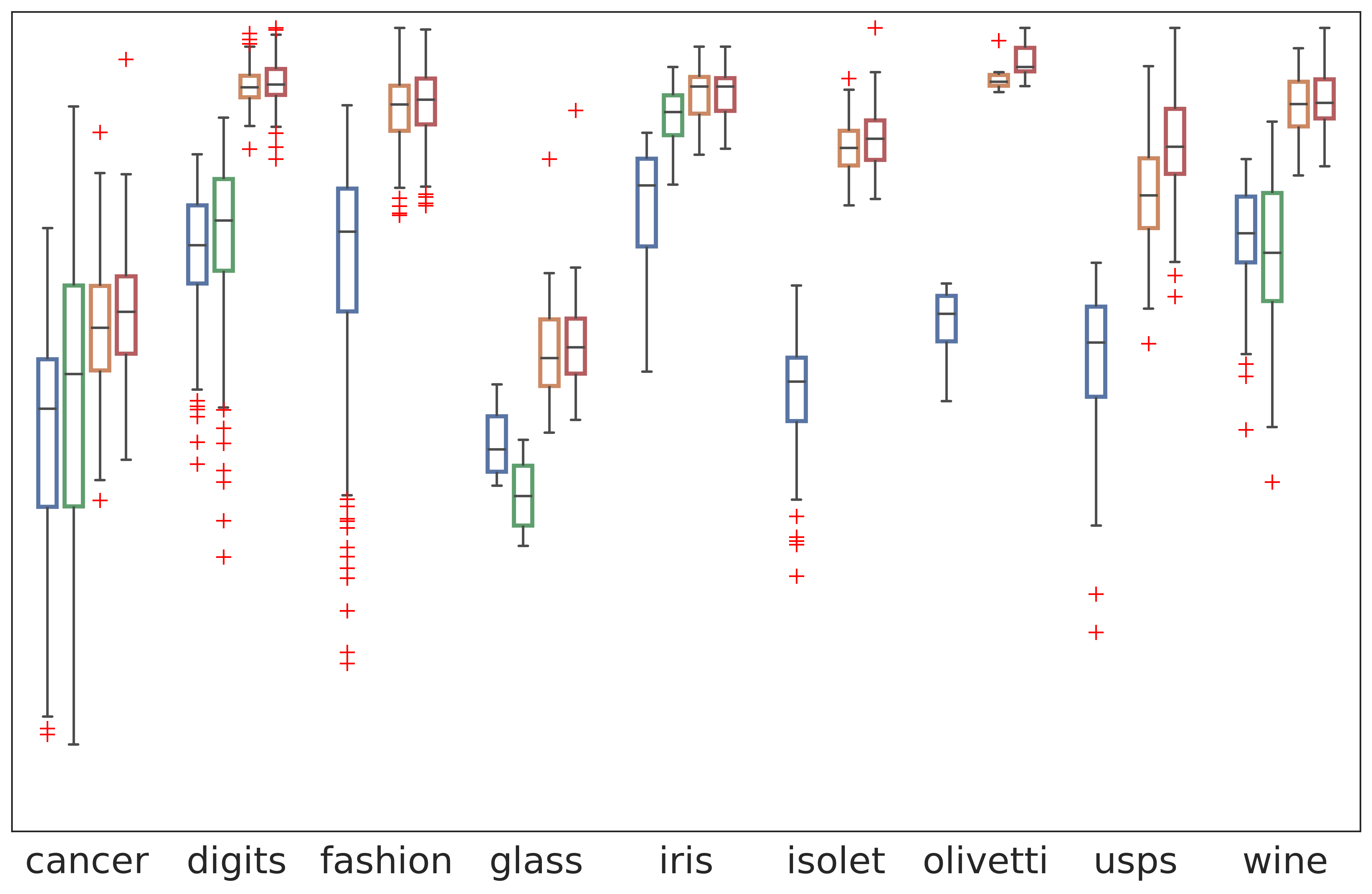}
        \caption{Laplacian Kernel}
        \label{fig:laplacian_boxplots}
    \end{subfigure}
    
    \vspace{0.1cm}
    
    % Row 2
    \begin{subfigure}{0.5\textwidth}
        \centering
        \includegraphics[width=\linewidth]{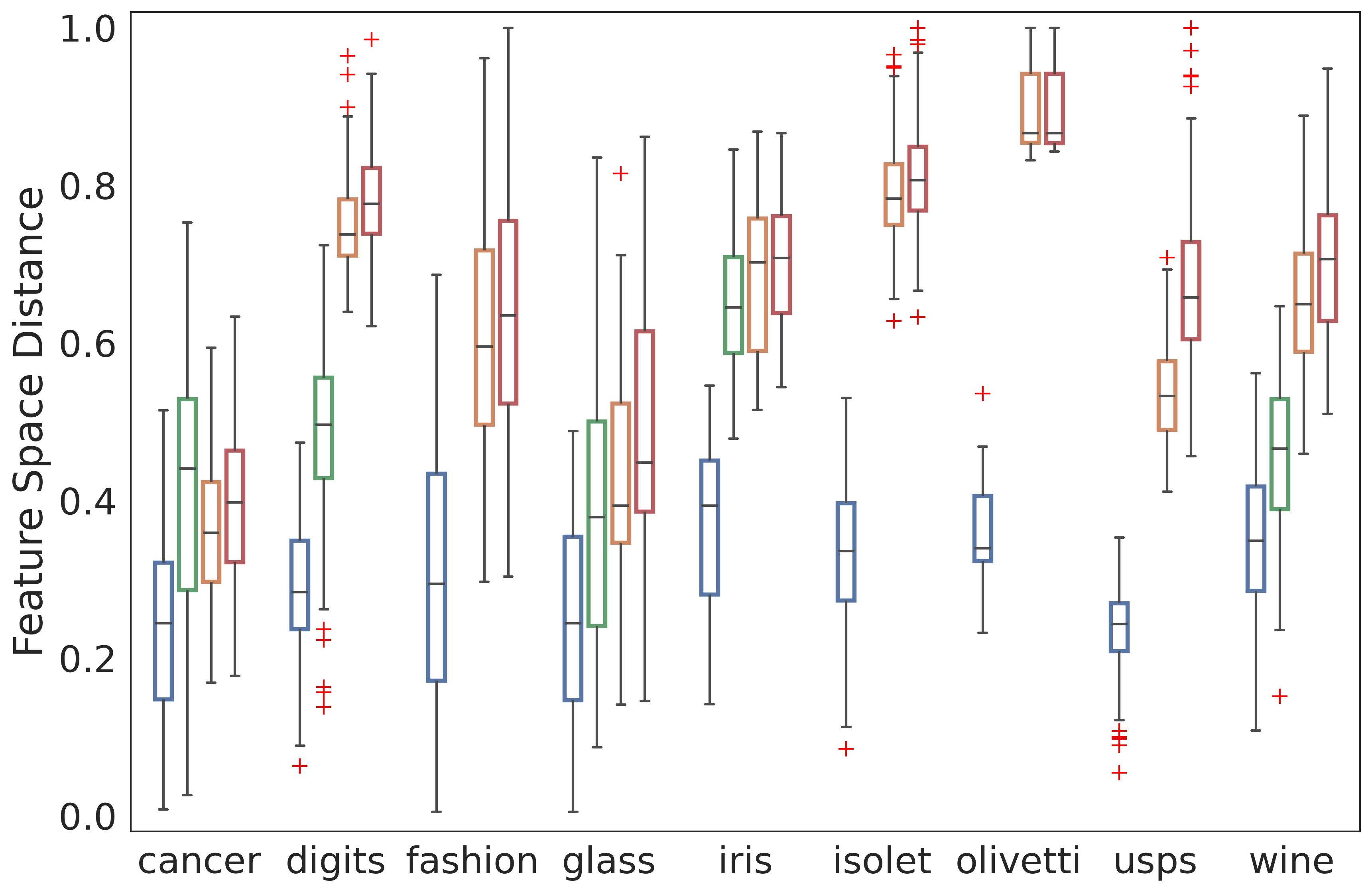}
        \caption{Linear Kernel}
        \label{fig:linear_boxplots}
    \end{subfigure}
    \hfill
    \begin{subfigure}{0.5\textwidth}
        \centering
        \includegraphics[width=\linewidth]{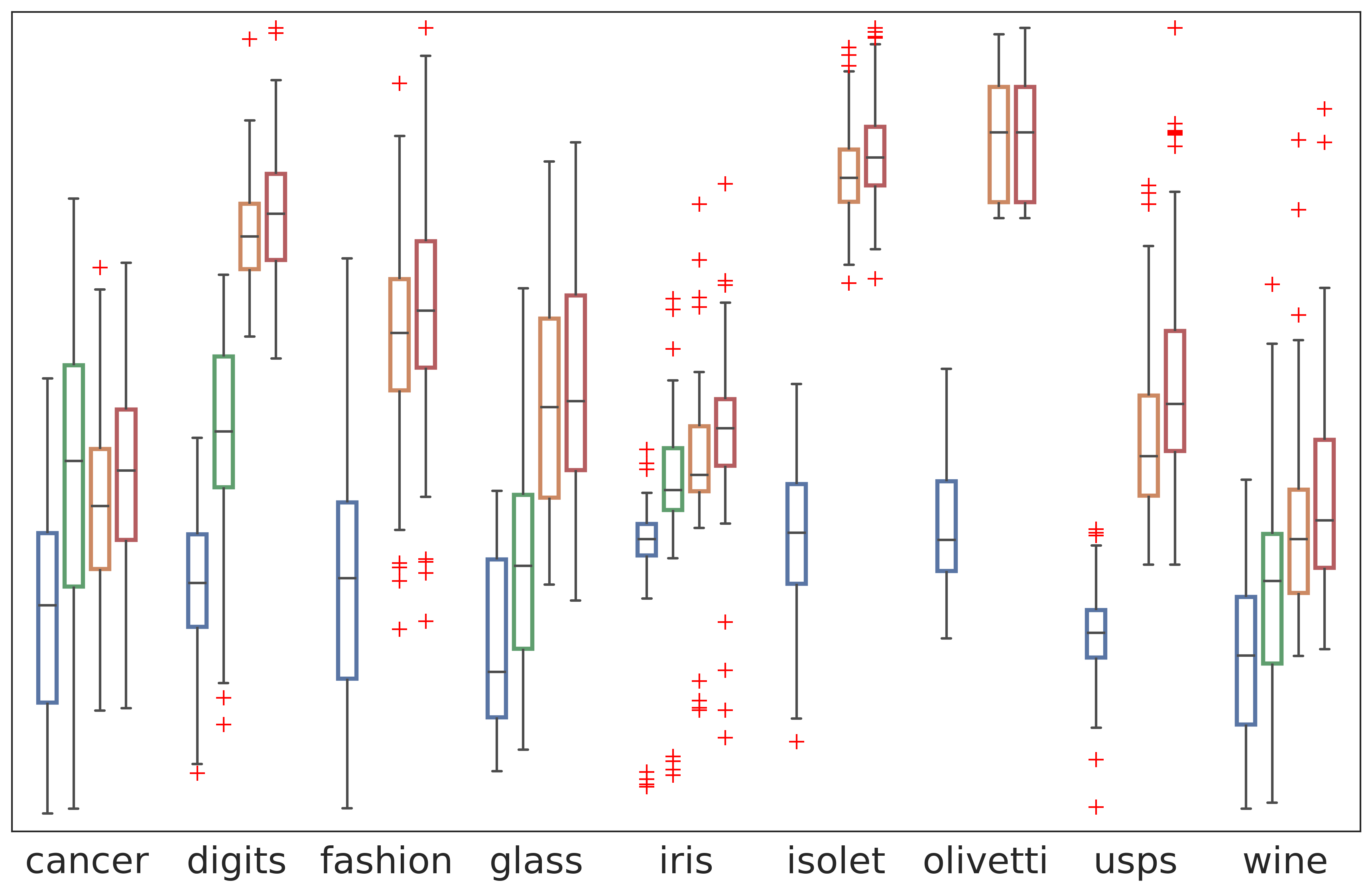}
        \caption{Polynomial Kernel}
        \label{fig:polynomial_boxplots}
    \end{subfigure}
    
    \vspace{0.1cm}
    
    % Row 3 (centered single figure)
    \makebox[\textwidth][c]{%
        \begin{subfigure}{0.5\textwidth}
            \centering
            \includegraphics[width=\linewidth]{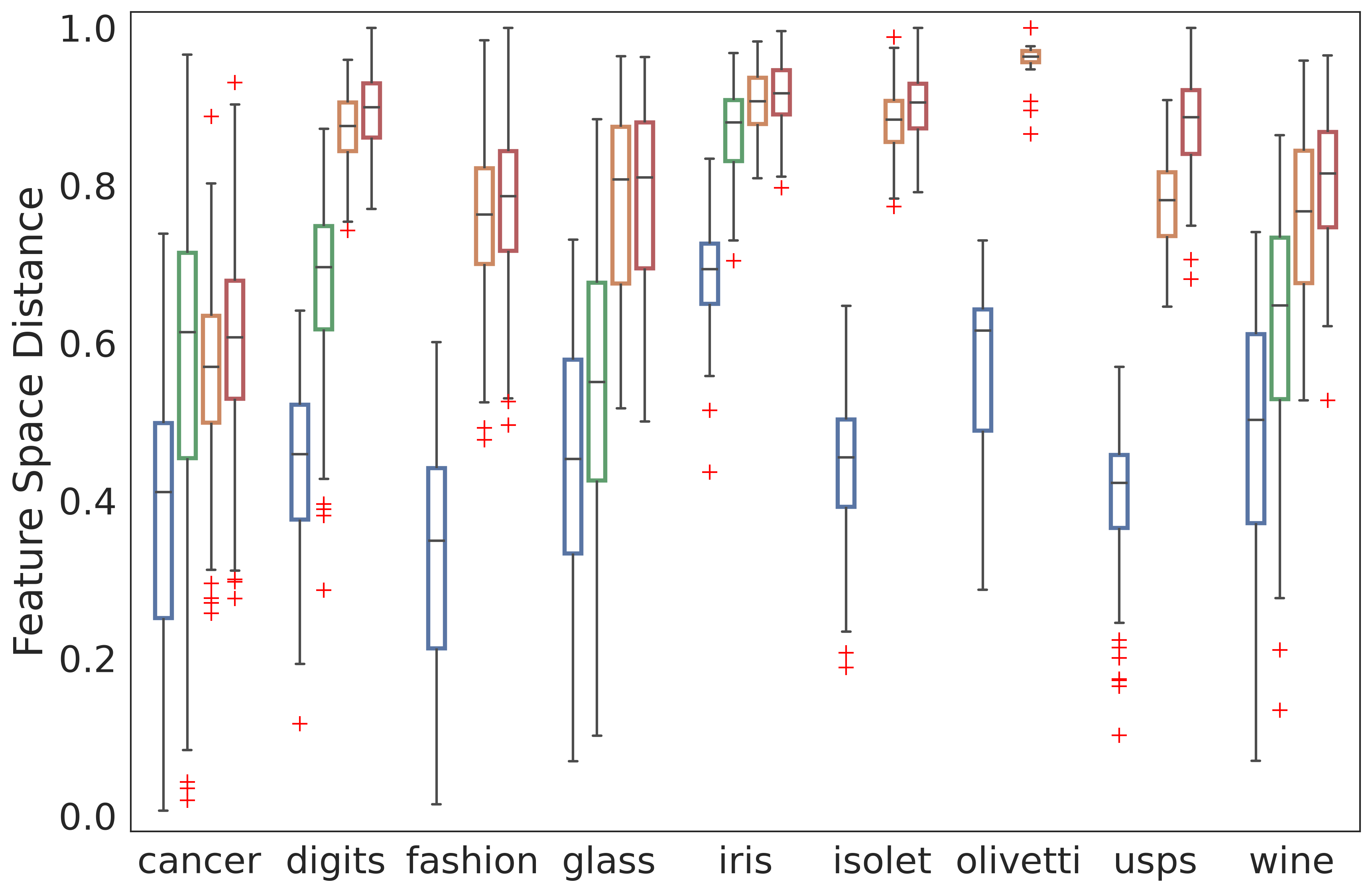}
            \caption{RBF Kernel}
            \label{fig:rbf_boxplots}
        \end{subfigure}
    }
    \end{minipage}
    }
    \caption{Distribution of the normalized feature-space distances between factual instances and CFEs for the proposed method (blue), clustering BayCon (green), NN (orange), and DiCE (red). Each subfigure corresponds to a kernel, with boxes grouped by dataset. Distances are normalized by the maximum across methods for each dataset--kernel combination. Lower values indicate closer CFEs.}
    \label{fig:rkhs_boxplots}
\end{figure}

\begin{figure}[!t]
    \centering
    \resizebox{1\textwidth}{!}{
    \begin{minipage}{\textwidth}
    
    \makebox[\textwidth][c]{%
        \includegraphics[width=0.6\textwidth]{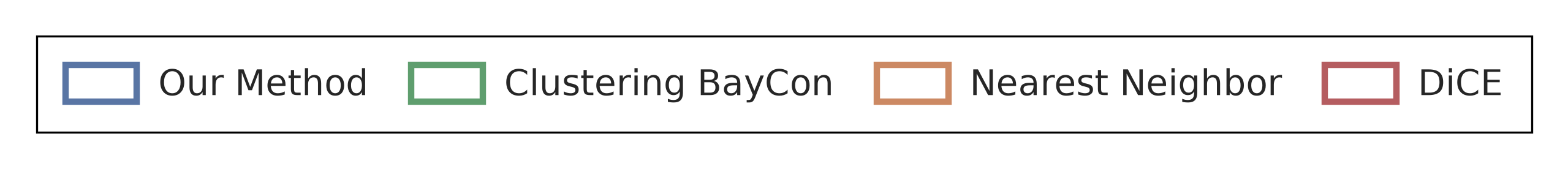}
    }

    \vspace{0em}

    % Row 1
    \begin{subfigure}{0.495\textwidth}
        \centering
        \includegraphics[width=\linewidth]{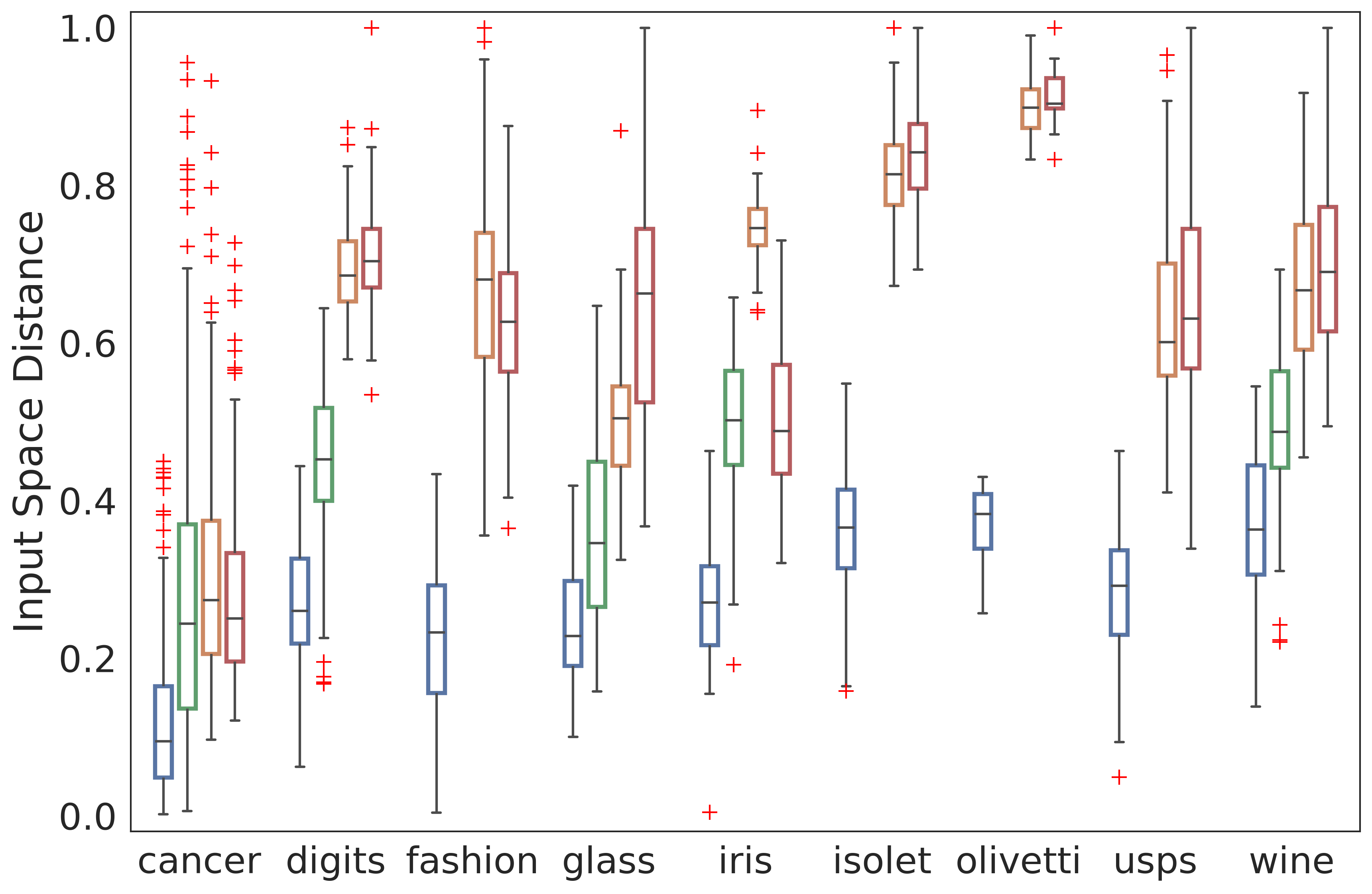}
        \caption{Cosine Kernel}
        \label{fig:input_cosine_boxplots}
    \end{subfigure}
    \hfill
    \begin{subfigure}{0.495\textwidth}
        \centering
        \includegraphics[width=\linewidth]{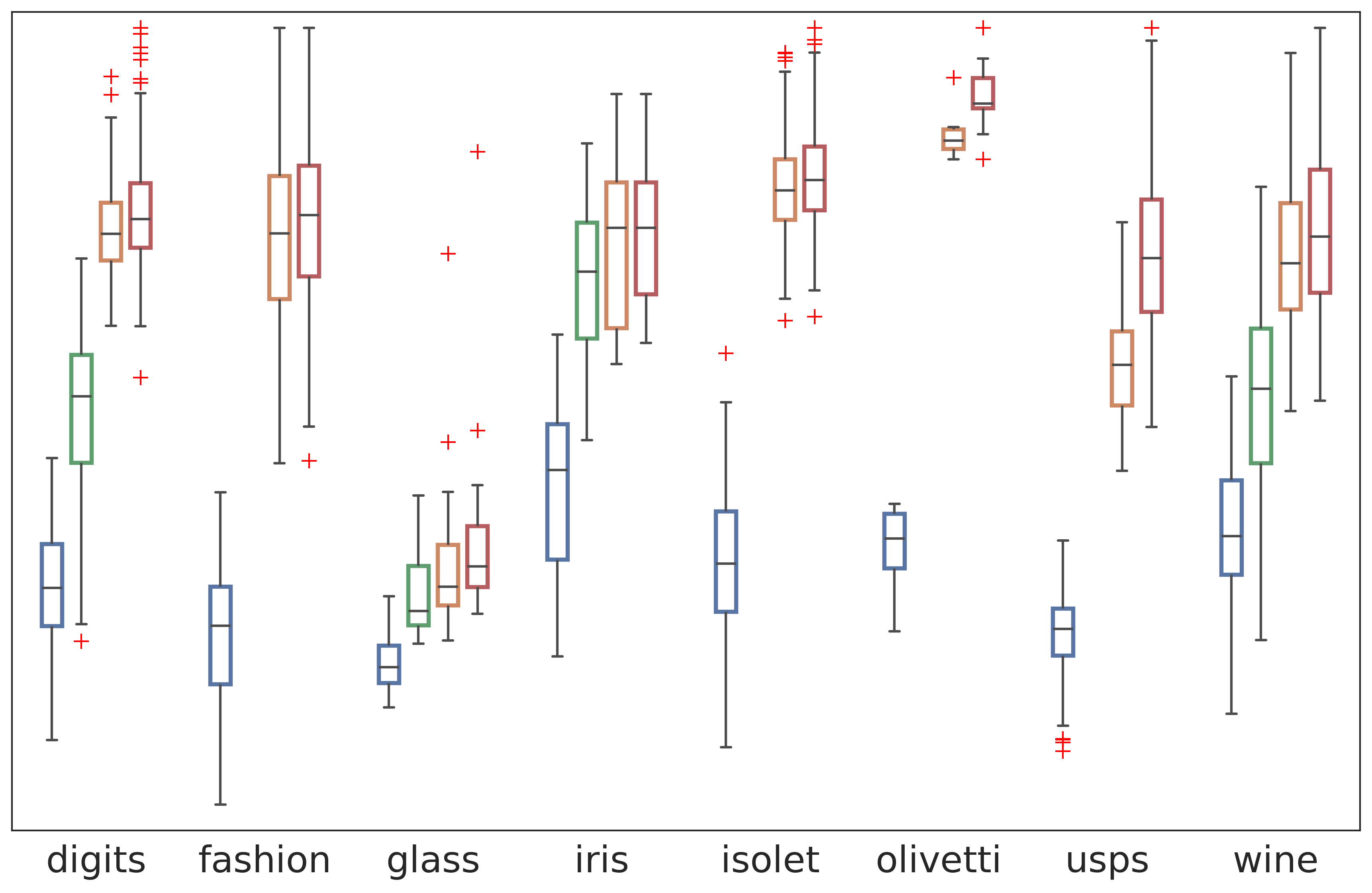}
        \caption{Laplacian Kernel}
        \label{fig:input_laplacian_boxplots}
    \end{subfigure}
    
    \vspace{0.1cm}
    
    % Row 2
    \begin{subfigure}{0.495\textwidth}
        \centering
        \includegraphics[width=\linewidth]{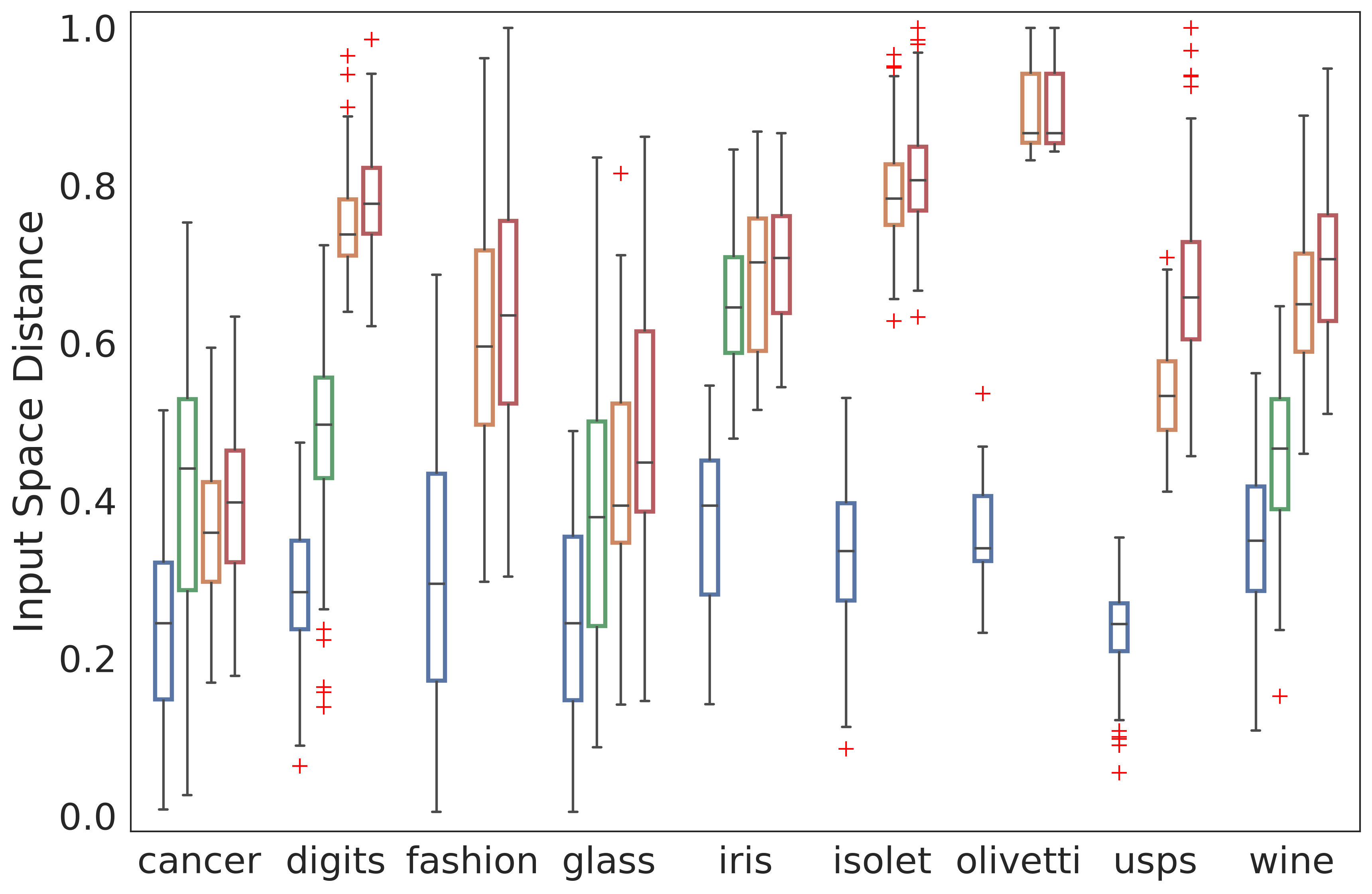}
        \caption{Linear Kernel}
        \label{fig:input_linear_boxplots}
    \end{subfigure}
    \hfill
    \begin{subfigure}{0.495\textwidth}
        \centering
        \includegraphics[width=\linewidth]{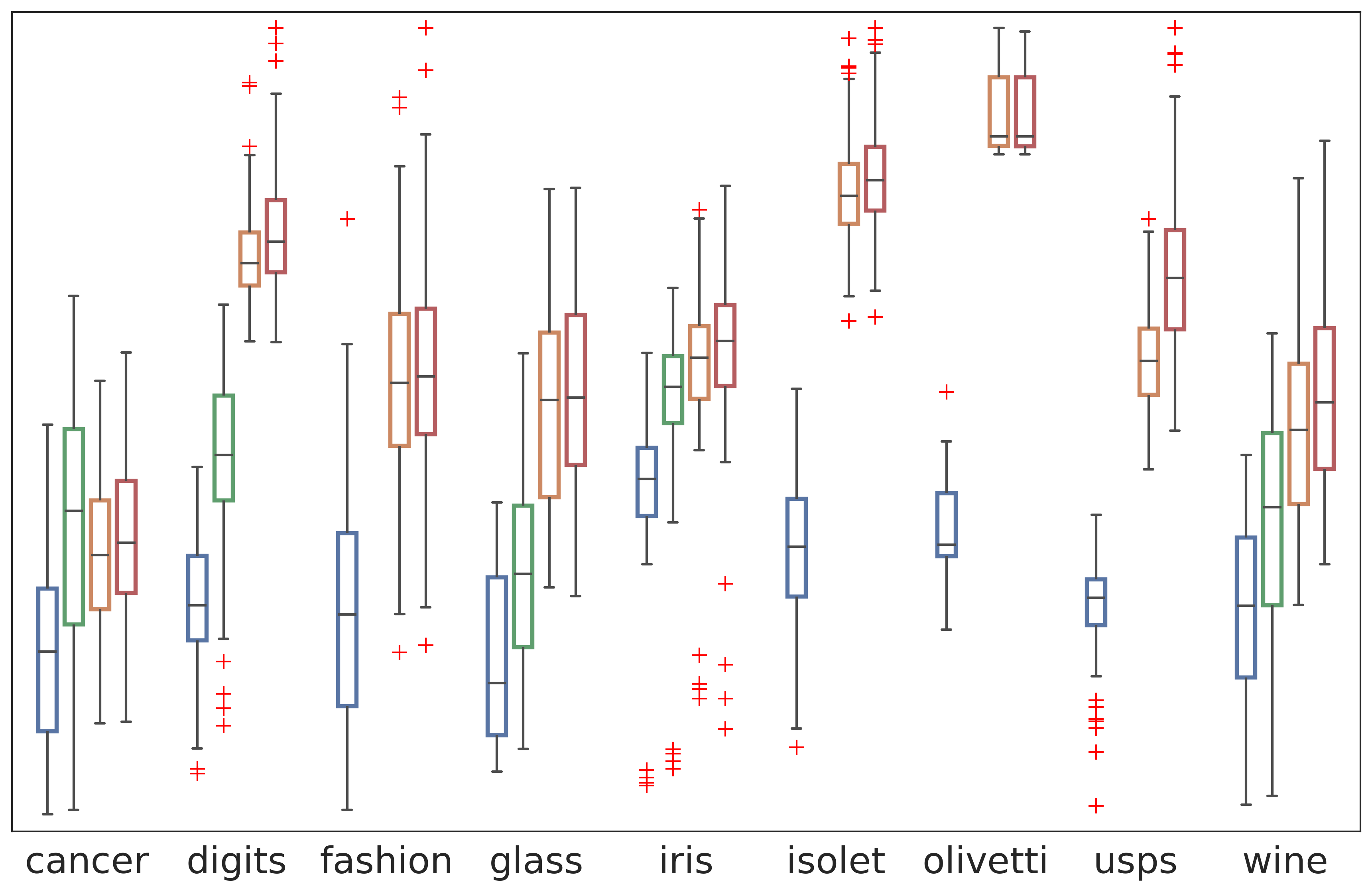}
        \caption{Polynomial Kernel}
        \label{fig:input_polynomial_boxplots}
    \end{subfigure}
    
    \vspace{0.1cm}
    
    % Row 3 (centered single figure)
    \makebox[\textwidth][c]{%
        \begin{subfigure}{0.495\textwidth}
            \centering
            \includegraphics[width=\linewidth]{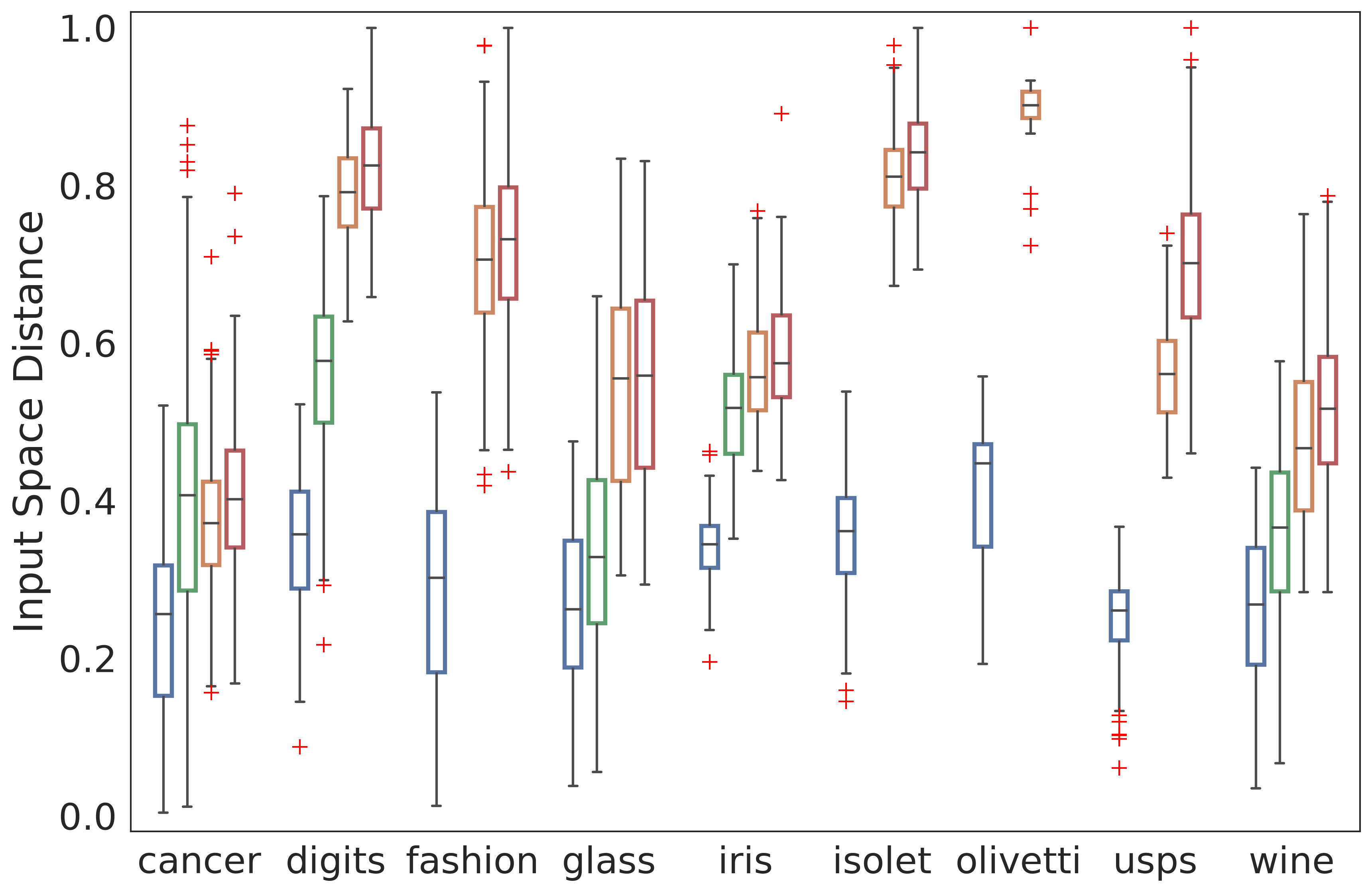}
            \caption{RBF Kernel}
            \label{fig:input_rbf_boxplots}
        \end{subfigure}
    }
    \end{minipage}
    }
    \caption{Distribution of the normalized input-space distances between factual instances and their counterfactuals for the proposed and compared methods. The organization and normalization procedure of the boxplots is similar to Fig.~\ref{fig:rkhs_boxplots}}
    \label{fig:input_boxplots}
\end{figure}

Figure~\ref{fig:rkhs_boxplots} reports the boxplots of normalized feature space distances between the factual instances and their corresponding counterfactuals generated by the proposed method (blue boxes), clustering Baycon (green boxes), the NN baseline (orange boxes), and DiCE (red boxes), across the five evaluated kernels. The proposed method consistently produces counterfactuals with smaller feature space distances than the rest of the compared methods. The only two exceptions occur for the \glass{} and \wine{} datasets with the Laplacian kernel, where BayCon achieves the best results, followed by the proposed method. It should be noted that BayCon failed to generate CFEs within the imposed 120 seconds per CFE time limit for several high-dimensional datasets, including \fmnist{}, \isolet{}, \olivetti{}, and \usps{}. Overall, BayCon generally achieves the second-best performance in terms of feature space counterfactual proximity.

\begin{table*}[t]
    \centering
    \caption{Comparison of median feature-space and input-space distances across datasets and kernels. ``Other'' denotes the lowest available distance among clustering BayCon, DiCE, and Nearest Neighbor, with superscripts indicate the corresponding method $a$, $b$, and $c$, respectively. The lower distance in each pair is shown in bold.}
    \label{tab:combined_distances}
    \footnotesize
    \setlength{\tabcolsep}{4pt}
    \resizebox{\textwidth}{!}{%
    \begin{tabular}{ll*{10}{r}}
        \toprule
        \multirow{2}{*}{Dataset}
        & \multirow{2}{*}{Distance}
        & \multicolumn{2}{c}{Cosine}
        & \multicolumn{2}{c}{Laplacian}
        & \multicolumn{2}{c}{Linear}
        & \multicolumn{2}{c}{Polynomial}
        & \multicolumn{2}{c}{RBF} \\
        \cmidrule(lr){3-4}
        \cmidrule(lr){5-6}
        \cmidrule(lr){7-8}
        \cmidrule(lr){9-10}
        \cmidrule(lr){11-12}
        & & Ours & Other
          & Ours & Other
          & Ours & Other
          & Ours & Other
          & Ours & Other \\
        \midrule

        \multirow{2}{*}{\breast{}}
        & Feature space
        & \textbf{\num{0.13}} & \num{0.28}\textsuperscript{c}
        & \textbf{\num{0.32}} & \num{0.35}\textsuperscript{a}
        & \textbf{\num{0.38}} & \num{0.56}\textsuperscript{c}
        & \textbf{\num{1.26}} & \num{1.85}\textsuperscript{c}
        & \textbf{\num{0.56}} & \num{0.78}\textsuperscript{c} \\
        & Input space
        & \textbf{\num{0.15}} & \num{0.40}\textsuperscript{a}
        & \textbf{\num{0.32}} & \num{0.53}\textsuperscript{c}
        & \textbf{\num{0.38}} & \num{0.56}\textsuperscript{c}
        & \textbf{\num{0.35}} & \num{0.56}\textsuperscript{c}
        & \textbf{\num{0.39}} & \num{0.57}\textsuperscript{c} \\
        \addlinespace[3pt]

        \multirow{2}{*}{\digits{}}
        & Feature space
        & \textbf{\num{0.27}} & \num{0.46}\textsuperscript{a}
        & \textbf{\num{0.96}} & \num{1.00}\textsuperscript{a}
        & \textbf{\num{1.00}} & \num{1.75}\textsuperscript{a}
        & \textbf{\num{0.78}} & \num{1.28}\textsuperscript{a}
        & \textbf{\num{0.56}} & \num{0.84}\textsuperscript{a} \\
        & Input space
        & \textbf{\num{1.02}} & \num{1.77}\textsuperscript{a}
        & \textbf{\num{1.05}} & \num{1.93}\textsuperscript{a}
        & \textbf{\num{1.00}} & \num{1.75}\textsuperscript{a}
        & \textbf{\num{1.00}} & \num{1.72}\textsuperscript{a}
        & \textbf{\num{1.24}} & \num{2.00}\textsuperscript{a} \\
        \addlinespace[3pt]

        \multirow{2}{*}{\fmnist{}}
        & Feature space
        & \textbf{\num{0.21}} & \num{0.50}\textsuperscript{c}
        & \textbf{\num{0.84}} & \num{1.02}\textsuperscript{c}
        & \textbf{\num{3.98}} & \num{8.05}\textsuperscript{c}
        & \textbf{\num{0.70}} & \num{1.42}\textsuperscript{c}
        & \textbf{\num{0.35}} & \num{0.76}\textsuperscript{c} \\
        & Input space
        & \textbf{\num{2.26}} & \num{6.09}\textsuperscript{b}
        & \textbf{\num{1.89}} & \num{5.82}\textsuperscript{c}
        & \textbf{\num{3.98}} & \num{8.05}\textsuperscript{c}
        & \textbf{\num{2.85}} & \num{6.12}\textsuperscript{c}
        & \textbf{\num{2.42}} & \num{5.66}\textsuperscript{c} \\
        \addlinespace[3pt]

        \multirow{2}{*}{\glass{}}
        & Feature space
        & \textbf{\num{0.23}} & \num{0.31}\textsuperscript{a}
        & \num{0.32} & \textbf{\num{0.28}}\textsuperscript{a}
        & \textbf{\num{0.40}} & \num{0.63}\textsuperscript{a}
        & \textbf{\num{0.84}} & \num{1.46}\textsuperscript{a}
        & \textbf{\num{0.63}} & \num{0.76}\textsuperscript{a} \\
        & Input space
        & \textbf{\num{0.26}} & \num{0.40}\textsuperscript{a}
        & \textbf{\num{0.22}} & \num{0.31}\textsuperscript{a}
        & \textbf{\num{0.40}} & \num{0.63}\textsuperscript{a}
        & \textbf{\num{0.24}} & \num{0.45}\textsuperscript{a}
        & \textbf{\num{0.36}} & \num{0.45}\textsuperscript{a} \\
        \addlinespace[3pt]

        \multirow{2}{*}{\iris{}}
        & Feature space
        & \textbf{\num{0.46}} & \num{0.62}\textsuperscript{a}
        & \textbf{\num{1.03}} & \num{1.15}\textsuperscript{a}
        & \textbf{\num{0.59}} & \num{0.96}\textsuperscript{a}
        & \textbf{\num{2.64}} & \num{3.11}\textsuperscript{a}
        & \textbf{\num{0.98}} & \num{1.24}\textsuperscript{a} \\
        & Input space
        & \textbf{\num{0.30}} & \num{0.54}\textsuperscript{b}
        & \textbf{\num{0.62}} & \num{0.97}\textsuperscript{a}
        & \textbf{\num{0.59}} & \num{0.96}\textsuperscript{a}
        & \textbf{\num{0.46}} & \num{0.59}\textsuperscript{a}
        & \textbf{\num{0.36}} & \num{0.55}\textsuperscript{a} \\
        \addlinespace[3pt]

        \multirow{2}{*}{\isolet{}}
        & Feature space
        & \textbf{\num{0.20}} & \num{0.44}\textsuperscript{c}
        & \textbf{\num{0.38}} & \num{0.59}\textsuperscript{c}
        & \textbf{\num{2.97}} & \num{6.92}\textsuperscript{c}
        & \textbf{\num{1.23}} & \num{2.76}\textsuperscript{c}
        & \textbf{\num{0.54}} & \num{1.04}\textsuperscript{c} \\
        & Input space
        & \textbf{\num{3.02}} & \num{6.72}\textsuperscript{c}
        & \textbf{\num{2.78}} & \num{6.79}\textsuperscript{c}
        & \textbf{\num{2.97}} & \num{6.92}\textsuperscript{c}
        & \textbf{\num{3.02}} & \num{6.95}\textsuperscript{c}
        & \textbf{\num{2.98}} & \num{6.69}\textsuperscript{c} \\
        \addlinespace[3pt]

        \multirow{2}{*}{\olivetti{}}
        & Feature space
        & \textbf{\num{0.25}} & \num{0.56}\textsuperscript{c}
        & \textbf{\num{0.46}} & \num{0.67}\textsuperscript{c}
        & \textbf{\num{7.98}} & \num{20.40}\textsuperscript{b}
        & \textbf{\num{1.80}} & \num{4.45}\textsuperscript{b}
        & \textbf{\num{0.81}} & \num{1.26}\textsuperscript{c} \\
        & Input space
        & \textbf{\num{8.99}} & \num{21.10}\textsuperscript{c}
        & \textbf{\num{8.24}} & \num{20.10}\textsuperscript{c}
        & \textbf{\num{7.98}} & \num{20.40}\textsuperscript{b}
        & \textbf{\num{8.12}} & \num{20.40}\textsuperscript{b}
        & \textbf{\num{9.83}} & \num{19.80}\textsuperscript{c} \\
        \addlinespace[3pt]

        \multirow{2}{*}{\usps{}}
        & Feature space
        & \textbf{\num{0.43}} & \num{0.92}\textsuperscript{c}
        & \textbf{\num{0.77}} & \num{1.01}\textsuperscript{c}
        & \textbf{\num{2.08}} & \num{4.55}\textsuperscript{c}
        & \textbf{\num{0.96}} & \num{1.90}\textsuperscript{c}
        & \textbf{\num{0.58}} & \num{1.07}\textsuperscript{c} \\
        & Input space
        & \textbf{\num{2.42}} & \num{4.99}\textsuperscript{c}
        & \textbf{\num{1.54}} & \num{3.71}\textsuperscript{c}
        & \textbf{\num{2.08}} & \num{4.55}\textsuperscript{c}
        & \textbf{\num{2.21}} & \num{4.61}\textsuperscript{c}
        & \textbf{\num{2.13}} & \num{4.58}\textsuperscript{c} \\
        \addlinespace[3pt]

        \multirow{2}{*}{\wine{}}
        & Feature space
        & \textbf{\num{0.32}} & \num{0.40}\textsuperscript{a}
        & \num{0.94} & \textbf{\num{0.91}}\textsuperscript{a}
        & \textbf{\num{0.56}} & \num{0.74}\textsuperscript{a}
        & \textbf{\num{1.70}} & \num{2.49}\textsuperscript{a}
        & \textbf{\num{0.70}} & \num{0.91}\textsuperscript{a} \\
        & Input space
        & \textbf{\num{0.58}} & \num{0.78}\textsuperscript{a}
        & \textbf{\num{0.53}} & \num{0.82}\textsuperscript{a}
        & \textbf{\num{0.56}} & \num{0.74}\textsuperscript{a}
        & \textbf{\num{0.44}} & \num{0.65}\textsuperscript{a}
        & \textbf{\num{0.42}} & \num{0.57}\textsuperscript{a} \\

        \bottomrule
    \end{tabular}%
    }
\end{table*}

The least competitive results were obtained by DiCE and the NN methods. DiCE employs a genetic optimization procedure, whose performance is known to deteriorate as the dimensionality of the problem increases. Similarly, the NN methods yield results comparable to those of DiCE. This behavior is expected since the NN approach simply selects the nearest instance in the target cluster, without explicitly optimizing proximity in feature space. As a result, the selected instance lies well inside the target cluster, leading to counterfactuals that are farther from the factual instance than necessary.

To complement the feature-space evaluation, we also compare the corresponding distances between factual instances and their generated counterfactuals in the input space, using the Euclidean distance. The results, presented in Fig.~\ref{fig:input_boxplots}, demonstrate that the proposed method consistently achieves smaller input-space distances than all competing methods across all datasets and kernel functions. Although our method explicitly minimizes the squared distance in the feature space, the resulting counterfactuals also exhibit superior proximity to the factual instances in the original input space. It is worth noting that, although clustering BayCon achieved smaller feature-space distances for the \glass{} and \wine{} datasets with the Laplacian kernel, the proposed method generated more proximal counterfactuals in the corresponding input space.

\begin{table}[t]
    \centering
    \caption{Validity rates (\%) of the proposed method across datasets and kernels.}
    \label{tab:validity}
    \footnotesize
    \setlength{\tabcolsep}{6pt}
    \begin{tabular}{lccccc}
        \toprule
        Dataset & Cosine & Laplacian & Linear & Polynomial & RBF \\
        \midrule
        \breast{}   & 100 & 55   & 100 & 100 & 100 \\
        \digits{}   & 100 & 100  & 100 & 100 & 100 \\
        \fmnist{}   & 100 & 100  & 100 & 100 & 100 \\
        \glass{}    & 100 & 93   & 100 & 100 & 70 \\
        \iris{}     & 100 & 100  & 100 & 100 & 100 \\
        \isolet{}   & 100 & 53   & 100 & 100 & 100 \\
        \olivetti{} & 100 & 80   & 100 & 100 & 100 \\
        \usps{}     & 100 & 100  & 100 & 100 & 100 \\
        \wine{}     & 100 & 100  & 100 & 100 & 100 \\
        \bottomrule
    \end{tabular}
\end{table}

Table~\ref{tab:combined_distances} reports the median feature-space and input-space distances between factual instances and their generated counterfactuals across all datasets and kernel functions. The proposed method is compared against the best-performing alternative among clustering BayCon, DiCE, and NN, based on the lowest median distance. As can be observed, the proposed method achieves smaller median distances in all dataset-kernel combinations in the input space and in all but two cases in the feature space (\glass{} and \wine{} with the Laplacian kernel). It should be noted that all differences are statistically significant according to the Wilcoxon signed-rank test, with a significance level of $\alpha = 0.01$.

The validity rates of the proposed method for the generated CFEs are reported in Table~\ref{tab:validity}. Specifically, for the linear, cosine, and polynomial kernels, all generated counterfactuals were valid, achieving a validity rate of 100\% across all datasets. For the RBF kernel, a validity rate of 100\% was also achieved on all datasets except \glass{}, where the validity rate was 70\%. In contrast, the Laplacian kernel exhibited more variability, achieving 100\% validity on five datasets, while lower validity rates were observed on \breast{}, \glass{}, \isolet{}, and \olivetti{}, with values of 55\%, 93\%, 53\%, and 80\%, respectively. Since numerical optimization converged in our experiments, this behavior can possibly be attributed to LogCosh approximation of the original $L_1$ objective. In such cases, we suggest increasing the value of $\epsilon$ to mitigate the validity issue. Overall, the proposed method achieves high validity rates across the vast majority of kernel--dataset combinations.

\begin{table}[t]
\scriptsize
\centering
\caption{Comparison of the CPU times (in seconds) of the methods for each combination of dataset (rows) and kernel (columns). The best value for each dataset–kernel combination is shown in bold. Cases marked by $\dagger$ indicate experiments that failed due to time constraints.}
\label{tab:cpu-time}
\begin{tabular}{l@{\qquad}*{3}{rrr}}
    \toprule
    \multirow{2}{*}{Dataset}
    & \multicolumn{3}{c}{Cosine}
    & \multicolumn{3}{c}{Polynomial}
    & \multicolumn{3}{c}{RBF} \\
    \cmidrule(lr){2-4}\cmidrule(lr){5-7}\cmidrule(lr){8-10}
    & CFE & DiCE & Baycon & CFE & DiCE & Baycon & CFE & DiCE & Baycon \\
    \midrule
    \breast{}   & \textbf{0.00} & 0.09 & 16.22 & \textbf{0.02} & 0.09 & 81.94 & \textbf{0.02} & 0.10 & 44.76 \\
    \digits{}   & \textbf{0.00} & 0.10 & 55.60 & \textbf{0.00} & 0.09 & 89.16 & \textbf{0.00} & 0.25 & 119.27 \\
    \fmnist{}   & \textbf{0.00} & 2.23 & $\dagger$ & \textbf{0.05} & 2.17 & $\dagger$ & \textbf{0.09} & 2.24 & $\dagger$ \\
    \glass{}    & \textbf{0.00} & 0.17 & 4.59 & \textbf{0.01} & 0.18 & 4.98 & \textbf{0.00} & 0.19 & 4.10 \\
    \iris{}     & \textbf{0.00} & 0.03 & 1.84 & \textbf{0.00} & 0.02 & 1.60 & \textbf{0.00} & 0.03 & 1.76 \\
    \isolet{}   & \textbf{0.00} & 1.76 & $\dagger$ & \textbf{0.04} & 1.71 & $\dagger$ & \textbf{0.04} & 1.80 & $\dagger$ \\
    \olivetti{} & \textbf{0.00} & 7.45 & $\dagger$ & 10.93 & \textbf{7.48} & $\dagger$ & \textbf{10.93} & $\dagger$ & $\dagger$ \\
    \usps{}     & \textbf{0.00} & 0.79 & $\dagger$ & \textbf{0.02} & 0.78 & $\dagger$ & \textbf{0.03} & 0.80 & $\dagger$ \\
    \wine{}     & \textbf{0.00} & 0.03 & 4.60 & \textbf{0.00} & 0.03 & 14.19 & \textbf{0.00} & 0.04 & 6.80 \\
    \bottomrule
\end{tabular}
\end{table}

Finally, Table~\ref{tab:cpu-time} presents the median CFE generation times for three representative kernels. Specifically, the cosine kernel which admits a closed-form solution, the RBF kernel that involves the log-domain reformulation, and the polynomial kernel with no further simplification. From this comparison, we exclude the NN baseline and the runtimes are reported in seconds, rounded to two decimal places. Our method consistently achieves the lowest runtime across all kernel–dataset combinations, often by several orders of magnitude. The only exception is the polynomial kernel on the \olivetti{} dataset, where DiCE achieves a lower runtime (7.48 seconds versus 10.90 seconds). In particular, the proposed method in the cosine kernel yields runtimes below 0.01 seconds across all datasets, while the RBF and polynomial kernels remain substantially faster than the competing methods in most cases. Furthermore, clustering BayCon exhibits considerably higher runtimes and frequently reaches the 120-second per CFE time limit, particularly on higher-dimensional datasets.

\section{Conclusions}
\label{sec:conclusion}
In this work, we introduced a method for generating counterfactual explanations for the kernel $k$-means clustering algorithm. By expressing both the optimization objective and the cluster reassignment constraints entirely through kernel evaluations, the proposed approach enables counterfactual generation in the implicit feature space. The method also incorporates feature actionability and plausibility constraints. Furthermore, we derived kernel-specific formulations for five widely used kernels, obtaining closed-form solutions for the linear and cosine kernels and numerical optimization formulations for the polynomial, RBF, and Laplacian kernels. For the exponential kernels, we additionally introduced a log-domain reformulation to improve numerical stability. Finally, an iterative heuristic algorithm was proposed to extend counterfactual generation to settings involving multiple clusters.

Experiments on synthetic and real-world datasets demonstrated the effectiveness of the proposed approach across different kernel functions and data characteristics. Compared with DiCE, clustering BayCon, and the nearest-neighbor baseline, the proposed method achieved smaller feature-space distances in the vast majority of evaluated settings, while consistently producing more proximal counterfactuals in the input space. The results also demonstrated high validity rates for most kernel–dataset combinations and generally lower computational costs than the competing approaches.

As future work, an interesting direction is to investigate the extension of the proposed framework to neural representations, for example, by applying kernel $k$-means in the latent space learned by an autoencoder and generating counterfactual explanations in the latent space. Another interesting research direction is to address the generation of CFEs that require modifications to a minimal number of features, thereby promoting sparsity. This could be encouraged by incorporating an additional term into the optimization objective, such as $L_1$ regularization, which penalizes unnecessary feature modifications. However, the optimization problem to be solved becomes more difficult. Another direction for future research is the incorporation of data-density information into the optimization framework to further improve the plausibility of the generated counterfactuals. Finally, the proposed methodology could be evaluated in real-world applications, such as biomedical data, image clustering, and customer segmentation, where actionable and interpretable cluster transitions could provide meaningful insights into the underlying decision-making process.

% ---- Bibliography ----
\bibliographystyle{unsrt}
\bibliography{bibliography}

\end{document}